\pdfoutput=1
\documentclass[letterpaper,11pt]{article}

\newif\ifspacehack

\usepackage[margin=1in]{geometry}
\usepackage[singlespacing]{setspace}
\usepackage[utf8]{inputenc} \usepackage[T1]{fontenc}    

\usepackage{natbib}

\usepackage{hyperref}
\hypersetup{
    colorlinks = true,
    breaklinks,
    linkcolor = blue,
    citecolor = blue,
    urlcolor  = blue,
}
\usepackage{url} 
\usepackage{graphicx}
\usepackage{mathtools}
\usepackage{footnote}
\usepackage{float}
\usepackage{xspace}
\usepackage{multirow}
\usepackage{xcolor}
\usepackage{wrapfig}
\usepackage{framed}
\usepackage{bbm}
\usepackage[most]{tcolorbox}
\usepackage{enumerate}
\usepackage{color}
\definecolor{darkblue}{rgb}{0.0,0.0,0.2}
\definecolor{gray}{gray}{0.5}
\definecolor{lightred}{rgb}{1,0.6,0.6}
\definecolor{darkgreen}{rgb}{0,0.5,0}
\usepackage{lmodern}
\usepackage{microtype}
\usepackage{amsthm}

\usepackage[algo2e, ruled, vlined]{algorithm2e}
\usepackage{algorithmicx}
\usepackage{algorithm}
\usepackage[noend]{algcompatible}

\usepackage{footnote}
\usepackage{nicefrac}
\usepackage{makecell}
\usepackage{amssymb}
\usepackage{bm}
\makesavenoteenv{tabular}
\makesavenoteenv{table}

\newcommand{\Dir}{\operatorname{Dir}}
\newcommand{\Exp}{\operatorname{Exp}}
\newcommand{\Gam}{\operatorname{Gamma}}
\newcommand{\Mult}{\operatorname{Mult}}
\newcommand{\Beta}{\operatorname{Beta}}
\newcommand{\Bin}{\operatorname{Bin}}
\newcommand{\Cov}{\operatorname{Cov}}
\newcommand{\TV}{\operatorname{TV}}

\newcommand{\ip}[2]{\langle #1,#2\rangle}

\renewcommand{\hat}{\widehat}

\def \R {\mathbb{R}}

\newcommand{\Reg}{{\mathrm{Reg}}}

\newcommand{\E}{{\mathbb{E}}}

\newcommand{\inner}[1]{ \left\langle {#1} \right\rangle }

\newcommand{\one}{\boldsymbol{1}}
 \newcommand{\zero}{\boldsymbol{0}}

\newcommand{\Var}{\mathrm{Var}}

\renewcommand{\sp}{\text{\rm sp}}

\newcommand{\field}[1]{\mathbb{#1}}

\newcommand{\fN}{\field{N}}

\newcommand{\trace}{\operatorname{tr}}
\newcommand{\diag}{\operatorname{diag}}

\newcommand{\rbr}[1]{\left(#1\right)}
\newcommand{\sbr}[1]{\left[#1\right]}
\newcommand{\cbr}[1]{\left\{#1\right\}}

\usepackage{lipsum,booktabs}
\usepackage{amsmath,mathrsfs,amssymb,amsfonts,bm,enumitem}
\usepackage{rotating}
\usepackage{pdflscape}
\usepackage{hyperref,url}
\hypersetup{
    colorlinks,
    breaklinks,
    linkcolor = blue,
    citecolor = blue,
    urlcolor  = blue,
}
\allowdisplaybreaks
\usepackage{appendix}
\usepackage{multirow,makecell}

\renewcommand{\hat}{\widehat}

\def \E {\mathbb{E}}

\def \R {\mathbb{R}}

\def \Pr {\mathsf{Pr}}

\usepackage{mathtools}

\newtheorem{theorem}{Theorem}[section]
\newtheorem{lemma}[theorem]{Lemma}
\newtheorem{corollary}[theorem]{Corollary}
\newtheorem{proposition}[theorem]{Proposition}

\newtheorem*{lemmarestate}{Lemma (restated)}

\newtcolorbox{promptbox}[1][]{
  colback=blue!5!white, colframe=blue!75!black,
  fonttitle=\bfseries, title=Prompt,
  left=2mm, right=2mm, top=2mm, bottom=2mm,
  boxrule=0.5mm,  coltitle=black, colbacktitle=blue!15!white, breakable,      #1
}

\usepackage{graphicx,color} 

\definecolor{wine_red}{RGB}{228,48,64}
\definecolor{DSgray}{cmyk}{0,1,0,0}

\usepackage{prettyref}
\newcommand{\pref}[1]{\prettyref{#1}}
\newcommand{\pfref}[1]{Proof of \prettyref{#1}}
\newcommand{\savehyperref}[2]{\texorpdfstring{\hyperref[#1]{#2}}{#2}}
\newrefformat{eq}{\savehyperref{#1}{Eq.~(\ref*{#1})}}
\newrefformat{eqn}{\savehyperref{#1}{Eq.~(\ref*{#1})}}
\newrefformat{lem}{\savehyperref{#1}{Lemma~\ref*{#1}}}
\newrefformat{event}{\savehyperref{#1}{Event~\ref*{#1}}}
\newrefformat{def}{\savehyperref{#1}{Definition~\ref*{#1}}}
\newrefformat{line}{\savehyperref{#1}{Line~\ref*{#1}}}
\newrefformat{thm}{\savehyperref{#1}{Theorem~\ref*{#1}}}
\newrefformat{tab}{\savehyperref{#1}{Table~\ref*{#1}}}
\newrefformat{corr}{\savehyperref{#1}{Corollary~\ref*{#1}}}
\newrefformat{cor}{\savehyperref{#1}{Corollary~\ref*{#1}}}
\newrefformat{sec}{\savehyperref{#1}{Section~\ref*{#1}}}
\newrefformat{app}{\savehyperref{#1}{Appendix~\ref*{#1}}}
\newrefformat{assum}{\savehyperref{#1}{Assumption~\ref*{#1}}}
\newrefformat{asm}{\savehyperref{#1}{Assumption~\ref*{#1}}}
\newrefformat{asp}{\savehyperref{#1}{Assumption~\ref*{#1}}}
\newrefformat{ex}{\savehyperref{#1}{Example~\ref*{#1}}}
\newrefformat{fig}{\savehyperref{#1}{Figure~\ref*{#1}}}
\newrefformat{alg}{\savehyperref{#1}{Algorithm~\ref*{#1}}}
\newrefformat{rem}{\savehyperref{#1}{Remark~\ref*{#1}}}
\newrefformat{conj}{\savehyperref{#1}{Conjecture~\ref*{#1}}}
\newrefformat{prop}{\savehyperref{#1}{Proposition~\ref*{#1}}}
\newrefformat{proto}{\savehyperref{#1}{Protocol~\ref*{#1}}}
\newrefformat{prob}{\savehyperref{#1}{Problem~\ref*{#1}}}
\newrefformat{claim}{\savehyperref{#1}{Claim~\ref*{#1}}}
\newrefformat{que}{\savehyperref{#1}{Question~\ref*{#1}}}
\newrefformat{op}{\savehyperref{#1}{Open Problem~\ref*{#1}}}
\newrefformat{fn}{\savehyperref{#1}{Footnote~\ref*{#1}}}

\def \epsilon {\varepsilon}

\newcommand{\dd}{\,\mathrm d} 
\title{Near-Optimal Regret in U-Calibration for Every Proper Loss}
\author{
Rafael Frongillo\thanks{University of Colorado Boulder and Gensyn. Email: \texttt{raf@colorado.edu}.}
\and
Haipeng Luo\thanks{University of Southern California. Email: \texttt{haipengl@usc.edu}.}
\and
Nishant A. Mehta\thanks{University of Victoria. Email: \texttt{nmehta@uvic.ca}.}
\and
Jon Schneider\thanks{Google Research. Email: \texttt{jschnei@google.com}.}
}
\date{December 2026}

\begin{document}
\maketitle
\thispagestyle{empty}
\begin{abstract}

U-calibration studies online forecasting algorithms whose predictions can be consumed by any unknown downstream agent, guaranteeing sublinear regret simultaneously for all proper loss functions.
While initial U-calibration algorithms achieve $O(\sqrt T)$ regret (after $T$ rounds) for every bounded proper loss, which is worst-case optimal for the class, recent work developed new algorithms which also simultaneously adapt to easy losses, giving the optimal $O(\log T)$ regret for smooth losses such as squared loss.
A central question remains, however: is it possible for a single algorithm to achieve the minimax optimal regret for every proper loss $\ell$?
Upon contemplating this question, one quickly encounters a major hurdle: the minimax regret rate for an arbitrary loss is not even known in the literature!

In this work, we make significant progress towards answering this question.
Specifically, we propose a single algorithm which simultaneously achieves, up to a $K\log T$ factor (where $K$ is the number of labels), the optimal regret for every proper loss, bounded or not.
As a by-product of this result, we also provide the first general and simple characterization of the minimax regret for an arbitrary proper loss.
Moreover, 
we further show that the gap $K\log T$ can be removed in many common cases, establishing truly universal optimality of our algorithm for these loss classes.
\end{abstract}

\clearpage
\tableofcontents
\thispagestyle{empty}

\newpage
\setcounter{page}{1}
\section{Introduction}\label{sec:intro}

Recent advances in online learning have explored a setting in which probabilistic forecasts are generated for use by arbitrary downstream decision makers, often referred to as ``prediction as a service''. 
Rather than tailoring its predictions to a particular decision problem, the forecasting algorithm must accommodate an unknown user who chooses actions based on the forecasts and whose utility depends on the realized outcomes. 
A central objective in this framework is to provide trustworthy forecasts that are reliable from the perspective of \textit{every} such user. For example, the forecasts should enable any downstream decision maker to achieve low regret, the central goal of U-calibration~\citep{kleinberg2023u-calibration} and more generally omniprediction~\citep{gopalan2022omnipredictors, garg2024oracle}.

Specifically, we consider the following sequential multiclass forecast problem.
At time $t=1,\ldots,T$, a forecaster (randomly) announces a distribution
$P_t\in\Delta_K=\cbr{p\in\mathbb R_+^K: \|p\|_1=1}$ which represents their belief of the probability of seeing each of the $K$ possible outcomes/labels. 
Simultaneously, an adversary chooses the actual outcome
$i_t\in[K]$ for this round that could depend on the history (but not $P_t$).  
Finally, the outcome $i_t$ is revealed to the forecaster.
Given a \textit{proper} loss $\ell:\Delta_K\times[K]\to\mathbb R\cup\{+\infty\}$, that is, a loss such that truthfully reporting the ground truth minimizes the expected loss:
\begin{equation}
 \E_{i\sim q}\sbr{\ell(q, i)} \le \E_{i\sim q}\sbr{\ell(p, i)},
 \quad \forall p,q \in \Delta_K,
 \label{eq:proper-def}
\end{equation}
we define the expected regret of the forecaster with respect to this loss as
\begin{equation}
 \Reg_\ell(T)
 =\E\sbr{\sum_{t=1}^T \ell(P_t,i_t)
   -\inf_{p\in\Delta_K}\sum_{t=1}^T\ell(p,i_t)},
 \label{eq:regret-intro}
\end{equation}
which is the difference between the total loss of the forecaster and that of the best fixed prediction.

The goal of U-calibration~\citep{kleinberg2023u-calibration} is to ensure small regret $\Reg_\ell(T)$ for a large class of proper losses \textit{simultaneously}, so that the predictions are trustworthy for a large family of downstream agents who care about different losses in their applications.
Initial work on U-calibration shows that this goal is indeed achievable: there exist loss-independent algorithms such that $\Reg_\ell(T) = O(\sqrt{KT})$ simultaneously for all bounded proper losses~\citep{kleinberg2023u-calibration, luo2024optimal}, which is worst-case optimal.

However, more recent studies show that a more ambitious goal is achievable: there exist more adaptive algorithms such that, in addition to the aforementioned worst-case optimal guarantee, ensures logarithmic (in $T$) regret for ``easier'' losses such as the squared loss or more generally smooth proper losses~\citep{frongillo2026toward, dewasurendra2026dirichlet}.
These developments suggest an even more
ambitious question that motivates our work: 

\begin{quote}
\textit{Is it possible to achieve the minimax optimal regret bound for \underline{every proper loss} simultaneously via \underline{one single loss-independent algorithm}?}    
\end{quote}

Upon contemplating this question, one quickly notices a major obstacle: we do not even have a full characterization of the minimax optimal regret for every proper loss!
Indeed, while certain losses (such as $0$-$1$ loss, squared loss, and log loss) are well-studied in the literature with their optimal regret fully characterized, we are not aware of work that studies the minimax regret for an arbitrary proper loss. 
In particular, given an arbitrary proper loss, there are no known explicit and efficient algorithms that achieve the minimax regret, let alone achieving this for all proper losses simultaneously via one single algorithm.

In this work, we make significant progress towards answering this question and provide a surprisingly positive answer. 
Informally, our main results are the following (the formal versions of both \pref{thm:intro} and \pref{thm:intro_characterization} appear as \pref{thm:main}).

\begin{theorem}[Informal main result]
\label{thm:intro}
There exists one single loss-independent algorithm that, up to a factor of $K\log T$, achieves the minimax regret for every proper loss simultaneously. 
\end{theorem}

As an immediate corollary of this main result, we also provide the following simple characterization of the minimax regret for each proper loss up to a factor of $K\log T$.

\begin{theorem}[Informal characterization]
\label{thm:intro_characterization}
For any proper loss $\ell$, let $F(q) = -\E_{i \sim q}[\ell(q, i)]$ be the (negative) Bayes risk of $\ell$ and define (with $\Mult(T, q)$ being the multinomial distribution)

$$L_F(T)=T\sup_{q\in\Delta_K}
 \left\{\E_{M\sim\Mult(T,q)}\sbr{F(M/T)}-F(q)\right\}.$$
Then any forecaster must incur at least $\Omega(L_{F}(T))$ regret in the worst case when measured against loss $\ell$, and the algorithm of \pref{thm:intro} incurs at most $O((K\log T)L_{F}(T))$ regret.
\end{theorem}

There is also a simple interpretation of $L_{F}(T)$ as the optimal regret achievable when the outcome each round is drawn independently from the distribution $q$ (for the worst $q$).  
To the best of our knowledge, this (approximate) characterization of the optimal regret rate for an arbitrary proper loss was previously unknown.

We make two further comments about the gap $K\log T$.
First, in the general multiclass case, we give a tighter analysis covering some special loss families of interests.
These bounds show that the same algorithm achieves the optimal regret up to a lower-order term or even just a universal constant (see Propositions~\ref{prop:bounded}--\ref{prop:holder}). Examples include any bounded losses, quadratic losses, mixable losses (such as the log loss), losses whose univariate form has a Lipschitz or more generally H\"older gradient, and others. 
However, we also show that generally, our algorithm can indeed suffer a gap of $K$ compared to the optimal regret (\pref{thm:full-K-gap}). 

Second, for the heavily studied binary case ($K=2$), our result is therefore optimal up to a $\log T$ factor.
We moreover show that one can typically remove this $\log T$ factor either by improving the upper bound (\pref{thm:intro-rv}) or lower bound (\pref{thm:intro-log-gap}).
In particular, we give a family of examples whose minimax regret is $T^{1-a}$ for any $a\in(0,1)$, and our algorithm achieves them all simultaneously (\pref{prop:intro-tsallis}). 
To our knowledge, any specific regret rate higher than $\Theta(\sqrt{T})$ was previously unknown for this  problem.
Coming back to the $\log T$ gap, we remark that
there are cases where both $\Theta(L_{F}(T))$ and $\Theta(L_{F}(T)\log T)$ are the correct optimal rates, and it remains an interesting open question whether our algorithm has the exact tight dependence on $T$ for all possible losses.

\subsection{Technical overview}
\label{subsec:overview}
\paragraph{Algorithm.}
We start by describing our algorithm, which is extremely simple and in fact a Laplace smoothed variant of the algorithm of~\cite{dewasurendra2026dirichlet}.
Specifically, 
let $e_1, \ldots, e_K$ be the standard basis vectors and $\one$ be the all-ones vector in $\R^K$.
With $N_t = \sum_{s=1}^t e_{i_t}$ being the vector of label counts through round $t$, 
the algorithm of~\cite{dewasurendra2026dirichlet} simply draws the prediction $P_t$ for round $t>1$ from the Dirichlet distribution $\Dir(N_{t-1})$; 
here and in our own analysis, when $a \in \R_{\geq 0}$ has some components equal to 0, we use the convention that sampling $P \sim \Dir(a)$ means sampling from the lower-dimensional Dirichlet distribution induced from the non-zero components of $a$ and then setting the other coordinates of $P$ to zero. 
As mentioned, \cite{dewasurendra2026dirichlet} showed that this simple algorithm achieves $\Reg_\ell(T) = O(\sqrt{KT})$ for all bounded proper losses and at the same time logarithmic regret for smooth losses such as the squared loss.

Our first observation is that this algorithm could fail completely for unbounded losses such as the log loss $\ell(p, i) = -\log p_i$,
because $P_t$ always has zero weight for labels that have not shown up yet.
To fix this, we simply perform Laplace smoothing, that is, add one hallucinated outcome for every label from the very beginning. 
With $a_t = N_{t-1} + \one$ being the total label counts (including the hallucinated ones) at the beginning of round $t$, our algorithm samples $P_t$ from $\Dir(a_{t})$; see \pref{alg:main} for the pseudocode.

\begin{algorithm}[t]
\caption{A loss-independent algorithm that is near-optimal for every proper loss}
\label{alg:main}
\textbf{Initialize:} $a_1=\one\in\R^K$.

\For{$t=1,\ldots,T$}{
Draw $P_t\sim\Dir(a_{t})$ as the prediction for round $t$.

Observe $i_t\in[K]$ and set $a_{t+1}= a_{t}+e_{i_t}$.
}
\end{algorithm}

\subsubsection{Analysis overview}
\paragraph{Preliminary.}
To analyze our algorithm, we recall that every proper loss $\ell$ admits a convex-potential representation:
\begin{equation}
 \ell(p,i)=-F(p)-\ip{g(p)}{e_i-p},
 \qquad g(p)\in\partial F(p),
 \label{eq:canonical}
\end{equation}
for a convex function $F : \Delta_K \rightarrow \R$; see,  e.g., \citet[Theorem~2]{gneiting2007strictly} ($-F$ is often called the univariate form or Bayes risk of $\ell$).\footnote{
We do not allow $F$ to take the value $+\infty$ for two reasons: first, if the Bayes risk $-F$ ever equals $-\infty$, then the comparator (see \eqref{eq:comparator}) have cumulative loss $-T \infty$; second, allowing $F$ to equal $+\infty$ allows for situations like $F(p) = -\log p_1$, for which $L_F(T)$ (which we will show to be a minimax lower bound on the expected regret) is equal to $+\infty$ since there are multinomial random variables that, with positive probability, have no outcomes from class 1.}
Since adding an affine function to $F$ only adds $p$-independent terms to $\ell$ and consequently does not change the regret, 
we adopt the following normalization convention (that is without loss of generality):
\begin{equation}\label{eq:normalization}
F\rbr{\one/K}=0,\quad g\rbr{\one/K}=\zero,
\end{equation}
which, together with convexity, implies $F(p)\ge0$ for all $p\in\Delta_K$.

Let $\hat p_T = \frac{N_T}{T}$ be the final empirical average outcome.
Due to propriety, the benchmark in the regret definition \pref{eq:regret-intro} is equal to 
\begin{equation}\label{eq:comparator}
\inf_{p\in\Delta_K}\sum_{t=1}^T\ell(p,i_t)=\sum_{t=1}^T\ell(\hat p_T,i_t) = -TF(\hat p_T),    
\end{equation}
which is independent of the choice of the subgradient $g$.
On the other hand, since the forecast of our algorithm has a density over $\Delta_K$, and a convex function $F$ must be differentiable almost everywhere,
the loss of our algorithm is also independent of the choice of the subgradient $g$.
Therefore, in all subsequent discussions, we treat $\ell$ as a function parametrized by $F$ solely and write it as $\ell_F$.
We also let $\Reg_F$ be the shorthand of $\Reg_{\ell_F}$.
Since our regret bounds hold for any outcome sequences $i_1, \ldots, i_T$ (adaptively chosen or not), 
we fix the outcome sequence so that the expectation in the definition of the regret is only with respect to the randomness of the algorithm's forecasts $P_1, \ldots, P_T$.

\paragraph{Regret decomposition.}
The starting point of our analysis is the count-deletion identity of~\citet[Lemma~2]{dewasurendra2026dirichlet}.

\begin{lemma}[Lemma~2 of~\citet{dewasurendra2026dirichlet}]
\label{lem:deletion}
For any proper loss $\ell_F$, $a\in \R_{>0}^K$, and $i\in[K]$, we have
\begin{equation}
 \E_{P\sim\Dir(a+e_i)}\sbr{\ell_F(P,i)}
 =\Lambda_F(a)-\Lambda_F(a+e_i),
 \label{eq:deletion}
\end{equation}
where $\Lambda_F$ is the Dirichlet potential defined as
\begin{equation}
 \Lambda_F(a)=\|a\|_1\E_{P\sim\Dir(a)}\sbr{F(P)}.
 \label{eq:Lambda}
\end{equation}
\end{lemma}

This lemma is useful since it provides a simple way to bound the loss/regret of a cheating strategy that plays $P_{t+1}$ in round $t$,
commonly referred to as the Be-the-Perturbed-Leader (BTPL) strategy (if we see \pref{alg:main} as a Follow-the-Perturbed-Leader (FTPL) strategy).
Indeed, the loss of BTPL in round $t$ is exactly $\E_{P\sim\Dir(a_{t+1})}\sbr{\ell_F(P,i_t)}=\E_{P\sim\Dir(a_{t}+e_{i_t})}\sbr{\ell_F(P,i_t)}$,
which equals to the one-step Dirichlet potential decrease $\Lambda_F(a_{t})-\Lambda_F(a_{t+1})$ according to \pref{lem:deletion}.
Summing over all rounds and telescoping then leads to the following regret decomposition.

\begin{lemma}[Regret decomposition]
\label{lem:decomposition}
For any proper loss $\ell_F$, the regret of \pref{alg:main} can be decomposed as
\begin{equation}
 \Reg_F(T)
 = \underbrace{\Lambda_F(\one)
       -\Lambda_F(N_T+\one)+TF(\hat p_T)}_{\text{BTPL regret}}
   +\underbrace{\sum_{t=1}^T\delta_F^{i_t}(a_t)}_{\text{stability}},
 \label{eq:regret-decomp}
\end{equation}
where $\delta_F^i(a) = \E_{P\sim\Dir(a)}\sbr{\ell_F(P,i)} -\E_{P\sim\Dir(a+e_i)}\sbr{\ell_F(P,i)}$.
\end{lemma}

Note that by definition, the term $\delta_F^{i_t}(a_t)$ is exactly  $\E\sbr{\ell_F(P_t, i_t)-\ell_F(P_{t+1}, i_t)}$ and hence the standard stability term in the literature that compares the loss between FTPL and that of BTPL.

\paragraph{An intermediate bound on BTPL.}
We point out that for the unsmoothed version of the algorithm~\citep{dewasurendra2026dirichlet}, 
Jensen's inequality immediately implies that the BTPL regret term is nonpositive and thus can be dropped.
For our smoothed version of the algorithm, however,
this term measures the penalty introduced by the hallucinated outcomes.
Indeed, we develop the following intermediate bound on this term.

\begin{lemma}[BTPL regret]
\label{lem:BTPL}
The BTPL regret term in \eqref{eq:regret-decomp} is at most
$\Lambda_F(\one)+V_F(T)$ where
\begin{equation}
 V_F(T)=T\sup_{p\in\Delta_K}
   \left\{F(p)-F\!\left(\frac{Tp+\one}{T+K}\right)\right\}.
 \label{eq:V-definition}
\end{equation}
\end{lemma}
Such penalty is intuitively small; for example, in \pref{prop:bounded}, we show that if the loss $\ell_F$ has a bounded diameter, then both $\Lambda_F(\one)$ and $V_F(T)$ are of order $O(K)$.

\paragraph{An intermediate bound on stability.}
On the other hand, the way we bound the stability term $\delta_F^i$ is where we significantly deviate from~\citet{dewasurendra2026dirichlet} and one of our main contributions.
To express stability in a form that keeps track of the observed
label, we define the following function that focuses on the effect of one label $i$ only while fixing the direction of the other $K-1$ labels.
More specifically, for any $i\in[K]$ and $r \in \Delta_K$ such that $r_i=0$, define $f_{i,r}: [0,1] \rightarrow \R$ as
\begin{equation}\label{eq:f_def}
 f_{i,r}(x)=F(xe_i+(1-x)r).
\end{equation}
For a count vector $a \in \R_+^K$, we also let $a_{-i} \in\R_+^K$ be the vector obtained by replacing the $i$-th coordinate of $a$ by $0$.
We then develop the following intermediate bound on the stability term:
\begin{lemma}[Stability]
\label{lem:stability}
For any $i \in [K]$ and $a \in \R_{>0}^K$, we have
$
0\le\delta_F^i(a)\le \frac{W_F^i(a)}{a_i}
$
where\footnote{Similar to earlier discussion, $f_{i,R}$ is differentiable almost everywhere, and the non-differentiable points do not matter under the expectation.} 
\begin{equation}
 \begin{split}
 W_F^i(a)
 &=\|a\|_1\;\E_{R\sim\Dir(a_{-i})}\sbr{\Cov_{X\sim\Beta(a_i,\|a_{-i}\|_1)}
                  \bigl(f'_{i,R}(X),X\bigr)}.
\end{split}
 \label{eq:W-definition}
\end{equation}
\end{lemma}

To understand the meaning of $W_F^i(a)$, it is helpful to consider the following equivalent form (simply based on the definition of covariance):
\begin{equation}
 \begin{split}
 W_F^i(a)
 &=\frac{\|a\|_1}{2}\E_{R,X,Y}\sbr{
  \bigl(f'_{i,R}(X)-f'_{i,R}(Y)\bigr)(X-Y)} \\
  &=\frac{\|a\|_1}{2}\E_{R,X,Y}\sbr{
  D_{f_{i,R}}(X, Y) + D_{f_{i,R}}(Y, X)}
 \end{split}
 \label{eq:W-definition2}
\end{equation}
where $R$ is drawn from $\Dir(a_{-i})$, $X$ and $Y$ are two independent samples of $\Beta(a_i,\|a_{-i}\|_1)$, and $D_f$ is the Bregman divergence associated with the convex function $f$ (that is, $D_f(x,y) = f(x)-f(y)-f'(y)(x-y)$).
Therefore, $W_F^i(a)$ can be interpreted as a symmetric Bregman curvature, averaged over the beta fluctuation of coordinate $i$ and over the other
coordinates' Dirichlet distribution.  
It is also helpful to consider the special binary case with only two labels ($K=2$):
suppose $i=1$ in this case; then $R$ is always $(0,1)$ and $f_{i,r}(x) = F((x, 1-x))$, making $f_{i,r}$ the standard form of the convex potential for the binary case that takes only one input (the forecast for label $1$) and $W_F^i(a)$ the symmetric Bregman curvature of this potential.

From the above lemma, we see that the stability term is bounded by terms of the form $W_F^i(a)$. The next lemma immediately gives a bound on $W_F^i(a)$ by bounding the covariance terms in \eqref{eq:W-definition}. Let $B_n f$ be the $n$-th \emph{Bernstein polynomial} for $f$ (see, e.g., \cite{phillips2003bernstein}), defined as a mapping on domain $[0, 1]$ via $B_n f(p) = \E_{S \sim \Bin(n,p)} [ f(S/n) ]$ (where $\Bin$ stands for the binomial distribution).

\begin{lemma}\label{lem:window}
Let $a, m \geq 1$ and $n = a + m$ be integers. If $f : [0, 1] \rightarrow \R$ is continuous and convex and $X \sim \Beta(a, m)$, then for a universal constant $C_0$,
\begin{align}
\Cov(f'(X), X) 
\leq C_0 \sup_{x \in [0,1]}
     \left\{
         B_n f(x)
- f(x)
     \right\} .
\label{eq:window}
\end{align}
\end{lemma}

The upper bound in the lemma is (up to $C_0$) the largest Bernstein approximation gap. As will see in our main result Theorem~\ref{thm:main}, a similar Bernstein approximation gap (of $F$, using \emph{multivariate} Bernstein polynomials) is the key term in our general upper and lower bounds on the regret.

We briefly sketch how the covariance term in \eqref{eq:window} can be upper bounded in terms of a Bernstein approximation gap. Another way to write the covariance of $f'(X)$ with $X$ is by relating $f$ to its Bernstein polynomial $B_n f$, letting us write the left-hand side of \eqref{eq:window} as the sum of \emph{(i)} the covariance of $(f - B_n f)'(X)$ with $X$ and \emph{(ii)} the covariance of $(B_n f)'(X)$ with $X$. Note that \emph{(i)} can be viewed as an inner product between $(f - B_n f)'(X)$ and another functional that we think of as a base measure. At a high level, an integration by parts argument gives a new expression that, for a different base measure, has $(f - B_n f)(X)$ instead of its derivative. For \emph{(ii)}, it is possible to use Stein's identity for the beta distribution~\citep{dobler2015stein} to express the covariance term as $\E [ X (1 - X) (B_n f)''(X) ]$.\footnote{This is a major result that we use throughout our work; we introduce it in Section~\ref{sec:proofs}.}  We can then use a rather remarkable result of \cite{sanguesa2001lower} (see Lemma~\ref{lem:sanguesa} in Appendix~\ref{app:bernstein}) for Bernstein polynomials which shows that 
$\sup_{x \in [0, 1]} x (1 - x) |(B_n f)''(x)|$ is at most a universal constant times $\sup_{x \in [0,1]} \left\{ B_n f(x) - f(x) \right\}$.

\paragraph{A common final bound on both BTPL and stability.}
Given the intermediate bounds on the BTPL regret (\pref{lem:BTPL}) and on the stability term (Lemmas~\ref{lem:stability} and~\ref{lem:window}),
our main result is that both of them can be further upper bounded by a fundamental quantity that characterizes the minimax regret for loss $\ell_F$.

\begin{theorem}[Formal main result]
\label{thm:main}
For any convex function $F$, $i\in[K]$, and $a\in\fN_+^K$, we have
\[
V_F(T)+\Lambda_F(\one) =  O\rbr{K\log(T)L_F(T)}
\quad\text{and}\quad
W_F^{i}(a) = O\rbr{L_F(\|a\|_1)},
\]
where (with $\Mult$ being the multinomial distribution)
\begin{equation}
 L_F(T)=T\sup_{q\in\Delta_K}
 \left\{\E_{M\sim\Mult(T,q)}\sbr{F(M/T)}-F(q)\right\}.
 \label{eq:L-definition}
\end{equation}
Consequently, for $T \geq K$, \pref{alg:main} ensures $\Reg_F(T) = O\rbr{K\log(T)L_F(T)}$ for every proper loss $\ell_F$ simultaneously.
Moreover, fixing a proper loss $\ell_F$, for any forecaster, there exists a sequence of outcomes $i_1, \ldots, i_T$ such that $\Reg_F(T) \geq L_F(T)$.
\end{theorem}

Note that $\E_{M\sim\Mult(T,q)}\sbr{F(M/T)}$ is a multivariate Bernstein polynomial approximation of $F$ (see e.g.,~\citet{feng1992asymptotic});
hence, $L_F(T)$ is ($T$ times) the largest approximation gap, which is always nonnegative due to Jensen's inequality.
It is easy to see its connection to the minimax regret for loss $\ell_F$ from the lower bound side: if the outcome sequences $i_1, \ldots, i_T$ are i.i.d. drawn from $q \in \Delta_K$, then by propriety, the optimal forecaster should predict $P_t=q$ for all $t$, leading to expected regret exactly $T\rbr{\E_{M\sim\Mult(T,q)}\sbr{F(M/T)}-F(q)}$.
Taking the worst case $q$ thus proves $\Reg_F(T) \geq L_F(T)$.

The more surprising part is the upper bound: both the BTPL regret and the stability term can be bounded in terms of $L_F(T)$. We offer some insight into how this is possible. The term $V_F(T)$ (arguably the more major term in BTPL's regret bound) is small provided the magnitude of $g$ is never large. Since $g(\one/K) = 0$, controlling the smoothness of $F$ suffices to keep the gradient small. This smoothness control is done by $L_F(T)$ (which follows from the aforementioned theorem of  \citep{sanguesa2001lower}). For the stability term, for a given stochastic smoothing (which is what each of BTPL and FTPL do), as $F$ becomes less smooth, the gap between BTPL and FTPL should increase. Technically, we upper bound each round's contribution to this gap by terms of the form $W_F^i(a)$, which, as we explain immediately after Lemma~\ref{lem:window}, are controlled by Bernstein approximation gaps. 

Together, we have thus shown that, up to a factor of $K\log T$, the Bernstein approximation gap $L_T(F)$ fully characterizes the minimax regret, and that our algorithm achieves the near-optimal regret for every proper loss simultaneously.
Also note that depending on the structure of $F$, $L_T(F)$ can be of any sublinear order $o(T)$; see examples from \pref{prop:holder} and \pref{prop:intro-tsallis}.

\subsubsection{Improved bounds for special families}
Can the remaining gap of a $K\log T$ factor be closed?
Unfortunately, for the algorithm we study, the answer turns out to be no in general.

\begin{theorem}[$K$-gap is real]
\label{thm:full-K-gap}
For $K\ge3$, consider the loss function $\ell_F$ with a convex potential $F(p)=1-\rbr{K\min_{j\in[K]} p_j}^{\frac{1}{K}}$.
Then, for the outcome sequence $\underbrace{1, 1, \ldots, 1}_{\text{$T-K+1$ ones}}, 2, \dots, K$, \pref{alg:main} suffers regret $\Reg_F = \Omega(K T^{1-\frac{1}{K}})$.
On the other hand, the minimax regret for this loss is $\Theta(T^{1-\frac{1}{K}})$.
\end{theorem}

We leave the question of achieving exactly the optimal regret for every proper loss as an interesting future direction.
On the other hand, however, we emphasize that our algorithm is in fact already optimal up to a lower-order term or even just a universal constant for many common loss families.
These results are obtained via analyzing the intermediate bounds of \pref{lem:BTPL} and \pref{lem:stability} directly and are presented as several propositions below.

\begin{proposition}[Bounded losses]
\label{prop:bounded}
Consider a loss $\ell_F$ with diameter at most $B$, that is, $|\ell_F(p, i) - \ell_F(q, i)| \leq B$ for any $i\in[K]$ and $p,q\in\Delta_K$. 
We have
\begin{align*}
\Lambda_{F}(\one) \leq B K, \quad V_{F}(T) \leq B K, \quad\text{and}\quad
W_{F}^i(a) \leq B\sqrt{a_i}, \;\forall i\in[K], a\in\R_+^K.
\end{align*}
Therefore, \pref{alg:main} ensures $\Reg_F = O(B\sqrt{KT})$.
Moreover, for any forecaster and $B>0$, there exists a proper loss with diameter $B$ and an outcome sequence such that $\Reg_F = \Omega(B\sqrt{KT})$.
\end{proposition}

We note that this recovers a result of~\citet{luo2024optimal} that was achieved via a different type of FTPL algorithm.

\begin{proposition}[Quadratic losses]\label{prop:quadratic}
Consider the quadratic potential $F_H(p)=\frac{1}{2}(p-\frac{\one}{K})^\top H(p-\frac{\one}{K})$ for some positive semidefinite matrix $H\in \R^{K\times K}$ and define $A_H = \frac{1}{2}\sup_{q\in\Delta_K}\rbr{d_H^\top q - q^\top H q}$ where $d_H$ is the vector of diagonal entries of $H$.
We have
\[
\Lambda_{F_H}(\one) \leq A_H, \quad V_{F_H}(T) \leq 8A_H K, \quad\text{and}\quad
W_{F_H}^i(a) \leq \frac{8A_H a_i}{\|a\|_1+1}, \;\forall i\in[K], a\in\R_+^K.
\]
Therefore, \pref{alg:main} ensures $\Reg_{F_H}(T)=O(A_H(\log T + K))$.
Moreover, for any forecaster, there exists an outcome sequence such that $\Reg_{F_H}(T)=\Omega(A_H\log T)$.
\end{proposition}

We note that quadratic potential we consider here is equivalent to the standard one $\frac{1}{2}p^\top H p$;
we only add an affine term such that the normalization in \pref{eq:normalization} holds.
The standard squared loss (a.k.a.~Brier loss) thus corresponds to taking $H$ as the identity matrix, in which case $A_H$ is simply $\frac{1}{2}(1-1/K)=\Theta(1)$ and the lower bound condition of \pref{prop:quadratic} trivially holds.
Also note that for a general $H$, 
the Bernstein approximation gap $\E_{M\sim\Mult(T,q)}\sbr{F(M/T)}-F(q)$ is exactly $\frac{1}{2}\inner{H, \Cov(M/T)} = \frac{1}{2T}\inner{H, \diag(q)-qq^\top} = \frac{1}{2T}\rbr{d_H^\top q - q^\top H q}$, and thus $L_{F_H}(T) = A_H$.
In light of the lower bound $\Omega(A_H\log T)$ from \pref{prop:quadratic}, we see that the general lower bound $\Reg_{F} \geq L_F(T)$ from \pref{thm:main} can be loose sometimes in terms of logarithmic factors.

\begin{proposition}[Mixable losses]
\label{prop:mixable}
Consider a loss $\ell_F$ that is $\beta$-mixable, that is, $\Phi-\beta F$ is
convex over $\Delta_K$ where $\Phi(p)=\sum_{i\in[K]} p_i\log p_i+\log K$ is the log loss potential. 
We have
\[
\Lambda_{F}(\one) \leq \frac{K}{\beta}, \quad V_{F}(T) \leq O\rbr{\frac{K}{\beta}\log T}, \quad\text{and}\quad
W_{F}^i(a) \leq \frac{1}{\beta}, \;\forall i\in[K], a\in\R_+^K.
\]
Therefore, \pref{alg:main} ensures $\Reg_{F}(T)=O\rbr{\frac{K}{\beta}\log T}$.
Moreover, for any forecaster and any $\beta > 0$, there exists a $\beta$-mixable loss $\ell_F$ and an outcome sequence such that $\Reg_{F}(T)=\Omega\rbr{\frac{K}{\beta}\log T}$.
\end{proposition}

We note that the mixability condition we use here is taken from~\citet[Theorem~10]{van2012mixability} and is equivalent to the original one of~\citet{vovk1990aggregating} under standard regularity conditions.
The log loss $\ell_\Phi$ is a canonical example of $1$-mixable losses,
and the worst-case loss used in the lower bound statement of \pref{prop:mixable} is exactly the scaled log loss $\frac{1}{\beta}\ell_\phi$.
We also point out that the condition discussed in~\citet[Lemma~2]{luo2024optimal} is a special case of mixability, and thus our result recovers and generalizes theirs via a different algorithm.

\begin{proposition}[H\"older gradients]
\label{prop:holder}
Consider a loss $\ell_F$ that satisfies, for some $\alpha \in [0,1]$ and $G >0$, the following H\"older condition for the subgradient $g$ of $F$:
\begin{equation}
 \|g(p)-g(q)\|_{\sp}
 \le G\|p-q\|_1^\alpha,
 \quad\text{where } 
 \|v\|_{\sp}= \frac{1}{2}\rbr{\max_i v_i - \min_i v_i}.
 \label{eq:holder-condition}
\end{equation}
We have
\[
\Lambda_{F}(\one) \leq O\rbr{GK^{1-\alpha}}, \quad V_{F}(T) \leq 4GK, \quad\text{and}\quad
W_{F}^i(a) \leq O\rbr{\frac{G a_i^{(1+\alpha)/2}}{(\|a\|_1+1)^\alpha}}, \;\forall i\in[K], a\in\R_+^K.
\]
Therefore, \pref{alg:main} ensures $\Reg_{F}(T)=O_\alpha\rbr{G(KT)^{(1-\alpha)/2}+GK}$ if $\alpha \in [0,1)$ and $\Reg_{F}(T)=O\rbr{G\log T+GK}$ if $\alpha=1$.
Moreover, for any forecaster and any $\alpha \in [0,1)$ and $G>0$, there exists a loss $\ell_F$ that satisfies \pref{eq:holder-condition} and an outcome sequence such that $\Reg_{F}(T)=\Omega\rbr{G(KT)^{(1-\alpha)/2}}$.
\end{proposition}

We note that when $\alpha=1$, the condition \pref{eq:holder-condition} states that $g$ and hence $\ell_F$ are Lipschitz,
and our logarithmic regret bound recovers the result of~\citet[Theorem~3]{luo2024optimal} (up to an additive $GK$ term) that was achieved by the Follow-the-Leader algorithm.
For a general $\alpha \in [0,1)$, one example that satisfies \pref{eq:holder-condition} is $F(p) \propto G\sum_{i\in[K]}|p_i-\frac{1}{K}|^{1+\alpha}$, which is also the worst-case loss we use to prove the lower bound statement of \pref{prop:holder}.
This example also shows that, depending on the structure of the loss, the minimax regret of this problem can be of any order between $\log T$ and $\sqrt{T}$.

\subsubsection{Tight regret bounds in the binary case}

We further investigate when the upper and lower bounds match up to constants in $T$, with $K=2$ (multiclass extensions are possible but generally have weaker control of the $K$ dependence than above). 
All proofs of this subsection can be found in \pref{app:tight_bounds_binary}.
Throughout, we write $R_F^*(T)$ for the minimax regret.

The logarithmic gap in our general bound comes from accumulating stability terms.
For potentials whose curvature is bounded near $0$ and $1$, our refined analysis (\pref{thm:tr-accumulation}) gives
\[
 \Reg_F(T)=O\!\left(
   \log T+\sum_{t=1}^T\frac{L_F(t)}t
 \right).
\]

We say $L_F$ is \emph{regularly varying}~\citep{bingham1987regular} with index $\rho$ if $L_F(\lfloor\lambda x\rfloor)/L_F(\lfloor x\rfloor)\to\lambda^\rho$ as $x\to\infty$ through the reals, for every fixed $\lambda>0$.
When $\rho>0$, both $\sum_{t\le T}L_F(t)/t$ and $\log T$ are $O(L_F(T))$, so the refined bound is of order $L_F(T)$; the same holds if $L_F$ is merely comparable to a regularly varying function, i.e., $L_F(T)\asymp A(T)$ with $A$ regularly varying.

\begin{theorem}[Sharp regret under regular variation]
\label{thm:intro-rv}
Suppose $F'$ is absolutely continuous on $[0,1]$, $F''$ is bounded near $0$ and $1$, and $L_F$ is regularly varying with index $\rho>0$.
Then
\[
 R_F^*(T)=\Theta(L_F(T)),\qquad
 \Reg_F(T)=O(L_F(T)).
\]
More generally, it suffices that $L_F(T)\asymp A(T)$ for some $A$ regularly varying with index $\rho>0$.
\end{theorem}

Since only comparability with a regularly varying function is needed, this is a fairly weak condition: intuitively, it only rules out pathological examples whose growth oscillates between different rates as $T\to\infty$.
We illustrate with symmetric examples such as $F(p)=|p-1/2|^\beta$, $1<\beta<2$, for which $R_F^*(T)\asymp L_F(T)\asymp T^{1-\beta/2}$, attained by \pref{alg:main}.
One can use this family to construct even more exotic examples: for instance, $F(p)=|p-1/2|^\beta(\log(C/|p-1/2|))^\gamma$, with $\gamma \in \R$ and $C$ large, has minimax regret $\Theta(T^{1-\beta/2}(\log T)^\gamma)$ (see Appendix~\ref{app:tr-symmetric}).
Regular variation is likely a useful construct for boundary singularities as well, which violate the endpoint condition of \pref{thm:intro-rv}; to simplify exposition, we instead give a direct proof for the Tsallis family of losses.

\begin{proposition}[Unbounded Tsallis losses]
\label{prop:intro-tsallis}
For every fixed $0<a<1$, the potential $F_a(p)=-p^a-(1-p)^a$ induces an unbounded binary proper loss with
\[
 L_{F_a}(T)\asymp R_{F_a}^*(T)\asymp T^{1-a},
\]
and \pref{alg:main} achieves this rate.
\end{proposition}

Thus even this elementary binary family has minimax regret $\omega(\sqrt T)$ when $0<a<1/2$, and polynomial rates arbitrarily close to linear as $a\downarrow0$.
These are properties of fixed losses, without any horizon-dependent parameters.
This is a different parameter regime from previous logarithmic Tsallis forecasting bounds, which treat orders in $[1,2]$~\citep{fichtl2026calibeating}.

On the other hand,
at index $\rho=0$, a sharper lower bound is needed: squared loss already has $L_F(T)=\Theta(1)$ but minimax regret $\Theta(\log T)$.
Following the quadratic-loss lower-bound argument, which goes back to \citet{takimoto2000minimax} \citep[see also][Section~7.3]{abernethy2009stochastic}, we use non-i.i.d.\ label laws in the minimax dual, obtained by mixing i.i.d.\ biases.
The argument applies to general proper losses, and gives matching rates for quadratic loss, log loss, and the following example. 

\begin{theorem}[A logarithmic gap in the i.i.d.\ lower bound]
\label{thm:intro-log-gap}
The potential $F(p)=(p-1/2)^2\log(e/|p-1/2|)$, continuously extended at $1/2$, induces a bounded continuous proper loss satisfying
\[
 L_F(T)=\Theta(\log T),\qquad
 R_F^*(T)=\Theta((\log T)^2).
\]
\pref{alg:main} achieves $O((\log T)^2)$ regret.
\end{theorem}

Note that here our algorithm remains minimax optimal in $T$. 
We do not currently know a fixed binary proper loss for which our algorithm fails to attain the minimax dependence on $T$.

\subsection{Related work}
\citet{kleinberg2023u-calibration} were the first to propose the concept of U-calibration and show that $\Reg_\ell=O(K\sqrt{T})$ regret simultaneously for all bounded proper losses is possible. 
\citet{luo2024optimal} improved the bound to $\Reg_\ell=O(\sqrt{KT})$, which is worst-case optimal.
Additionally, they studied how to achieve logarithmic regret for special families of ``easy'' losses, such as those that are Lipschitz.
As mentioned, these results are subsumed by our \pref{prop:mixable} and \pref{prop:holder}.
Importantly, while all our results are achieved by one single algorithm (\pref{alg:main}), 
their logarithmic regret results are achieved by a different algorithm (that is, the Follow-the-Leader algorithm) compared to their $O(\sqrt{KT})$ result (which was achieved by an improved variant of the Follow-the-Perturbed-Leader algorithm of~\citet{kleinberg2023u-calibration}).

Motivated by this gap, \citet{frongillo2026toward} were the first to investigate the possibility of achieving the optimal regret for every proper loss via one single algorithm.
While they did not fully address this question, very promising progress was made: they developed yet another Follow-the-Perturbed-Leader algorithm with the so-called self-concordant noise and showed that, it achieves $O(K^{5/4}\sqrt{T})$ regret for all bounded losses and at the same time $O(\gamma\log T + \gamma \sqrt{K}\log K)$ regret for all $\gamma$-smooth and bounded losses (such as the squared loss).
We note that smooth losses are necessarily Lipschitz as well, so their logarithmic regret result is also subsumed by our \pref{prop:holder}.
In addition, they also showed that their algorithm achieves logarithmic regret when $F(p)=c\sum_{i\in[K]} p_i^{1+\alpha}$ for some normalization constant $c>0$ and $\alpha \in (0,1)$ (which makes the induced loss $\ell_F$ non-Lipschitz).
This result is also subsumed by our \pref{prop:mixable} since it can be verified that $\ell_F$ in this case is $\frac{1}{c(\alpha+1)\alpha}$-mixable.

Following up~\citet{frongillo2026toward}, \citet{dewasurendra2026dirichlet} improved the $O(K^{5/4}\sqrt{T})$ bound to $O(\sqrt{KT})$ while maintaining the logarithmic regret for smooth losses.
As mentioned, their algorithm, called Dirichlet Follow-the-Leader, motivates the design of our Laplace smoothed variant (\pref{alg:main}).
Despite the similarity of our algorithm and the starting point of our analysis that uses their count-deletion lemma (\pref{lem:deletion}),
the rest of our analysis significantly deviates from theirs.
In fact, unlike~\citet{frongillo2026toward}, \citet{dewasurendra2026dirichlet} was not able to prove logarithmic regret for losses such as the aforementioned example $F(p)=c\sum_{i\in[K]} p_i^{1+\alpha}$, and they mentioned in their conclusion that the algorithm might not be suitable for such losses.
Our work shows that the algorithm (or rather a slight variant of it) is not only suitable for such losses, but in fact also near-optimal for every proper loss, fully resolving the central question in this line of work. \section{Analysis}
\label{sec:proofs}

Throughout the analysis, we adopt the notation 
$u = \one / K$ (uniform distribution), 
$\lambda_T = K / (T + K)$, 
and $A_T p := (T p + \one) / (T + K)
= u + (1 - \lambda_T) (p - u)$. 
Note that the Dirichlet parameters used by \pref{alg:main} are strictly positive.

We begin by presenting two highly useful identities.
First, for $a_j > 0$ and $n = \|a\|_1$,
$P \sim \Dir(a)$ has mean $\E\sbr{P_i} = a_i / n$ and satisfies the tilted-law identity
\begin{align}
\frac{d\Dir(a+e_i)}{d\Dir(a)}(P) = \frac{n P_i}{a_i}.
\label{eq:tilt-density}
\end{align}

Second, the following version of Stein's lemma for the beta distribution is pivotal for many of our results. The result is adapted from Proposition 4.1 of \cite{dobler2015stein}.
\begin{lemma} \label{lem:stein}
Let $b, m > 0$ with $n = b + m$, and let $X \sim \Beta(b, m)$. If $\phi : [0, 1] \rightarrow \R$ is continuous on $[0, 1]$ and locally absolutely continuous on $(0, 1)$ with $\E [ |X (1 - X) \phi'(X)| ] < \infty$, then 
\begin{align}
\E \sbr{ X (1 - X) \phi'(X) }
= \E \sbr{ (n X - b) \phi(X) } 
= n \Cov \sbr{ \phi(X), X } .
 \label{eq:beta-stein}
\end{align}
\end{lemma}

\subsection{Count deletion and regret decomposition}
In this subsection, we prove the intermediate results from Section~\ref{subsec:overview}, which reduce the regret of \pref{alg:main} to a BTPL regret term and a stability term.
We begin with the count-deletion identity of \citet{dewasurendra2026dirichlet}, which writes the expected loss of a Dirichlet forecast that has already counted the outcome $i$ as a decrease in the Dirichlet potential $\Lambda_F$. We include a short proof for completeness.

\begin{lemmarestate}[Lemma~2 of~\citet{dewasurendra2026dirichlet} (\pref{lem:deletion})]
For any proper loss $\ell_F$, $a\in \R_{>0}^K$, and $i\in[K]$, we have
\begin{equation*}
 \E_{P\sim\Dir(a+e_i)}\sbr{\ell_F(P,i)}
 =\Lambda_F(a)-\Lambda_F(a+e_i),
 \tag{\ref{eq:deletion}}
\end{equation*}
where $\Lambda_F(a)=\|a\|_1\E_{P\sim\Dir(a)}\sbr{F(P)}$ is the Dirichlet potential.
\end{lemmarestate}

\begin{proof}[Proof of Lemma~\ref{lem:deletion}]
Let $n = \|a\|_1$, $b = a_i$, $m = n - b$, and condition on $R \sim \Dir(a_{-i})$; the notation $a_{-i}$ is defined just prior to Lemma~\ref{lem:stability}. Let $f(x) = F(x e_i + (1 - x) R)$, and observe that $X \sim \Beta(b,m)$ implies that $X e_i + (1 - X) R \sim \Dir(a)$. From the Stein identity for the beta distribution (Lemma~\ref{lem:stein}),
\begin{align*}
\E_{X \sim \Beta(b, m)}\sbr{ X (1 - X) f'(X) }
= \E_{X \sim \Beta(b, m)}\sbr{ (n X - b) f(X) } .
\end{align*}
The likelihood ratio \eqref{eq:tilt-density} and the expression
$\ell_F(xe_i+(1-x)R,i)=-f(x)-(1-x)f'(x)$ give
\begin{align*}
 \begin{split}
 \E_{\Dir(a+e_i)}\sbr{\ell_F(P,i)}
 &=-\E_R\sbr{ \E_{X \sim \Beta(a_i + 1, n - a_i)}\sbr{f(X) + (1 - X) f'(X) \mid R}}\\
 &=-\frac{n}{b} \E_R\sbr{\E_{X \sim \Beta(a_i, n - a_i)}\sbr{X f(X) + X (1 - X) f'(X) \mid R}}\\
 &=-\frac{n}{b} \E_R\sbr{\E_{X \sim \Beta(a_i, n - a_i)}\sbr{((n + 1) X - b) f(X) \mid R}}\\
 &=n \E_{\Dir(a)}\sbr{F(P)}
   - (n+1) \E_{\Dir(a+e_i)}\sbr{F(P)} ,
 \end{split}
\end{align*}
which is the same as \eqref{eq:deletion}. 
\end{proof}

Since the BTPL forecast in round $t$ is drawn from $\Dir(a_t + e_{i_t})$, \pref{lem:deletion} writes each round's BTPL loss as a one-step decrease $\Lambda_F(a_t) - \Lambda_F(a_{t+1})$. Summing over rounds and telescoping gives the regret decomposition.

\begin{lemmarestate}[Regret decomposition (\pref{lem:decomposition})]
For any proper loss $\ell_F$, the regret of \pref{alg:main} can be decomposed as
\begin{equation*}
 \Reg_F(T)
 = \underbrace{\Lambda_F(\one)
       -\Lambda_F(N_T+\one)+TF(\hat p_T)}_{\text{BTPL regret}}
   +\underbrace{\sum_{t=1}^T\delta_F^{i_t}(a_t)}_{\text{stability}},
 \tag{\ref{eq:regret-decomp}}
\end{equation*}
where $\delta_F^i(a) = \E_{P\sim\Dir(a)}\sbr{\ell_F(P,i)} -\E_{P\sim\Dir(a+e_i)}\sbr{\ell_F(P,i)}$.
\end{lemmarestate}

\begin{proof}[Proof of Lemma~\ref{lem:decomposition}]
From propriety, $-\inf_{p \in \Delta_K} \sum_{t=1}^T \ell_F(p, i_t) = T F(\hat{p}_T)$. Using this fact and decomposing the loss of the forecaster (which is FTPL) in terms of BTPL gives
\begin{align*}
\Reg_\ell(T)
&= \E\sbr{\sum_{t=1}^T \ell_F(P_{t+1}, i_t)}
   + T F(\hat{p}_T)
   + \E\sbr{\sum_{t=1}^T \left( \ell_F(P_t, i_t) - \ell_F(P_{t+1}, i_t) \right)} \\
&= \sum_{t=1}^T 
       \E_{P \sim \Dir(a_t + e_{i_t})} \left[ \ell_F(P, i_t) \right] 
   + T F(\hat{p}_T)
   + \sum_{t=1}^T \delta_F^{i_t}(a_t) \\
&= \E \left[ \sum_{t=1}^T \bigl( \Lambda_F(a_t) - \Lambda_F(a_{t+1}) \bigr) \right] 
   + T F(\hat{p}_T)
   + \sum_{t=1}^T \delta_F^{i_t}(a_t) ,
\end{align*}
where the last line is from Lemma~\ref{lem:deletion} and $a_{t+1} = a_t + e_{i_t}$. Telescoping finishes the proof.
\end{proof}

We next bound the two terms of \eqref{eq:regret-decomp} separately, starting with the BTPL regret, which is the penalty introduced by the $K$ hallucinated outcomes.

\begin{lemmarestate}[BTPL regret (\pref{lem:BTPL})]
The BTPL regret term in \eqref{eq:regret-decomp} is at most
$\Lambda_F(\one)+V_F(T)$ where
\begin{equation*}
 V_F(T)=T\sup_{p\in\Delta_K}
   \left\{F(p)-F\!\left(\frac{Tp+\one}{T+K}\right)\right\}.
 \tag{\ref{eq:V-definition}}
\end{equation*}
\end{lemmarestate}

\begin{proof}[Proof of Lemma~\ref{lem:BTPL}]
The mean of $\Dir(N_T + \one)$ is $q=(T\hat p_T+\one)/(T+K)$, and so Jensen's inequality and the nonnegativity of $F$ gives $\Lambda_F(N_T + \one) = \E_{P \sim \Dir(N_T + \one)} [ F(P) ] \geq (T+K) F(q) \geq T F(q)$. Hence, $T F(\hat{p}_T) - \Lambda_F(N_T + \one) \leq T F(\hat{p}_T) - T F(q)$. Taking the supremum over $\hat{p}_T$ concludes the proof.
\end{proof}

It remains to control the stability term, which compares the losses of FTPL and BTPL in each round. The following lemma bounds each $\delta_F^i(a)$ by a covariance along the one-dimensional restriction $f_{i,R}$ of $F$ defined in \eqref{eq:f_def}.

\begin{lemmarestate}[Stability (\pref{lem:stability})]
For any $i \in [K]$ and $a \in \R_{>0}^K$, we have
$
0\le\delta_F^i(a)\le \frac{W_F^i(a)}{a_i}
$
where
\begin{equation*}
 W_F^i(a)
 =\|a\|_1\;\E_{R\sim\Dir(a_{-i})}\sbr{\Cov_{X\sim\Beta(a_i,\|a_{-i}\|_1)}
                  \bigl(f'_{i,R}(X),X\bigr)}.
 \tag{\ref{eq:W-definition}}
\end{equation*}
\end{lemmarestate}

\begin{proof}[Proof of Lemma~\ref{lem:stability}]
For $a\in(0,\infty)^K$, let $n= \|a\|_1$, $b=a_i$ and $m = n - b$. Let $R \sim \Dir(a_{-i})$, and define the random function 
$h(x)=\ell_F(xe_i+(1-x)R,i)=-f(x)-(1-x)f'(x)$.
The likelihood ratio \eqref{eq:tilt-density} gives
\begin{align*}
\delta_F^i(a) 
&= \E_R \left[ 
      \E_{X \sim \Beta(b, n - b)} [ h(X) \mid R ] 
      - \E_{X \sim \Beta(b + 1, n - b)} [ h(X) \mid R ]
  \right] \\
&= \E_R \left[ 
       \E_{X \sim \Beta(b, n - b)} [ h(X) \mid R ] 
       - \frac{n}{b} \E_{X \sim \Beta(b, n - b)} [ X h(X) \mid R ]
   \right] 
= -\frac{n}{b} \E_R\sbr{\Cov(h(X),X)}.
\end{align*}
We first show the upper bound. From basic algebra, we have
\begin{equation}
 \frac{W_F^i(a)}b-\delta_F^i(a)
 =\frac n b\E_R\sbr{\Cov(Xf'(X)-f(X),X)}\ge0,
 \label{eq:window-slack}
\end{equation}
where nonnegativity follows by observing that $x\mapsto xf'(x)-f(x)$ is non-decreasing (see Lemma~\ref{lem:convexity-helper-1} in Appendix~\ref{app:helper} for a proof) and applying Chebyshev's sum inequality. 
This proves the upper bound on $\delta_F^i(a)$. 
We now show that $\delta_F^i(a) \geq 0$. 
For any realization of $R$, observe that 
$-\Cov(h(X),X) = \Cov(f(X) + (1 - X) f'(X),X)$. From Lemma~\ref{lem:convexity-helper-2} in Appendix~\ref{app:helper}, the function $f(X) + (1 - X) f'(X)$ is non-decreasing, and so Chebyshev's sum inequality implies that this covariance term is nonnegative. Hence, $\delta_F^i(a) \geq 0$. 
 \end{proof}

Together, Lemmas~\ref{lem:decomposition}, \ref{lem:BTPL}, and~\ref{lem:stability} bound the regret in terms of $\Lambda_F(\one)$, $V_F(T)$, and $W_F^i(a_t)$. In the next subsection, we bound each of these quantities in terms of $L_F(T)$.

\subsection{The minimax comparison}

Since we already sketched the proof of \pref{lem:window} in \pref{sec:intro}, we defer the full proof to \pref{app:bernstein}.
To prove the main result, we need the following useful lemma that conveniently allows us to replace all the $L_F(\cdot)$ complexity terms appearing in our analysis by the complexity $L_F(T)$. Its full proof can also be found in \pref{app:bernstein}.

\begin{lemma}[Multinomial scale comparison]
\label{lem:scale-comparison}
For integers $1 \leq n \leq m$ and finite convex $F$, it holds that $L_F(n) \leq 78 L_F(m)$. 
Consequently, for $T \geq K$,
\begin{equation}
 \sup_{K \leq n \leq K + T} L_F(n) \leq 78 L_F(T) .
 \label{eq:scale-result}
\end{equation}
\end{lemma}

\begin{proof}[Proof (Sketch)]
We sketch the proof of $L_F(n) \leq 78 L_F(m)$ for $n \leq m$ as this is the more interesting part of the proof. 
Consider a sequence of generations (in the population sense), where each generation has $m$ individuals. Generation 0 is drawn from $q$ and has empirical distribution $Q_0$. For each successive generation $j$, each of the $m$ individuals has a single parent that is chosen uniformly at random from the previous generation. In this way, generation $j$ is drawn from the empirical distribution $Q_{j-1}$ and itself gives rise to empirical distribution $Q_j$. 
Tracing back to the initial generation, Generation 0, each child has a single initial ancestor. Now, if we suppose that the children of generation $j$ collectively have $A_j$ initial ancestors, and considering that each initial ancestor was drawn independently from $q$, it follows that conditional on $A_j$, the expectation of $F(Q_j)$ is equal to $B_{A_j} F(q)$. Thus, albeit with some randomness, we have established a link between $F(Q_j)$ and a Bernstein polynomial of $F$ evaluated at a (for now, random) index that can be less than $m$.

Using a balls and bins argument (if the current generation has $a$ initial ancestors, the next generation’s number of initial ancestors is the number of occupied bins when throwing $a$ balls into $m$ bins), we can show for any $h \geq 0$ that, conditional on $h$, the decrease in number of initial ancestors $A_h - A_{h+1}$ is at least $(A_h - 1)^2 / (4 m)$. This rate of decrease allows us to prove that for a suitably large index $j$ (we will choose $j$ to be of order $m/n$), it happens with constant probability at least $1/3$ that $A_j \leq n$. We then lower bound $\E [ F(Q_j) - F(q) ] = \E [ B_{A_j} F(q) - F(q) ]$ by $\frac{1}{3} (B_n F(q) - F(q))$ by using the fact that Bernstein approximation gaps are always nonnegative (to handle the case of $A_j > n$) and the fact that $B_r F(q) \geq B_n F(q)$ for $r \leq n$.

The last step is to relate $\E [ F(Q_j) ] - F(q)$. This can be done easily using the fact that for any $i \geq 0$ and letting $q = Q_{-1}$, we have $\E [ F(Q_i) \mid Q_{i-1} ] - F(Q_{i-1} ] \leq \frac{1}{m} L_F(m)$, by definition of $m$. So, from telescoping and taking an outer expectation, we get that $\E [ F(Q_j) ] - F(q) \leq (j + 1) \frac{1}{m} L_F(m)$, which is of order $\frac{n}{m} L_F(m)$ due to our choice of $j$.
\end{proof}

The next result of this section shows that all the terms contributing to the regret of BTPL are at most (up to $K\log T$ factor) $L_F(T)$. The full proof can be found in \pref{app:endpoint}.

\begin{lemma}[Bounding BTPL regret]
\label{lem:endpoint-comparison}
For $K \geq 2$, $T \geq 1$, and normalized finite continuous convex $F$,
\begin{equation}
 V_F(T) + \Lambda_F(\one)
 \leq C_1 K \log(eT) L_F(T)
 \label{eq:endpoint-comp}
\end{equation}
for a universal $C_1$.
\end{lemma}

\begin{proof}[Proof (Sketch)]
We briefly note that for sufficiently well-behaved convex functions $F$, the quantities $V_F(T)$ and $\Lambda_F(\one)$ are actually quite small (constant, or $O(K)$). Indeed, recall that

\begin{equation*}
 V_F(T)=T\sup_{p\in\Delta_K}
   \left\{F(p)-F\!\left(\frac{Tp+\one}{T+K}\right)\right\}.
\end{equation*}
\noindent
We can write $\frac{Tp + \one}{T+K} = p + \delta$, where $\delta = \frac{\one - Kp}{T+K}$ has norm $\|\delta\| = O_{K}(1/T)$. So if $F$ is $1$-Lipschitz, $V_F(T)$ is at most $O_{K}(1)$. (We more formally establish this in \pref{prop:bounded}).

The difficulty of establishing this lemma therefore comes from convex functions $F$ whose gradients explode at the boundary and whose corresponding proper losses are not necessarily bounded (such as the log loss). Here we will provide a high-level sketch of the main ideas required to bound $V_F(T)$ (it turns out that the bound on $\Lambda_{F}(\one)$ follows nearly immediately from \pref{lem:scale-comparison}).

The proof proceeds along two main steps. First, we reduce the problem of bounding $V_{F}(T)$ to the problem of upper bounding a specific chord gap $q f(1) + (1-q)f(0) - f(q)$ for the one-dimensional function $f$ formed by restricting $F$ to the segment from $v = (\one - p)/(K-1)$ (at $x = 0$) to $p$ (at $x = 1$), which passes through $p + \delta$. Secondly and more interestingly, we present a technique for upper bounding the chord gap of any (not necessarily convex) function in terms of the $\ell_{\infty}$ error of its Bernstein approximation. In particular, we show (\pref{lem:bernstein-barrier}) that for any function $f:[0,1] \rightarrow \mathbb{R}$ and any strictly concave ``regularizer'' $\phi : [0, 1] \rightarrow \mathbb{R}$ (with $\phi(0) = \phi(1) = 0$), we have that

\begin{equation*}
qf(1) + (1-q)f(0) - f(q) \leq \left(1 + \frac{\phi(q)}{\gamma}\right)\sup_{x \in [0, 1]}\left[(B_T f)(x) - f(x)\right],
\end{equation*}

\noindent
where $\gamma =\min_{1 \leq i \leq T-1}\left[\phi(i/T) - (B_{T}\phi)(i/T)\right]$ is the minimum Bernstein error of the regularizer $\phi$ over the $1/T$-discretization of the interior of $[0, 1]$. The supremum on the right hand side (the $\ell_{\infty}$ Bernstein error of $f$) is at most $L_{F}(T)/T$ by \pref{lem:bernstein-to-multi-bernstein}. We eventually choose $\phi(q)$ to be the binary entropy function $h(q)$, for which $\gamma \geq 1/(12T)$ (\pref{lem:entropy-grid-drop}), so that $T$ times the chord gap at $q$ is at most $(1 + 12 T h(q)) L_F(T)$. The $K\log T$ approximation factor comes from evaluating this chord gap at $q \approx 1 - K/T$, where $Th(q) = O(K\log T)$.
\end{proof}

These two results allow us to establish our main theorem.

\begin{proof}[Proof of Theorem~\ref{thm:main}]
For the upper bound, starting with the regret decomposition in Lemma~\ref{lem:decomposition}, we first bound the BTPL regret term and then bound the stability term. To bound BTPL's regret, we use Lemmas~\ref{lem:BTPL} and~\ref{lem:endpoint-comparison} to get that the BTPL's regret is at most 
$V_F(T) + \Lambda_F(\one) \leq C_1 K \log(eT) L_F(T)$ for a universal constant $C_1$.

Next is the stability term. We use the shorthand $n_t = \|a_t\|_1$. Lemmas~\ref{lem:stability} and~\ref{lem:window}, and Lemma~\ref{lem:bernstein-to-multi-bernstein} (with $f = f_{i,R}$, $p = e_i$, and $v = R$) give
\begin{align*}
\delta_F^{i_t}(a_t) 
\leq \frac{W_F^{i_t}(a_t)}{a_{t,i_t}} 
&\leq C_0 \frac{n_t}{a_{t,i_t}} \cdot 
   \E_{R \sim \Dir(a_{t,-i_t})} \left[ 
       \sup_{x \in [0,1]} \left\{
           \E_{S \sim \Bin(n_t,x)}\sbr{ f_{i_t,R}(S/n_t)}
           -f_{i_t,R}(x) 
       \right\}
   \right] \\
&\leq C_0 \frac{n_t}{a_{t,i_t}} \cdot
      \E_{R \sim \Dir(a_{t,-i_t})} \left[ 
          \sup_{p \in \Delta_K} \left\{
              \E_{M \sim \Mult(n_t,p)}\sbr{ F(M/n_t) } - F(p)
          \right\}
      \right] 
\,\,\,\,\,= \frac{C_0 L_F(n_t)}{a_{t,i_t}} .
\end{align*}
Now, since $K \leq n_t = K + t - 1 < K + T$, Lemma~\ref{lem:scale-comparison} gives 
$L_F(n_t) \leq 78 L_F(T)$ and hence $\delta_F^{i_t}(a_t) \leq \frac{78 C_0 L_F(T)}{a_{t,i_t}}$.

Each occurrence of class $i$ has its corresponding iterates $a_{t,i} = 1, 2, \ldots, N_{T,i}$ in order, so 
\begin{align*}
\sum_{t = 1}^T \delta_F^{i_t}(a_t)
\leq 78 C_0 L_F(T) \min\{ T, K \log(e T) \}
\leq C K \log(e T) L_F(T)
\end{align*}
for a universal constant $C$. 

Next, we prove the lower bound. 
Fix $q\in\Delta_K$ and draw the labels $i_t$ independently from $q$.
Here $\Reg_F(T;i_{1:T})$ denotes the algorithm's expected regret
for the fixed, oblivious label sequence $i_{1:T}$.
Conditional on the past and the learner's randomization,
properness yields
$\E_{i_t\sim q}\sbr{\ell_F(P_t,i_t)}\ge-F(q)$.
The empirical counts have law $M\sim\Mult(T,q)$; taking the
expectation of the comparator \eqref{eq:comparator} gives
\[
 \E_{i_{1:T}\sim q^T}\sbr{\Reg_F(T;i_{1:T})}
 \ge T\left(\E\sbr{F(M/T)}-F(q)\right).
\]
Take the supremum over $q$.  Since the displayed average is over
label sequences, some deterministic sequence attains at least this
value for each forecaster.
\end{proof}

\subsection{Special Loss Families}
Here we give the principal calculations; the 
lower bound details (including the proof for \pref{thm:full-K-gap}) are in \pref{app:families}.

\begin{proof}[Proof of \pref{prop:bounded}]
We first bound $W_F^i(a)$ for arbitrary $i \in [K]$, then bound the stability term in the regret decomposition given by Lemma~\ref{lem:decomposition}, and finally bound the terms $\Lambda_F(\one)$ and $V_F(T)$ (which, from Lemma~\ref{lem:BTPL}, bound BTPL's regret). 
Fix $r \in \Delta_K$ with $r_i = 0$, and let $p_x = x e_i + (1 - x) r$.  At almost every $x \in (0,1)$, by using the canonical loss representation \eqref{eq:canonical} of $\ell_F$, one can verify that
\begin{align*}
f'_{i,r}(x)
= \sum_{j \neq i} r_j \ell_F(p_x, j) - \ell_F(p_x, i) .
\end{align*}
From the loss diameter assumption, each outcome loss in the above expression can vary by at most $B$ as $x$ changes; hence, 
$\sup_{x, y \in (0,1)} |f'_{i,r}(x) - f'_{i,r}(y)| \leq 2 B$. Thus
$\Var(f'_{i,r}(X)) \leq B^2$ for $X \sim \Beta(a_i, \|a\|_1 - a_i)$. Cauchy-Schwarz and the formula for the variance of a beta distribution give
\begin{align*}
\Cov(f'_{i,r}(X),X) 
\leq B \sqrt{\Var(X)}
= \frac{B}{\|a\|_1} \sqrt{\frac{a_i (\|a\|_1 - a_i)}{\|a\|_1 + 1}} 
\leq \frac{B}{\|a\|_1} \sqrt{a_i} .
\end{align*}
Taking the expectation with respect to $R$ in \eqref{eq:W-definition} gives $W_F^i(a) \leq B \sqrt{a_i}$. Finally, by \pref{lem:stability}, \begin{align*}
 \sum_{t=1}^T \delta_F^{i_t}(a_t)
 \leq B \sum_{i=1}^K \sum_{j=1}^{N_{T,i}} j^{-1/2}
 \leq 2 B \sqrt{KT}.
\end{align*}

We now bound $\Lambda_F(\one)$ and $V_F(T)$. 
First, letting $u$ be the uniform distribution, our assumptions that $F(u) = 0$ and $g(u) = \zero$ imply that $\ell_F(u, i) = 0$, so the diameter bound from the proposition statement implies that 
$|\ell_F(p, i)| \leq B$. Propriety gives 
$F(p) = \sum_{i=1}^K p_i \bigl( \ell_F(u,i) - \ell_F(p,i) \bigr) \leq B$; hence, $\Lambda_F(\one)\leq B K$. 
For bounding $V_F(T)$, first, since $g_i(p) - g_j(p) = \ell_F(p,j) - \ell_F(p,i)$, the span seminorm $\|g(p)\|_{\sp} = \frac{1}{2} \bigl( \max_i g_i(p) - \min_i g_i(p) \bigr)$ satisfies the bound $\|g(p)\|_{\sp}\leq B/2$; we will use this bound momentarily. 
Now, let $v = p - u$ and define the linear function $z : [0, 1] \rightarrow \Delta_K$ as $z(s) = u + s \cdot (p - u) = u + s \cdot v$, so that $z(1-\lambda_T) = A_T p$ and $z(1) = p$. 
Then, for any $p$ in the interior of $\Delta_K$, integrating along the path $z$ from $A_T p$ to $p$ gives (using $g(u) = \zero$)
\begin{align*}
F(p) - F(A_T \, p)
= \int_{1 - \lambda_T}^1 \langle g(u + s \cdot v), v \rangle \dd s 
&\leq \|v\|_1 \int_{1 - \lambda_T}^1 \|g(u + s \cdot v)\|_{\sp} \dd s \\
&\leq \frac{B}{2} \|v\|_1 \int_{1 - \lambda_T}^1 \dd s \\
&= \frac{B}{2} \|p-u\|_1 \lambda_T ,
\end{align*}
where the first inequality is from Lemma~\ref{lem:span-seminorm} in Appendix~\ref{app:helper} which shows that for, any $x \in \R^K$, that $\langle x, v \rangle \leq \|x\|_{\sp} \|v\|_1$. 
Since $\|p - u\|_1 \leq 2$, 
continuity extends the above inequality to the boundary and gives 
\begin{align*}
V_F(T)
\leq B T \cdot \frac{K}{T + K} 
\leq B K .
\end{align*}

For the lower bound, apply Theorem 2 of \cite{luo2024optimal}, scaling the loss appropriately.
\end{proof}

\begin{proof}[Proof of \pref{prop:quadratic}]
We first give some setup that will be useful for most of the proof. 
Let $d_H:=\operatorname{diag}(H)$ denote the vector of diagonal
entries of $H$, and define $\|v\|_H^2 := v^\top Hv$.  The variance
functional in the statement can be written as
\begin{align*}
\begin{split}
Q_H(q)
:= \trace \left( H(\operatorname{Diag}(q) -q q^\top) \right)
= d_H^\top q - q^\top H q 
= \frac12\sum_{j,k=1}^K q_j q_k \|e_j - e_k\|_H^2 .
\end{split}
\end{align*}
Thus $A_H = \frac{1}{2} \sup_{q \in \Delta_K} Q_H(q)$, 
$Q_H(q) \geq 0$, and $Q_H(e_j) = 0$. Expanding the quadratic
term also gives, for $p, r \in \Delta_K$ and $0 \leq \theta \leq 1$, the mixture identity
\begin{align}
Q_H((1-\theta)p+\theta r)
= (1 - \theta) Q_H(p) + \theta Q_H(r) 
  + \theta (1 - \theta) \|p - r\|_H^2 .
\label{eq:quadratic-mixture}
\end{align}

With the setup in place, we now give an exact expression for $L_{F_H}(T)$. 
For $M \sim \Mult(T, q)$, the covariance of $M/T$ is
$(\operatorname{Diag}(q) - q q^\top) / T$.  Thus
\begin{align*}
\E\sbr{ (M/T)^\top H (M/T)} - q^\top H q
= Q_H(q) / T .
\end{align*}
Hence,
\begin{align*}
T \cdot \left( \E\sbr{ F_H(M / T) } - F_H(q) \right) = Q_H(q) / 2 ,
\end{align*}
which proves $L_{F_H}(T) = A_H$.

Next, we bound $\Lambda_{F_H}(\one)$. For $P \sim \Dir(\one)$, observe that $\E [ P ] = u$ and hence
\begin{align*}
\Lambda_{F_H}(\one)
= K \E \left[ (P - u)^\top H (P - u) ])\right] 
= K \trace \left( \E \left[ (P - u) (P - u)^\top \right] H \right) 
= K \trace \left( \Cov(P) H \right) ,
\end{align*}
Using the well-known formula for the covariance matrix of a Dirichlet distribution,\footnote{See, e.g., equation (2.93) on page 84 of \cite{ng2011dirichlet}} it can be verified that $\Cov(P) = \left( \operatorname{Diag}(u) - u u^\top \right) / (K + 1)$. Hence,
\begin{align}
\Lambda_{F_H}(\one)
= \frac {K}{2 (K + 1)} Q_H(u)
\leq A_H ,
\label{eq:quadratic-startup}
\end{align}
as desired. 

We now bound $V_{F_H}(T)$. Since $A_T \, p = (1 - \lambda_T) p + \lambda u$, it follows that $A_T \, p - u = (1 - \lambda_T) (p - u)$, and hence
$F_H(p) - F_H(A_T \, p) = (2 \lambda_T - \lambda_T^2) F_H(p)$. 
By convexity, $\sup_{p \in \Delta_K} F_H(p) = \max_{j \in [K]} F_H(e_j)$. 
For $q^{(j)} = (e_j + u) / 2$, \eqref{eq:quadratic-mixture} gives
\begin{align*}
Q_H(q^{(j)})
= \frac{1}{2} Q_H(u) + \frac{1}{4} \| e_j - u \|_H^2
\geq \frac{1}{2} F_H(e_j) .
\end{align*}
Since $Q_H(q_j) \leq 2 A_H$, we have $\max_{j \in [K]} F_H(e_j) \leq 4 A_H$. Consequently
\begin{align}
V_{F_H}(T)
= T (2 \lambda_T - \lambda_T^2) \max_{j \in [K]} F_H(e_j) 
\leq 8 A_H \frac{T K}{T + K} .
\label{eq:quadratic-terminal}
\end{align}

It remains to bound the window term $W_{F_H}^i(a)$ for fixed $i \in [K]$ and $a \in (0, \infty)^K$. Let $b = a_i$, $n = \|a\|_1$, $m = n - b$. Next, we define $r \in \Delta_K$ such that $r_i = 0$ and, $r_j = a_j / m$ for $j \neq i$. Along the ray
$x e_i + (1 - x) R$, the derivative $f'_{i,R}(x)$ is affine in $x$,
with slope $\|e_i - R\|_H^2$. Since
$\Var(X) = b m / \left( n^2 (n + 1) \right)$ for
$X \sim \Beta(b, m)$, the window term is equal to
\begin{equation}
\begin{split}
W_{F_H}^i(a)
&= n \E_{R \sim \Dir(a_{-i})} \left[ 
         \E \left[ f'_{i,R}(X) \cdot (X - \E [ X ] ) \mid R \right]
     \right] \\
&= n \E_{R \sim \Dir(a_{-i})} \left[ 
         \E \left[ X \|e_i - R\|_H^2 \cdot (X - \E [ X ] ) \mid R \right]
     \right] \\
&= n \Var(X)
   \cdot \E_{R \sim \Dir(a_{-i})}\sbr{ \|e_i - R\|_H^2 } . 
\end{split}
\label{eq:quadratic-window-exact}
\end{equation}
For each realization of $R$, the mixture identity
\eqref{eq:quadratic-mixture} gives
\begin{align*}
\|e_i - R\|_H^2 
= 4Q_H \left( \frac{e_i + R}{2} \right) - 2 Q_H(R) 
\leq 8 A_H .
\end{align*}
Thus
\begin{align}
W_{F_H}^i(a) 
\leq 8 A_H \frac{a_i (n - a_i)}{n (n + 1)} .
\label{eq:quadratic-window-bound}
\end{align}
In \pref{alg:main}, $\|a_t\|_1 = K + t - 1$; \pref{lem:stability}
and $n - a_i \leq n$ now imply the following bound on the stability term:
\begin{align*}
\sum_{t=1}^T \delta_{F_H}^{i_t}(a_t)
\leq 8 A_H \sum_{t=1}^T \frac{1}{K + t}
\leq 8 A_H \log(1 + T / K) .
\end{align*}
Combining \eqref{eq:quadratic-startup},
\eqref{eq:quadratic-terminal}, and the bound on the stability term with
\pref{lem:BTPL} proves the upper bound in \pref{prop:quadratic}.
The lower bound proof is deferred to \pref{app:families}.
\end{proof}

\begin{proof}[Proof of \pref{prop:mixable}]
Let $C = \Phi - \beta F$ and $u$ be the uniform distribution over $[K]$. Note that $C$ is convex and satisfies both $C(u) = 0$ 
and 
$C \geq 0$. 
We begin by obtaining an expression for $\E\sbr{\Phi(P)}$. To do so, we need some setup. For a random variable $X \sim \Beta(a, m)$, it is well-known that $\E [ \log X ] = \psi(a) - \psi(a + m)$, where $\psi$ is the digamma function. For any positive integer $n$, it holds that $\psi(n) = H_{n-1} - \gamma$, where $H_n = \sum_{j=1}^n \frac{1}{j}$ is the $n$-th harmonic number and $\gamma$ is the Euler-Mascheroni constant. With the setup out of the way, observe that 
\begin{align*}
\E_{P \sim \Dir(\one)} \sbr{\Phi(P)} 
&= \log K + \E_{P \sim \Dir(\one)} \left[ \sum_{i=1}^K P_i \log P_i \right] \\
&= \log K + K \, \E_{P \sim \Dir(\one)} \left[ P_1 \log P_1 \right] \\
&= \log K + K \, \E_{X \sim \Beta(1, K-1)} \left[ X \log X \right] \\
&= \log K + \E_{X \sim \Beta(2, K-1)} \left[ \log X \right] && (\text{change of measure via \eqref{eq:tilt-density}}) \\
&= \log K + \psi(2) - \psi(K+1) \\
&= \log K + H_1 - H_K \\
&= \log K + 1 - H_K .
\end{align*}
Consequently, using $C \geq 0$,
\begin{equation}
 \Lambda_F(\one)
 \le\frac{\Lambda_\Phi(\one)}\beta
 =\frac K\beta(\log K+1-H_K)\le\frac K\beta.
 \label{eq:mixable-startup}
\end{equation}

Next, for $a \in \R_+^K$, we will see how both $W_\Phi^i(a) = 1$ and $W_F^i(a) \leq \frac{1}{\beta} W_\Phi^i(a)$. 
Let $n = \|a\|_1$ and $m = n - a_i$, and let $R \sim \Dir(a_{-i})$. Then, defining $\phi_{i,R} : [0, 1] \rightarrow \R$ analogously to $f_{i,R}$, so that $\phi_{i,R}(x) = \Phi(x e_i + (1 - x) R)$, we have
\begin{align*}
\phi'_{i,R}(x)
=\log \frac{x}{1 - x} - \sum_{j \neq i} R_j \log R_j .
\end{align*}
Note that the second term is constant in $x$. 
For $X \sim \Beta(a_i, m)$, the beta Stein identity (Lemma~\ref{lem:stein}) applied to the log odds gives
\begin{align*}
W_\Phi^i(a) 
= n \Cov\left( \log \frac {X}{1 - X}, X \right)
= \E\sbr{ X (1 - X) \left( \frac{1}{X} + \frac{1}{1 - X} \right) } 
= 1 .
\end{align*}
Next, from linearity, $W_C^i(a) = W_\Phi^i(a) - \beta W_F^i(a)$. Also, $\phi_{i,R} - \beta f_{i,R}$ is convex since $C$ is convex, which implies that $\phi'_{i,R} - \beta f'_{i,R} \geq 0$ and so, from Chebyshev's sum inequality, $W_C^i(a) \geq 0$ (as well as $W_F^i(a) \geq 0$). Taken together, we have
\begin{equation}
0 \leq W_F^i(a) \leq \frac{1}{\beta}
\qquad \text{and} \qquad
0 \leq \delta_F^i(a) \leq \frac{1}{\beta a_i} .
\label{eq:mixable-window}
\end{equation}
where the latter inequality is from Lemma~\ref{lem:stability}. 
In \pref{alg:main}, the successive values of $a_{t,i}$ in
rounds with $i_t = i$ are $1, \ldots, N_{T,i}$. The regret decomposition \eqref{eq:regret-decomp}, Lemma~\ref{lem:BTPL}, \eqref{eq:mixable-startup}, \eqref{eq:mixable-window} give
\begin{equation}
\Reg_F(T)\le V_F(T)
+ \frac{1}{\beta} \left( K + \sum_i H_{N_{T,i}} \right) .
\label{eq:mixable-window-regret}
\end{equation}

Finally, we bound the terminal term $V_F(T)$. Convexity and minimality of $C$ at $u$ (in particular, $C(u) = 0$) imply that 
$C(p) \geq C(A_T \, p)$. Hence, $V_F(T) \leq V_\Phi(T) / \beta$. It remains to upper bound $\Phi(p) - \Phi(A_T \, p)$. To this end, note that the function $D(p) = \Phi(p) - \Phi(A_T \, p)$ is convex on the simplex; indeed, on the interior of the simplex its 
Hessian is diagonal, with entries 
$1 / p_i - (1 - \lambda_T)^2 / (A_T \, p)_i$ that (from simple algebra) are nonnegative. 
Its maximum is therefore attained at a vertex, where, for any $j \in [K]$,
\begin{align*}
D(e_j) = \log(T + K) - \frac{T + 1}{T + K} \log(T + 1) .
\end{align*}
The above expression is equal to 
$V_\Phi(T) / T$ 
and 
can be re-expressed (in a form that happens to be a binary entropy) as
\begin{align*}
\frac{K-1}{T+K} \log(T+K) + \frac{T+1}{T+K} \log \frac{T+K}{T+1} 
\leq \frac{K-1}{T+K} \log(e (T+K)) .
\end{align*}
Hence,
\begin{align}
V_F(T) \leq \frac{T (K-1)}{\beta (T + K)} \log(e (T + K)).
\label{eq:mixable-terminal}
\end{align}
Finally,
$H_j\le1+\log(1+j)$ and concavity of the logarithm give
$\sum_{i=1}^K H_{N_{T,i}} \leq K \bigl( 1 + \log(1 + T / K) \bigr)$.
Combining this bound with \eqref{eq:mixable-window-regret} gives $\Reg_F(T) = O(K \log(e T) / \beta)$, as desired. 

For the lower bound, take the log loss, which is $\beta$-mixable for $\beta = 1$. It is known (see, e.g., Theorem 2 of \cite{xie2000asymptotic}) that the minimax regret is  $O(K \log T)$. For a lower bound with general $\beta \leq 1$, one can scale the log loss by $\frac{1}{\beta}$.
\end{proof}

\begin{proof}[Proof of \pref{prop:holder}]
We first bound $V_F(T)$. 
Let $v = p - u$ and define the linear function $z : [0, 1] \rightarrow \Delta_K$ as $z(s) = u + s \cdot (p - u) = u + s \cdot v$, so that $z(1-\lambda_T) = A_T p$ and $z(1) = p$. 
Then, for any $p$ in the interior of $\Delta_K$, integrating along the path $z$ from $A_T p$ to $p$ gives (using $g(u) = \zero$)
\begin{align*}
F(p) - F(A_T \, p)
= \int_{1 - \lambda_T}^1 \langle g(u + s \cdot v), v \rangle \dd s 
&= \int_{1 - \lambda_T}^1 \langle g(u + s \cdot v) - g(u), v \rangle \dd s \\
&\leq \|v\|_1 \int_{1 - \lambda_T}^1 \|g(u + s \cdot v) - g(u)\|_{\sp} \dd s \\
&\leq G \|v\|_1^{1+\alpha} \int_{1 - \lambda_T}^1 s^\alpha \dd s \\
&= \frac{G\|p-u\|_1^{1+\alpha}}{1+\alpha}
    \bigl( 1 - (1 - \lambda_T)^{1 + \alpha} \bigr) ,
\end{align*}
where the first inequality is from Lemma~\ref{lem:span-seminorm} in Appendix~\ref{app:helper}; that result shows that $\langle x, v \rangle \leq \|x\|_{\sp} \|v\|_1$ for any $x \in \R^K$.
Since $\|p - u\|_1 \leq 2$, 
continuity extends the above inequality to the boundary and gives 
\begin{align}
V_F(T)
\leq \frac{4 G T}{1 + \alpha}
      \left(
          1 - \left( \frac{T}{T + K} \right)^{1 + \alpha}
      \right) 
\leq 4 G\frac{T K}{T + K} 
\leq 4 G K , \label{eq:holder-V}
\end{align}
where the second inequality is from\footnote{Indeed, $h(\lambda) = \left( 1 - (1 - \lambda)^{1 + \alpha} \right) / (1 +\alpha) - \lambda$ has nonpositive derivative for $\lambda \in [0, 1]$ and hence is non-increasing, with maximum value $h(0) = 0$.} 
$\left( 1 - (1 - \lambda)^{1 + \alpha} \right) / (1 +\alpha) \leq \lambda$.

Next, we bound $W_F^i(a)$ which in turn will let us easily bound $\Lambda_F(\one)$. To this end, fix some $a \in (0,\infty)^K$ and $i \in [K]$, and
let $n = \|a\|_1$, $b = a_i$, $m = n - b$, $r = (1 + \alpha) / 2$, and
$\theta = (1 - \alpha) / 2$.  If
$p_x=xe_i+(1-x)R$, then $\|e_i-R\|_1=2$ and
$\|p_x-p_y\|_1=2|x-y|$.  Therefore,
\[
 |f'_{i,R}(x)-f'_{i,R}(y)|
 \le2^{1+\alpha}G|x-y|^\alpha
\]
when differentiability holds at $x$ and $y$ (recall that $f_{i,R}$ is differentiable almost everywhere from convexity of $f$). For independent $X, X' \sim \Beta(b,m)$, using the symmetrized form of $W_F^i(a)$ given in the first line of \eqref{eq:W-definition2}, 
applying Jensen's inequality (since $r \in [1/2, 1]$), and using
$\Var(X) = \frac{b m}{n^2 (n + 1)}$ gives
\begin{equation}
 \begin{split}
 W_F^i(a)
 \leq 2^\alpha G n \E\sbr{ |X-X'|^{1 + \alpha} } 
 &= 2^\alpha G n \E\sbr{ |X-X'|^{2 r} } \\
 &\leq 4 G n \Var(X)^r
 = \frac{4 G(b m)^r}{n^\alpha (n + 1)^r}.
 \end{split}
 \label{eq:holder-window}
\end{equation}
Now, since $m \leq n + 1$ and $r - \alpha = \theta$,
\pref{lem:stability} gives
\begin{equation}
\delta_F^i(a) 
\leq \frac{W_F^i(a)}{b} 
\leq \frac{4 G}{n^\alpha b^\theta}.
\label{eq:holder-one-step}
\end{equation}

We can bound $\Lambda_F(\one)$ using our bound on $W_F^i(a)$ as follows. First, we show that the sum $\sum_{i=1}^K \delta_F^i(\one)$ upper bounds $\Lambda_F(\one)$. To see this, we apply the Dirichlet likelihood ratio identity \eqref{eq:tilt-density} to the BTPL term in each $\delta_F^i$, giving
\begin{align*}
\sum_{i=1}^K \delta_F^i(\one) 
&= \sum_{i=1}^K \E_{P \sim \Dir(\one)} [ \ell_F(P, e_i) ] 
                - \E_{P \sim \Dir(\one + e_i)} [ \ell_F(P, e_i) ] \\
&= \sum_{i=1}^K \E_{P \sim \Dir(\one)} [ \ell_F(P, e_i) 
                                         - K P_i \ell_F(P, e_i) ] ,
\end{align*}
which, after using the canonical loss representation \eqref{eq:canonical} and seeing numerous cancellations, is just
\begin{align*}
K \E_{P \sim \Dir(\one)} [ \langle g(P), P - u \rangle ]
&= K \E_{P \sim \Dir(\one)} [ \langle g(P) - g(u), P - u \rangle ] \\
&\geq K \E_{P \sim \Dir(\one)} [ F(P) - F(u) ]
= K \E_{P \sim \Dir(\one)} [ F(P) ] = \Lambda_F(\one) ;
\end{align*}
the inequality is from the convexity of $F$. Hence, $\Lambda_F(\one) \leq \sum_{i=1}^K \delta_F^i(\one)$, which, again using \eqref{eq:holder-one-step} (with $n = K$ and $b = 1$), is at most
\begin{align}
\Lambda_F(\one)
\leq 4 G K^{1-\alpha} .
\label{eq:holder-startup}
\end{align}

Everything is in place to work out a regret bound. 
In iteration $t$ of Algorithm~\ref{alg:main}, we have $a = a_t$ with $n = \|a_t\|_1 = K + t - 1$, and if the $j$-th occurrence of some class $i$ occurs in this round, then for that class we have $b = a_{t,i} = j$. In decreasing order, the $t$-th largest occurrence weight $b^{-\theta}$ is at most $\lceil t / K \rceil^{-\theta}$. Since $(K + t - 1)^{-\alpha}$ also decreases, rearrangement and \eqref{eq:holder-one-step} imply, when $\theta > 0$ (so $\alpha < 1$),
\begin{align*}
\begin{split}
\sum_{t=1}^T \delta_F^{i_t}(a_t)
\leq 4 G \sum_{t=1}^T
              (K + t - 1)^{-\alpha} 
              \lceil t / K \rceil^{-\theta} 
\leq 4 G K^\theta \sum_{t = 1}^T t^{\theta - 1} 
\leq 4 G K^\theta \left( 1 + \frac{T^\theta}{\theta} \right) 
= O \left( \frac{G (K T)^\theta}{\theta} \right) .
\end{split}
\end{align*}
For $T \geq K$, the bound \eqref{eq:holder-startup} on $\Lambda_F(\one)$ can be absorbed into 
$O \left( \frac{G (K T)^\theta}{\theta} \right)$ 
while we must keep around the bound \eqref{eq:holder-V} on $V_F(T)$. Hence for $\alpha < 1$,
\begin{equation}
\Reg_F(T)
= O \left( G \left( \frac{(KT)^{(1 - \alpha) / 2}}{1 - \alpha} + K \right) \right).
\label{eq:holder-rate}
\end{equation}
If $\alpha = 1$, then $\theta = 0$, \eqref{eq:holder-startup} is at most $4 G$, and the stability sum is at most 
\begin{align*}
4 G\sum_{t = 1}^T (K + t - 1)^{-1} \leq 4 G \log(1 + T / (K - 1)) .
\end{align*}
Adding \eqref{eq:holder-V} gives
\begin{equation}
\Reg_F(T)
= O \left( G \bigl( K + \log(1 + T / K) \bigr) \right) .
\label{eq:holder-lipschitz-rate}
\end{equation}
For $T < K$, using arguments similar to those used above, it is easy to see that any loss $\ell_F(P, e_i) = -F(P) - \langle g(P), e_i - P \rangle$ is at most $8 G$. Indeed, the path integral and span seminorm arguments used above give $F(P) = F(P) - F(u) \leq 4 G$, while just the span seminorm argument gives $|\langle g(P), e_i - P \rangle| \leq 4 G$, and hence $|\ell_F(P, e_i)| \leq 8 G$;
thus, the trivial $O(G T)$ regret bound suffices in this case.

We show the minimax lower bound (for $T \geq K$) in
Appendix~\ref{app:families}. We note that the additive $G K$ term in our upper bound 
is needed: the Brier example in that appendix
incurs $\Omega(G K)$ regret when $T = K$. 
\end{proof}

\section*{AI Disclosure}
Our initial attempt to this problem was to analyze the algorithm of~\citet{frongillo2026toward} and its Laplace smoothed variant.
Without any help of AI, we were able to prove results on special classes similar to our current Propositions~\ref{prop:bounded}-\ref{prop:holder}, but not a general result similar to \pref{thm:main}.
We then shifted focus to a different algorithm that samples $P_t$ from $\frac{1}{t}\Mult\rbr{t,\frac{a_t}{t-1+K}}$ due to its close connection to the lower bound $L_T(F)$.
With substantial help of ChatGPT and Claude, we were able to prove a result similar to \pref{thm:main}.
In particular, the result of~\citet{sanguesa2001lower} (\pref{lem:sanguesa}) pointed out by ChatGPT is instrumental to the whole analysis.
The proof for this algorithm, however, is rather involved, due to the discrete natural of the multinomial distribution.
Inspired by~\citet{dewasurendra2026dirichlet},
we then suggested AI to analyze the algorithm that switches from the multinomial distribution to the Dirichlet distribution (our final \pref{alg:main}).
ChatGPT was able to come up with the key \pref{lem:window} within a few rounds of interactions.
The final proofs presented here, however, were obtained after many more rounds of interactions and revisions, especially in the process of generalizing the results from the binary case to the multiclass case.

We have verified, digested, and revised all proofs in this paper. We take full responsibility for their correctness and presentation.

\bibliographystyle{abbrvnat}

\newpage
\appendix
\section{Scalar Bernstein and scale comparisons}
\label{app:bernstein}

In this appendix, we first prove Lemma~\ref{lem:window} and then prove Lemma~\ref{lem:scale-comparison}.

\subsection{Proof of Lemma~\ref{lem:window}}

The proof of Lemma~\ref{lem:window} uses Lemma~\ref{lem:sanguesa}, presented below. Lemma~\ref{lem:sanguesa} is slightly adapted from a result of \cite{sanguesa2001lower}, which in turn implies what is known as (the strongest form of) a converse inequality. Our proof the result below explains how to apply the result of \cite{sanguesa2001lower} and handles a couple of corner cases.

\begin{lemma}\label{lem:sanguesa}
There is a universal constant $C_{\mathrm{B}}$ such that,
for every integer $n \geq 1$ and every $G \in C([0,1])$,
\begin{equation}
\sup_{p \in [0, 1]} p (1 - p) \bigl|(B_n G)''(p)\bigr|
\leq C_{\mathrm{B}} \, n \|B_n G - G\|_\infty, 
\label{eq:sanguesa}
\end{equation}
where $B_n G(p) = \E_{S \sim \Bin(n,p)} [ G(S/n) ]$ is the $n$-th Bernstein polynomial for $G$. 
\end{lemma}

\begin{proof}
For $n \geq 3$, the result follows from the work of \cite{sanguesa2001lower}. Specifically, we apply Theorem 2.1 with the settings (after swapping $t$ for $n$ and $x$ for $p$):
\begin{align*}
  L_n = B_n , \qquad \lambda(n) = \frac{1}{n} , \qquad
  \varphi(p)^2 = p (1 - p) .
\end{align*}
Section 3 of \cite{sanguesa2001lower} (see Lemmas 3.1--3.6 therein) verifies that the above choices satisfy the conditions of that paper's Theorem 2.1.

We now consider the cases of $n = 1$ and $n = 2$. If $n = 1$, the result is immmediate because $B_1 G$ is affine.  For the case of $n = 2$, defining
\begin{align*}
\Delta = G(1) - 2 G(1/2) + G(0)
\end{align*}
observe that $(B_2 G)'' = 2 \Delta$, while
\begin{align*}
\|B_2 G - G\|_\infty 
\geq (B_2 G - G) (1/2) 
= \frac{\Delta}{4} .
\end{align*}
Consequently,
\begin{align*}
\sup_{p \in [0,1]} p (1 - p) |(B_2 G)''(p)|
= \frac{|\Delta|}{2}
\leq 2\|B_2 G - G\|_\infty ,
\end{align*}
which is \eqref{eq:sanguesa}. \end{proof}

We now prove Lemma~\ref{lem:window}. Recall that the $n$-th Bernstein polynomial for $f$ is $B_n f(p) = \E_{S \sim \Bin(n,p)} [ f(S/n) ]$.

\begin{lemmarestate}[Scalar Bernstein window (\pref{lem:window})]
Let $a, m \geq 1$ and $n = a + m$ be integers. If $f : [0, 1] \rightarrow \R$ is continuous and convex and $X \sim \Beta(a, m)$, then for a universal constant $C_0$,
\begin{align}
\Cov(f'(X), X) 
\leq C_0 \sup_{x \in [0,1]}
     \left\{
B_n f(x)
         - f(x)
     \right\} .
\end{align}
\end{lemmarestate}

\begin{proof}[Proof of Lemma~\ref{lem:window}]
Let $u := a/n$. We begin by re-expressing $f$ in terms of its corresponding Bernstein polynomial $B_n f$. 
The covariance can be re-expressed as follows:
\begin{align*}
n \Cov(f'(X), X) 
= n \Cov((f - B_n)'(X), X) + n \Cov((B_n f)'(X), X) ,
\end{align*}
Since $B_n f \in C^2([0, 1])$, we can apply Stein's identity for the beta distribution (Lemma~\ref{lem:stein}) to $(B_n f)'$, giving
\begin{align*}
n \Cov((B_n f)'(X), X)
= n \E_{p \sim \Beta(a,m)} \left[ (B_n f)'(p) (p - \E [ p ]) \right ]
= \E_{p \sim \Beta(a,m)} \left[ p (1 - p) (B_n f)''(p) \right] .
\end{align*}
From Lemma~\ref{lem:sanguesa}, there is a universal constant $C_B$ such that the above is at most $C_B  n \|f - B_n f\|_\infty$.

Next, defining $h := f - B_n f$, observe that $f$ is absolutely continuous and $f' \in L^1$. Hence, $h$ is absolutely continuous and $h' \in L^1$. In addition, $(p - u) \beta_{a,m}$ is in $C^1([0, 1])$. Therefore, we can use integration by parts to express $n \Cov((f - B_n)'(X), X)$ as
\begin{align*}
n \int_0^1 h'(p) (p - u) \beta_{a,m}(p) \dd p 
= n \int_0^1 h(p) \dd \mu_u(p) 
\leq \|\mu_u\|_{\TV} \cdot n \|f - B_n f\|_\infty ,
\end{align*}
where $\dd \mu_u$ is defined as
\begin{align*}
\dd \mu_u := 
    u \beta_{a,m}(0) \dd \delta_0 
    + (1 - u) \beta_{a,m}(1) \dd \delta_1
    -\frac{\dd}{\dd p} \bigl[ (p - u) \beta_{a,m}(p) \bigr] .
\end{align*}
Note that $\beta_{a,m}(0) = m \, \mathbf{1}_{a=1}$ and
$\beta_{a,m}(1) = a \, \mathbf{1}_{m=1}$.

It remains to bound $\|\mu_u\|_{\TV}$ uniformly. Using
$\beta_{a,m}' 
 = \beta_{a,m} \bigl[ \frac{a-1} p - \frac{m-1}{1-p}\bigr]$ 
and $a = n u$, observe that
\begin{align*}
\frac{\dd}{\dd p} \bigl[ (p - u) \beta_{a,m} \bigr] 
= \beta_{a,m}(p) \Bigl[
      1 - \frac{(p - u) \bigl( (n - 2)(p - u) + (1 - 2 u) \bigr)}
               {p(1-p)}
  \Bigr]
  = -\beta_{a,m}(p) \, Q(p)
\end{align*}
for
\begin{align*}
Q(p) := \frac{n (p - u)^2}{p (1 - p)} 
        - \frac{u (1 - p)}{p} - \frac{(1 - u)p}{1 - p} ,
\end{align*}
so that 
$\|\mu_u\|_{\TV} 
 = \E_{\beta_{a,m}} \sbr{ |Q(P)| }
   + \frac{a m}{n} (\mathbf{1}_{a=1}
   + \mathbf{1}_{m=1})$.

\emph{Case $a, m \geq 2$.}  Then $n \geq 4$ and there are no atoms.
We decompose $Q$ as $W = W - R$ with \mbox{$W := \frac{n (P-u)^2}{P (1 - P)} \geq 0$} 
and $R := \frac{u (1 - P)}{P} + \frac{(1 - u) P}{1-P} \geq 0$. Now, since
\begin{align*}
\frac{(p - u)^2}{p (1 - p)} \beta_{a,m}(p) 
= \frac{(n - 1)(n - 2)}{(a - 1)(m - 1)} (p-u)^2
  \beta_{a - 1,m - 1}(p) 
\end{align*}
and $\Beta(a - 1,m - 1)$ has mean
$\frac{a - 1}{n - 2} = u + \frac{2 u - 1}{n - 2}$ and variance
$\frac{(a - 1)(m - 1)}{(n - 2)^2 (n - 1)}$, it follows that
\begin{align*}
\E \sbr{ W } 
= \frac{n}{n - 2} \left[
      1 + \frac{(n - 1) (1 - 2 u)^2}{(a - 1)(m - 1)}
  \right]
\leq \frac{n}{n - 2} \left[ 1 + \frac{n - 1}{n/2 - 1} \right]
\leq 8,
\end{align*}
using $(a - 1) (m - 1) \geq \max\{a, m\} - 1 \geq n/2 - 1$ for integers
$a, m \geq 2$. Also $\E \sbr{ \frac{1 - P}{P} } = \frac{m}{a - 1}$ and
$\E \sbr{ \frac{P}{1 - P} } = \frac{a}{m - 1}$, so
\begin{align*}
\E \sbr{ R } 
= \frac{a m}{n} \left( \frac{1}{a-1} + \frac{1}{m-1} \right) 
\leq 4 .
\end{align*}
Hence 
$\|\mu_u\|_{\TV} \leq \E \sbr{ W } + \E \sbr{ R } \leq 12$.

\emph{Case $a = 1$ (the case $m=1$ is symmetric).} 
Then $u = \frac{1}{n}$, the two terms of $Q$ singular at $0$ cancel
exactly, and directly
$\beta_{1,m}(p) Q(p) 
 = \frac{m}{n} \beta_{1,m}(p) \bigl[\frac{(m-1) p}{1 - p} - 2 \bigr]$; 
since $\E_{\beta_{1,m}} \sbr{ \frac{P}{1 - P} } = \frac{1}{m-1}$ for
$m \geq 2$, $\E \sbr{ |Q| } \leq \frac{m}{n} \cdot 3$, and with the atom
$\frac{m}{n}$ we get $\|\mu_u\|_{\TV} \leq \frac{4 m}{n} < 4$. For
$a = m = 1$, $\mu_u = \frac{1}{2} (\delta_0 + \delta_1) - \dd p$ and
$\|\mu_u\|_{\TV} = 2$.
\end{proof}

\subsection{Proof of Lemma~\ref{lem:scale-comparison}}

Next, we prove Lemma~\ref{lem:scale-comparison}. The proof uses two lemmas, the first of which is presented below; the other lemma, Lemma~\ref{lem:ancestor-gap-lower-bound}, is mostly technical and relegated to Appendix~\ref{app:helper}.

\begin{lemma} \label{lem:supporting-ancestors} 
Let $m \geq 1$. Let $(x_h)_{h \geq 0}$ be a nonnegative, non-increasing sequence with $x_0 = m - 1$.  
For all $h \geq 1$, assume that $x_{h+1} \leq x_h - x_h^2 / (4 m)$. 
Then $x_h \leq \frac{4 m}{h}$ for all $h \geq 1$.
\end{lemma}
\begin{proof}
The proof is by induction on $h$. For the base case, take $h = 1$. The inequality holds since $x_1 \leq x_0 = m - 1 \leq 4 m$. Now, assume the claim holds for some $h \geq 1$. We prove the claim holds for $h+1$ as follows. 
From the presumed inequality and then the induction hypothesis, we have
\begin{align*}
x_{h+1} 
\leq x_h - \frac{x_h^2}{4 m} 
= x_h \left( 1 - \frac{x_h}{4 m} \right) 
\leq \frac{4 m}{h} \left( 1 - \frac{x_h}{4 m} \right) 
= \frac{4 m}{h} - \frac{x_h}{h} .
\end{align*}
It suffices to show that 
\begin{align*}
\frac{4 m}{h} - \frac{x_h}{h} 
\leq \frac{4 m}{h+1} ,
\end{align*}
which we rewrite as
\begin{align*}
4 m (h + 1)
\leq 4 m h + x_h (h + 1) ,
\end{align*}
or simply $4 m \leq x_h (h + 1)$. 
Now, if $x_h \leq \frac{4 m}{h+1}$, then the induction step is done since $x_{h+1} \leq x_h \leq \frac{4 m}{h+1}$. If instead $x_h \geq \frac{4 m}{h+1}$, then the induction step again is done as
\begin{align*}
4 m = \frac{4 m}{h+1} (h+1) \leq x_h (h + 1) .
\end{align*}
\end{proof}

\begin{lemmarestate}[Multinomial scale comparison (\pref{lem:scale-comparison})]
For integers $1 \leq n \leq m$ and finite convex $F$, it holds that $L_F(n) \leq 78 L_F(m)$. Consequently, for $T \geq K$,
\begin{equation}
 \sup_{K \leq n \leq K + T} L_F(n) \leq 78 L_F(T) .
\end{equation}
\end{lemmarestate}
\begin{proof}[\pfref{lem:scale-comparison}]

Throughout the proof, let $B_n F$ be the $n$-th \emph{multivariate} Bernstein polynomial for $F$, defined as a mapping on domain $\Delta_K$ as $B_n F(q) = \E_{M \sim \Mult(n,q)} F(M/n)$. Note that $B_T F$ appears in the definition of $L_F(T)$.

We first quickly consider the case that $T < s \leq T + K$ and then consider the more difficult case of $s \leq T$. Both cases will require the fact that, as we now explain, $B_r F(q) \geq B_n F(q)$ for $r \leq n$. This fact holds because, from Theorem~3 of \cite{sauer1991multivariate}, the \emph{axial convexity}\footnote{Briefly, a function on the simplex is axially convex if, when restricted to any edge of the simplex, the function is convex. As axial convexity is weaker than convexity, $F$ is indeed axially convex.} of $F$ implies that that $B_r F$ is axially convex for any $r$, which in turn implies from Theorem~5 of \cite{sauer1991multivariate} that $B_r F(q)$ is non-increasing in $r$.

We now handle the case of $T < s \leq T + K$. 
Since we assume $K \leq T$, we have $s \leq 2 T$. From the monotonicity property discussed above, for any $q \in \Delta_K$,
\begin{align*}
B_s F(q) \leq B_T F(q) ,
\end{align*}
and so
\begin{align*}
\frac{1}{s} L_F(s) \leq \frac{1}{T} L_F(T) .
\end{align*}
We conclude this case with the inequality
\begin{align*}
L_F(s) \leq \frac{s}{T} L_F(T) \leq 2 L_F(T) .
\end{align*}

We now cover the case of $s \leq T$. Let $q \in \Delta_K$ be arbitrary. Let $Q_{-1} := q$, and, for $i = 0, 1, 2, \ldots$, let $Q_i$ be the empirical distribution of $m$ samples drawn from $Q_{i-1}$. This construction can be thought of as follows. First, create generation 0 by drawing $m$ children from $q$. Then, for each successive generation $1, 2, \ldots$, create $m$ children, where each child has one parent selected uniformly at random from the previous generation's $m$ individuals. Note that $Q_i$ is the empirical distribution for generation $i$.

For any child in any generation, we can trace back to the child's initial ancestor in generation 0. 
A key concept in our analysis will be, for the $m$ members of any generation $i$, how many distinct initial ancestors $A_i$ those members have. For example, $A_0 = m$ since each member of generation 0 is its own ancestor. Note that $A_i$ is non-increasing in $i$.

With the above setup, we now give the high-level structure of our analysis and then fill in some detailed claims. 
We will show for a suitable choice of $j$ that
\begin{align}
\frac{1}{3} \bigl( B_n F(q) - F(q) \bigr) 
\leq \E [ F(Q_j) ] - F(q) 
\leq (j + 1) \frac{1}{m} L_F(m) . \label{eqn:ancestor-sandwich}
\end{align}
The above inequalities hold true for some $j$ of order $\frac{m}{n}$ (as we will see), giving $n \cdot \bigl( B_n F(q) - F(q) \bigr) = O(L_F(m))$, as desired.

We start with the right inequality of \eqref{eqn:ancestor-sandwich} as it is easier. Observe that for any $i \geq 0$, we have
\begin{align*}
\E \left[ F(Q_i) \mid Q_{i-1} \right] - F(Q_{i-1}) \leq \frac{1}{m} L_F(m) .
\end{align*}
From telescoping,
\begin{align}
\E [ F(Q_j) ] - F(q)
&= \E [ F(Q_j) ] - F(Q_{-1}) \nonumber \\
&= \E \left[
       \sum_{i=0}^j \E \left[ F(Q_i) \mid Q_{i-1} \right] - F(Q_{i-1})
   \right] 
\leq (j + 1) \frac{1}{m} L_F(m) , \label{eqn:EFQj-gap-bound}
\end{align}
which is the right inequality. 

We now show the left inequality of \eqref{eqn:ancestor-sandwich}. Let us first connect $F(Q_j)$ to quantities of the form $B_a F(q)$ for $a \in [m]$. Recall that $A_j$ is the number of generation $j$’s distinct initial ancestors. We can reason about $Q_j$ as follows. Since each of the distinct initial ancestors was drawn from $q$, and since there are $A_j$ such distinct ancestors, then $Q_j$ is the empirical distribution formed from $A_j$ draws from q. Simultaneously, $Q_j$ is the empirical distribution when drawing $m$ samples from $Q_{j-1}$, itself the empirical distribution when drawing $m$ samples from $Q_{j-2}$, and so on, all the way back to $q$. Hence, it holds that $B_{A_j} F(q) = \E [ F(Q_j) \mid A_j ]$.

Next, we deal with the randomness of $A_j$. Our strategy will be to show that if $j$ is chosen suitably large (meaning if we go far enough in the sequence of generations), then with probability at least $1/3$, the number of ancestors $A_j$ will be at most $n$. Momentarily, let us suppose that we indeed have $\Pr(A_j \leq n) \geq 1/3$. Then
\begin{align}
\E [ B_{A_j} F(q) - F(q) ] 
&= \sum_{r=1}^m \Pr(A_j = r) \cdot \E [ B_{A_j} F(q) - F(q) \mid A_j = r ] \nonumber \\
&= \sum_{r=1}^n \Pr(A_j = r) \cdot ( B_r F(q) - F(q) ) 
   + \sum_{r=n+1}^m \Pr(A_j = r) \cdot ( B_r F(q) - F(q) ) \nonumber \\
&\geq \sum_{r=1}^n \Pr(A_j = r) \cdot ( B_r F(q) - F(q) ) \nonumber \\
&\geq \sum_{r=1}^n \Pr(A_j = r) \cdot ( B_n F(q) - F(q) ) \nonumber \\
&= \Pr(A_j \leq n) \cdot ( B_n F(q) - F(q) ) \nonumber \\
&\geq \frac{1}{3} \cdot ( B_n F(q) - F(q) ) \label{eqn:EBajFq-gap-bound},
\end{align}
where the first inequality is from the fact that (from the convexity of $F$ and Jensen's inequality) $B_{A_r} F(q) - F(q) \geq 0$ for any $r$ and the second inequality holds because of the fact that (as explained earlier in this proof) $B_r F(q) \geq B_n F(q)$ for $r \leq n$.

Now, given the (to be verified) premise $\Pr(A_j \leq n) \geq 1/3$, combining \eqref{eqn:EBajFq-gap-bound} with $B_{A_j} F(q) = \E [ F(Q_j) \mid A_j ]$ and the inequality \eqref{eqn:EFQj-gap-bound} gives
\begin{align*}
B_n F(q) - F(q)
\leq 3 \E [ F(Q_j) - F(q) ] 
\leq 3 (j + 1) \frac{1}{m} L_F(m) .
\end{align*}
We now proceed to select a $j$ such that we can establish $\Pr(A_j \leq n) \geq 1/3$. We will then return to the inequality above.

Given $A_h = a$, observe that $A_{h+1}$ is the number of occupied
bins after $a$ independent draws from $m$ bins. Now, observe that
\begin{align*}
 a - \E\sbr{ A_{h+1} \mid A_h = a }
 = a - m (1 - (1 - 1/m)^a) 
\geq \frac{a (a - 1)}{4 m} 
 \geq \frac{(a - 1)^2}{4 m} ,
\end{align*}
where the first inequality is from Lemma~\ref{lem:ancestor-gap-lower-bound} in Appendix~\ref{app:helper}. Taking the expectation of both sides and applying Jensen's inequality gives
\begin{align*}
 \E [ A_h ] - \E\sbr{ A_{h+1} }
 \geq \frac{\E [(A_h - 1)^2 ]}{4 m} 
 \geq \frac{\left( \E [A_h - 1) ] \right)^2}{4 m} .
\end{align*}
Now, from Lemma~\ref{lem:supporting-ancestors},
\begin{align}
\E\sbr{A_h - 1} \leq \frac{4 m}{h} \qquad \text{for } h \geq 1 .
\label{eq:ancestor-count}
\end{align}
Taking $j = \left\lceil \frac{6 m}{n - 1/2} \right\rceil$, since $A_j$ is a discrete random variable, Markov's inequality gives
$\Pr(A_j \leq n) \geq 1 - \frac{\E [ A_j ]}{n+1} \geq 1/3$.

Finally, since $\lceil j \rceil \leq j + 1 \leq \frac{12 m}{n - 1/2} + 2$, 
we have (for any $q \in \Delta_K$)  
\begin{align*}
n \bigl( B_n F(q) - F(q) \bigr) 
\leq \left( \frac{36 n}{n - 1/2} + \frac{6 n}{m} \right) L_F(m) 
\leq 78 n \cdot L_F(m) ,
\end{align*}
so $L_F(n) \leq 78 L_F(m)$.
\end{proof}

\section{Bounding BTPL's Regret}
\label{app:endpoint}

In this appendix, we prove Lemma~\ref{lem:endpoint-comparison}. This lemma establishes that the components of the BTPL regret bound in Lemma~\ref{lem:BTPL} -- namely, $V_{F}(T)$ and $\Lambda_{F}(\one)$ -- are at most $O(K \log T L_{F}(T))$, thus establishing the total bound in Theorem~\ref{thm:main}.

As pointed out in the introduction, $V_{F}(T)$ and $\Lambda_{F}(\one)$ are both at most $O(K)$ for nice functions $F$ (e.g., ones that induce bounded proper losses $\ell_{F}$). The difficulty therefore comes from handling bounded convex functions $F$ whose gradient blows up at the boundary, thereby generating unbounded proper losses (like the log loss).

Our main technical tool to sidestep this difficulty (especially when bounding $V{F}(T)$) will be the following lemma, which bounds the maximum chord gap $qf(1) + (1-q)f(0) - f(q)$ of a function by the $L_{\infty}$ error of its degree $T$ Bernstein approximation. 

\begin{lemma}
\label{lem:bernstein-barrier}
Let $T \ge 2$ be an integer, let $\mathcal{G}_T := \{0, 1/T, 2/T, \dots, 1\}$, and let $(B_T f)(x) := \mathbb{E}_{S \sim \mathrm{Bin}(T, x)}[f(S/T)]$. Suppose $\phi : [0, 1] \to \mathbb{R}$ is concave with $\phi(0) = \phi(1) = 0$ and
\begin{equation}
  \gamma := \min_{x \in \mathcal{G}_T \setminus \{0, 1\}} \bigl\{ \phi(x) - (B_T \phi)(x) \bigr\} > 0.
\end{equation}
Then for any function $f : [0, 1] \to \mathbb{R}$ and any $q \in [0, 1]$,
\begin{equation}
  q f(1) + (1 - q) f(0) - f(q)
  \le \left(1 + \frac{\phi(q)}{\gamma}\right) \sup_{x \in [0, 1]} \Bigl\{ (B_T f)(x) - f(x) \Bigr\}.
\end{equation}
\end{lemma}

\begin{proof}
Let $\varepsilon := \sup_{x \in [0, 1]} \{ (B_T f)(x) - f(x) \}$. Note that $\varepsilon \ge (B_T f)(0) - f(0) = 0$.

Define $g(x) := f(x) + \frac{\varepsilon}{\gamma} \phi(x) - \bigl(x f(1) + (1 - x) f(0)\bigr)$. We will first show that $g(x) \geq 0$ for all $x \in \mathcal{G}_T$. Observe that $g(0) = g(1) = 0$, and for every $x \in \mathcal{G}_T$, linearity of $B_T$ gives $(B_T g)(x) - g(x) \le \varepsilon - \frac{\varepsilon}{\gamma} \cdot \gamma = 0$ (and so $g(x) \ge (B_T g)(x)$). Now, let $x^{*} \in \arg\min_{x \in \mathcal{G}_T} g(x)$ be a grid point where $g$ achieves its minimum. If we assume to the contrary that $g(x^{*}) < 0$, then $(B_{T} g)(x^{*})$ is a convex combination over $g(x)$ (with positive weight on $g(0) = 0 > g(x^{*})$), and so $(B_{T} g)(x^{*}) > g(x^{*})$, a contradiction.

Now, $g(x) \geq 0$ for all $x \in \mathcal{G}_T$ implies that $(B_T g)(q) \geq 0$ for any $q \in [0, 1]$. Expanding $(B_T g)(q)$ (again, using the linearity of $B_T$ and that it acts as the identity on all affine functions) gives us that:

$$qf(1) + (1-q)f(0) - (B_Tf)(q) \leq \frac{\varepsilon}{\gamma}(B_{T}\phi)(q).$$

By the definition of $\varepsilon$, $(B_{T}f)(q) \leq f(q) + \varepsilon$. Also, because $\phi$ is concave, $(B_{T}\phi)(q) \leq \phi(q)$. Combining these facts, we have that

$$qf(1) + (1-q)f(0) - f(q) \leq \varepsilon + \frac{\varepsilon}{\gamma}\phi(q) = \left(1 + \frac{\phi(q)}{\gamma}\right)\sup_{x \in [0, 1]} \Bigl\{ (B_T f)(x) - f(x) \Bigr\}.$$
\end{proof}

We will want to apply Lemma~\ref{lem:bernstein-barrier} with $\phi(q)$ set to equal the binary entropy function $h(q) = -q\log q - (1-q)\log (1-q)$. Below, we show that for this function, $\gamma = \Omega(1/T)$. 

\begin{lemma}
\label{lem:entropy-grid-drop}
Let $h(x) := -x \log x - (1 - x) \log(1 - x)$ denote the binary entropy (with $h(0) = h(1) = 0$). Then for every integer $T \ge 2$,
\begin{equation}
  \min_{x \in \mathcal{G}_T \setminus \{0, 1\}} \bigl\{ h(x) - (B_T h)(x) \bigr\} \ge \frac{1}{12T}.
\end{equation}
\end{lemma}

\begin{proof}
Fix $q \in \mathcal{G}_T \setminus \{0, 1\}$; by symmetry $h(q) = h(1 - q)$, we may assume $q \in [1/T, 1/2]$, so $Tq \ge 1$ and $1 - q \ge 1/2$. For $S \sim \mathrm{Bin}(T, q)$, since $\mathbb{E}[S/T] = q$, we have
\[
  h(q) - (B_T h)(q) = \mathbb{E}\bigl[d(S/T \,\|\, q)\bigr],
  \qquad \text{where } d(x \,\|\, q) := x \log\frac{x}{q} + (1 - x) \log\frac{1 - x}{1 - q}.
\]
By Lemma~\ref{lem:binary-kl-lower}, we have $d(x \,\|\, q) \ge \frac{(x - q)^2}{2(x + q)}$ for all $x \in [0, 1]$. Plugging in $x = S/T$ yields
\[
  h(q) - (B_T h)(q) = \mathbb{E}\bigl[d(S/T \,\|\, q)\bigr] \ge \frac{1}{2T}\,\mathbb{E}\!\left[\frac{(S - Tq)^2}{S + Tq}\right].
\]

Next, write $S - Tq = \sum_{t=1}^T (\xi_t - q)$ with $\xi_t \stackrel{\mathrm{iid}}{\sim} \mathrm{Bern}(q)$. Since the summands are independent and zero-mean, all cross terms in $\mathbb{E}[(S - Tq)^3]$ vanish, giving
\[
  \mathbb{E}\bigl[(S - Tq)^3\bigr]
  = \sum_{t=1}^T \mathbb{E}\bigl[(\xi_t - q)^3\bigr]
  = T\bigl(q(1 - q)^3 - (1 - q)q^3\bigr)
  = Tq(1 - q)(1 - 2q).
\]
Writing $S + Tq = (S - Tq) + 2Tq$ and using $\mathrm{Var}(S) = Tq(1 - q)$ and $1 - 2q < 1 \le Tq$, we obtain
\[
  \mathbb{E}\bigl[(S - Tq)^2 (S + Tq)\bigr]
  = \mathbb{E}\bigl[(S - Tq)^3\bigr] + 2Tq\,\mathrm{Var}(S)
  = Tq(1 - q)(1 - 2q + 2Tq)
  \le 3 T^2 q^2 (1 - q).
\]
Now, Cauchy--Schwarz gives
\[
  \bigl(\mathbb{E}[(S - Tq)^2]\bigr)^2
  \le \mathbb{E}\!\left[\frac{(S - Tq)^2}{S + Tq}\right]\,\mathbb{E}\bigl[(S - Tq)^2 (S + Tq)\bigr].
\]
Rearranging and using $\mathbb{E}[(S - Tq)^2] = \mathrm{Var}(S)$ therefore yields
\[
  h(q) - (B_T h)(q)
  \ge \frac{1}{2T} \mathbb{E}\!\left[\frac{(S - Tq)^2}{S + Tq}\right]
  \ge \frac{1}{2T} \frac{\bigl(\mathrm{Var}(S)\bigr)^2}{3 T^2 q^2 (1 - q)}
  = \frac{1 - q}{6T}
  \ge \frac{1}{12T}. \qedhere
\]
\end{proof}

\begin{lemmarestate}[Bounding BTPL regret (\pref{lem:endpoint-comparison})]
For $K \geq 2$, $T \geq 1$, and normalized finite continuous convex $F$,
\begin{equation}
 V_F(T) + \Lambda_F(\one)
 \leq C_1 K \log(eT) L_F(T)
\end{equation}
for a universal $C_1$.
\end{lemmarestate}

\begin{proof}[Proof of Lemma~\ref{lem:endpoint-comparison}]
Recall that the three quantities in the lemma are the startup Dirichlet potential, the final Laplace shift, and the Bernstein approximation gap:
\begin{align*}
  \Lambda_F(\mathbf{1}) &:= K\,\mathbb{E}_{P \sim \mathrm{Dir}(\mathbf{1})}[F(P)], \\
  V_F(T) &:= T \sup_{p \in \Delta_K} \left\{ F(p) - F\!\left(\frac{Tp + \mathbf{1}}{T + K}\right) \right\}, \\
  L_F(T) &:= T \sup_{q \in \Delta_K} \Bigl\{ \mathbb{E}_{M \sim \mathrm{Mult}(T, q)}[F(M/T)] - F(q) \Bigr\} \ge 0.
\end{align*}

We first bound the startup term $\Lambda_F(\mathbf{1})$. By convexity, $F(p) \le \sum_{i=1}^K p_i F(e_i)$ for all $p \in \Delta_K$. Since $P \sim \mathrm{Dir}(\mathbf{1})$ has mean $\mathbb{E}[P] = u$ and $F(u) = 0$, we obtain
\[
  \Lambda_F(\mathbf{1})
  \le \sum_{i=1}^K F(e_i)
  = K\Bigl(\mathbb{E}_{M \sim \mathrm{Mult}(1, u)}[F(M)] - F(u)\Bigr)
  \le K L_F(1)
  \le 78 K L_F(T),
\]
where the last inequality follows from Lemma~\ref{lem:scale-comparison}. 

We next tackle the problem of bounding $V_F(T)$. We will reduce it to a one-dimensional problem, by considering only the values of $F$ along the ray connecting $p$ and $(Tp + \one)/(T+K)$. In particular, set
\[
  v := \frac{\mathbf{1} - p}{K - 1} \in \Delta_K, \qquad
  f(x) := F\bigl(x p + (1 - x) v\bigr) \quad (x \in [0, 1]), \qquad
  \delta := \frac{K - 1}{T + K}.
\]
Under these definitions, one can check that $F(p) - F\bigl(\frac{Tp + \mathbf{1}}{T + K}\bigr) = f(1) - f(1 - \delta)$. We can further rewrite this in terms of the chord gap $C_f(q) := q f(1) + (1 - q) f(0) - f(q)$: we have $C_f(1/K) = \frac{1}{K} f(1) + \bigl(1 - \frac{1}{K}\bigr) f(0) \ge \frac{1}{K} f(1) \ge \frac{1}{K}\bigl(f(1) - f(0)\bigr)$, and therefore
\begin{equation}
  \label{eq:chord-decomp}
  f(1) - f(1 - \delta)
  = C_f(1 - \delta) + \delta\bigl(f(1) - f(0)\bigr)
  \le C_f(1 - \delta) + K \delta\, C_f(1/K).
\end{equation}

We will next lower bound $L_{F}(T)$ in terms of the one-dimensional function $f$. Let $(B_T f)(x) := \mathbb{E}_{S \sim \mathrm{Bin}(T, x)}[f(S/T)]$ and $\varepsilon := \sup_{x \in [0, 1]} \{ (B_T f)(x) - f(x) \}$. Since $p, v \in \Delta_K$, Lemma~\ref{lem:bernstein-to-multi-bernstein} and the definition of $L_F(T)$ give $\varepsilon \le L_F(T)/T$. Moreover, with $h(q) := -q \log q - (1 - q)\log(1 - q)$, we have
\[
  C_f(q) \le \bigl(1 + 12 T h(q)\bigr) \varepsilon \qquad \text{for all } q \in [0, 1] ;
\]
for $T = 1$ this holds since $C_f(q) = (B_1 f)(q) - f(q) \le \varepsilon$, and for $T \ge 2$ it follows from Lemmas~\ref{lem:bernstein-barrier} and~\ref{lem:entropy-grid-drop} (with $\phi = h$ and $\gamma \ge \frac{1}{12T}$).

Finally, for any $r \in (0, 1)$, using $\log(1 + z) \le z$ gives $h(r) = r \log(1/r) + (1 - r)\log\bigl(1 + \frac{r}{1 - r}\bigr) \le r \log(e / r)$. Since $T \delta < K$ and $\frac{1}{\delta} = \frac{T + K}{K - 1} \le T + 2 \le 3T$ (using $K \ge 2$ and $T \ge 1$), we obtain
\[
  T h(1 - \delta) = T h(\delta) \le T \delta \log(e / \delta) \le K \log(3 e T) \le 3 K \log(eT).
\]
Similarly, since $h(1/K) \le \frac{1}{K}\log(eK)$ and $\log(K/T) < 1 + K/T$, we have
\[
  K \delta T\, h(1/K)
  \le \delta T \log(eK)
  \le K \cdot \frac{\log(eT) + \log(K/T)}{1 + K/T}
  \le 2 K \log(eT).
\]
Noting also that $1 + K \delta = \frac{T + K^2}{T + K} \le K \le K \log(eT)$, substituting into~\eqref{eq:chord-decomp} gives
\[
  T\bigl(f(1) - f(1 - \delta)\bigr)
  \le T \varepsilon \Bigl((1 + K\delta) + 12 T h(1 - \delta) + 12 K \delta T\, h(1/K)\Bigr)
  \le 61 K \log(eT)\, L_F(T).
\]
Taking the supremum over $p \in \Delta_K$ yields $V_F(T) \le 61 K \log(eT)\, L_F(T)$. Combining this with the earlier statement $\Lambda_F(\mathbf{1}) \le 78 K L_F(T)$ completes the proof (with $C_1 = 139$).
\end{proof}

\section{Special-family calculations and lower bounds}
\label{app:families}

\paragraph{Quadratic loss.}

Here, we provide the proof for the lower bound of \pref{prop:quadratic}.  Let
$Q_H(q)=d_H^\top q-q^\top Hq$, choose a maximizer $q$ so that
$Q_H(q)=2A_H$ (by definition of $A_H$), and assume $A_H>0$ (otherwise the claim is trivial).
We treat $q$ as a prior and draw 
$\Theta\sim\Dir(q)$ (interpreting zero parameters as coordinates fixed at zero).
Conditional on $\Theta$, we then let the outcomes $i_1, \ldots, i_T$ be i.i.d.~samples drawn from
$\Theta \in \Delta_K$.  

Fix a round $t$ and let $P_t\in\Delta_K$ be the learner's
forecast.  Conditional on $\Theta$, the expected excess loss
on this round relative to forecasting $\Theta$ is
\begin{equation}
 \E_{i_t\sim\Theta}\sbr{
   \ell_{F_H}(P_t,i_t)-\ell_{F_H}(\Theta,i_t)}
 =\frac12(P_t-\Theta)^\top H(P_t-\Theta).
 \label{eq:quadratic-round-excess}
\end{equation}
We lower-bound this quantity using what the learner knows before
round $t$.  Let $N_{t-1}$ be the vector of counts in the first
$t-1$ outcomes.  
Define the posterior mean and
covariance
\[
 \bar q_t
 =\E\sbr{\Theta\mid i_{1:t-1}}
 =\frac{q+N_{t-1}}{t},
 \qquad
 \Sigma_t
 =\operatorname{Cov}(\Theta\mid i_{1:t-1}).
\]
The learner's randomization is independent of $\Theta$ conditional
on the past outcomes.  Therefore, conditional on $i_{1:t-1}$
and $P_t$, the quadratic loss in
\eqref{eq:quadratic-round-excess} decomposes as
\[
 \begin{split}
 \E\sbr{(P_t-\Theta)^\top H(P_t-\Theta)
          \mid i_{1:t-1},P_t}
 &=(P_t-\bar q_t)^\top H(P_t-\bar q_t)
   +\operatorname{tr}(H\Sigma_t)
 \ge \operatorname{tr}(H\Sigma_t),
 \end{split}
\]
where the inequality uses $H\succeq0$.  Thus every learner has
round-$t$ prior-averaged excess loss at least
$\frac12\E\sbr{\operatorname{tr}(H\Sigma_t)}$.

We now calculate this expected posterior covariance.  
First note that $\operatorname{Cov}(\Theta)=C_q/2$ where $C_q=\operatorname{Diag}(q)-qq^\top$.  
Conditional on
\(\Theta\), the count vector satisfies
\(N_{t-1}\sim\Mult(t-1,\Theta)\). Hence
\[
\E\sbr{N_{t-1}\mid\Theta}=(t-1)\Theta,
\qquad
\Cov(N_{t-1}\mid\Theta)
=(t-1)\bigl(\operatorname{Diag}(\Theta)-\Theta\Theta^\top\bigr).
\]
By the law of total covariance,
\begin{align*}
\Cov(N_{t-1})
&=\E\sbr{\Cov(N_{t-1}\mid\Theta)}
  +\Cov\bigl(\E\sbr{N_{t-1}\mid\Theta}\bigr)\\
&=(t-1)\E\sbr{\operatorname{Diag}(\Theta)-\Theta\Theta^\top}
  +(t-1)^2\Cov(\Theta) \\
&=(t-1)\rbr{\operatorname{Diag}(q)
 -\bigl(qq^\top+\Cov(\Theta)\bigr)} +   (t-1)^2\Cov(\Theta) \\
&=\bigl((t-1)+(t-1)^2\bigr)\frac{C_q}{2}
=\frac{t(t-1)}{2}C_q.  
\end{align*}

Recall that
\(\Sigma_t=\Cov(\Theta\mid i_{1:t-1})\) and
\(\bar q_t=\E\sbr{\Theta\mid i_{1:t-1}}
=(q+N_{t-1})/t\).
By the law of total covariance,
\[
\Cov(\Theta)=\E\sbr{\Sigma_t}+\Cov(\bar q_t).
\]
Since \(\Cov(\Theta)=C_q/2\) and, by the preceding calculation,
\[
\Cov(\bar q_t)
=\frac{\Cov(N_{t-1})}{t^2}
=\frac{t-1}{2t}C_q,
\]
we obtain
\[
\E\sbr{\Sigma_t}
=\frac{C_q}{2}-\frac{t-1}{2t}C_q
=\frac{C_q}{2t}.
\]
Therefore, using
\(\operatorname{tr}(HC_q)=Q_H(q)=2A_H\), the learner's
prior-averaged excess loss on round \(t\) is at least
\[
\frac12\operatorname{tr}\!\left(H\E\sbr{\Sigma_t}\right)
=\frac{1}{4t}\operatorname{tr}(HC_q)
=\frac{Q_H(q)}{4t}
=\frac{A_H}{2t}.
\]

Since $\operatorname{tr}(HC_q)=Q_H(q)=2A_H$,
the learner's prior-averaged excess loss on round $t$ is
at least
\[
 \frac12\operatorname{tr}
       \bigl(H\E\sbr{\Sigma_t}\bigr)
 =\frac{Q_H(q)}{4t}
 =\frac{A_H}{2t}.
\]

Finally, on every realized outcome sequence, the best fixed
forecast in hindsight has loss no greater than the fixed
forecast $\Theta$.  Regret relative to the hindsight optimum
is therefore at least the cumulative excess loss relative to
$\Theta$.  Averaging over the prior and outcomes and summing
over $t$ gives
\[
 \E_{i_{1:T}}\sbr{\Reg_{F_H}(T)}
 \ge\frac{A_H}{2}\sum_{t=1}^T\frac1t
 \ge\frac{A_H}{2}\log(T+1).
\]
Consequently, some fixed outcome sequence has expected regret
at least this large.

\paragraph{H\"older gradients.}

For the matching lower bound with $0 \leq \alpha < 1$ and $T \geq K$, we use
\begin{equation}
 F_{\alpha,K}(p)=
 \frac{G}{2^{1-\alpha}(1+\alpha)}
 \sum_{i=1}^K|p_i-1/K|^{1+\alpha}.
 \label{eq:power-potential}
\end{equation}
The scalar map $x\mapsto\operatorname{sgn}(x)|x|^\alpha$ (with the convention $\operatorname{sgn}(0) = 0$, which selects a subgradient when $\alpha = 0$)
is $2^{1-\alpha}$-H\"older, and $\|v\|_{\sp} \leq \|v\|_\infty$, so this potential satisfies
\eqref{eq:holder-condition} with constant $G$. It is also normalized as in \eqref{eq:normalization}.

Since $F_{\alpha,K}(u) = 0$, taking $q = u$ in the definition \eqref{eq:L-definition} of $L_F(T)$ and noting that each coordinate of $M \sim \Mult(T, u)$ is distributed as $\Bin(T, 1/K)$ gives
\[
 L_{F_{\alpha,K}}(T)
 \geq c_\alpha GKT^{-\alpha}
    \E_{X\sim\operatorname{Bin}(T,1/K)}
         \sbr{|X-T/K|^{1+\alpha}} ,
 \qquad c_\alpha := \frac{1}{2^{1-\alpha}(1+\alpha)} \geq \frac{1}{3} .
\]
Letting $\gamma = 1 + \alpha$ and $Z = |X - T/K|$, from H\"older's inequality,
\begin{align*}
\E [ Z^\gamma ] \geq
\frac{\E [ Z^2 ]^{2-\frac{\gamma}{2}}}{\E [ Z^4 ]^{1 - \frac{\gamma}{2}}} .
\end{align*}
For $p = 1/K$, we have $\E [ Z^2 ] = T p (1 - p)$ and $\E [ Z^4 ] = T p (1 - p) (1 + (3 T - 6) p (1 - p)) \leq 6 T^2 p^2 (1 - p)$, where the inequality uses $Tp \geq 1$ (as $T \geq K$). Hence, using $1 - p \geq 1/2$ (as $K \geq 2$),
\begin{align*}
\E_{X\sim\operatorname{Bin}(T,1/K)}
         \sbr{|X-T/K|^{1+\alpha}}
\geq \frac{(T p (1 - p))^{2 - \frac{\gamma}{2}}}{(6 T^2 p^2 (1 - p))^{1 - \frac{\gamma}{2}}}
= 6^{-\frac{1-\alpha}{2}} (1 - p) (T p)^{\frac{1+\alpha}{2}}
\geq \frac{1}{2\sqrt{6}} \left( \frac{T}{K} \right)^{\frac{1+\alpha}{2}} .
\end{align*}
Combining the two displays,
\[
 L_{F_{\alpha,K}}(T)
 \geq \frac{G K T^{-\alpha}}{6\sqrt{6}} \left( \frac{T}{K} \right)^{\frac{1+\alpha}{2}}
 = \frac{G (KT)^{(1-\alpha)/2}}{6\sqrt{6}} ,
\]
so the lower bound in \pref{thm:main} gives $\Reg_{F_{\alpha,K}}(T) = \Omega\rbr{G (KT)^{(1-\alpha)/2}}$ for any forecaster. In particular, $\alpha = 0$ recovers the $\Omega(G\sqrt{KT})$ lower bound for the absolute-value potential.

\begin{proof}[Proof of Theorem~\ref{thm:full-K-gap}]
Recall $F(p)=1-\rbr{K\min_{j\in[K]} p_j}^{\frac{1}{K}}$.
For convenience, write $\rho=1/K$ and $m(p)=\min_jp_j$, so $F(p) = 1- (Km(p))^\rho$.
The map $m$ is concave and nonnegative, so $F$ is convex,
continuous, normalized at $u=\one/K$ (\pref{eq:normalization}), and bounded between zero and one.
At a forecast $p$ with unique minimizing coordinate $j(p)$, 
the gradient is $g(p) = -\rho K^\rho m^{\rho-1}e_{j(p)}$ and the loss (shifted by $+1$) is
\begin{equation}
 \ell_{F}(p,i)
 =(1-\rho)K^\rho m(p)^\rho
   +\rho K^\rho m(p)^{\rho-1}\one\{i=j(p)\}\ge0.
 \label{eq:full-gap-loss}
\end{equation}
The case when the minimizing coordinate is not unique can be ignored since that has probability zero under our algorithm.

\textbf{Lower bound for our algorithm.}
We first lower bound the loss our algorithm at a previously unseen outcome $i$.
Let $P\sim\Dir(c)$, where every $c_j\ge1$, $c_i=1$, and
$n=\|c\|_1$.  
We start with (based on \pref{eq:full-gap-loss})
\[
\E_{P\sim \Dir(c)}[\ell_F(P,i)]
\geq \rho K^\rho \E\sbr{P_i^{\rho-1}\one\{P_i=\min_jP_j\}}.
\]
To further lower bound the expectation, we note that the following construction of $P$ has the same law:
$P_j=G_j/U$ with independent
$G_j\sim\Gam(c_j,1)$ and $U=\sum_jG_j$.
Also note that $P$ and $U$ are independent, which allows us to continue the lower bound as
\[
\E_{P\sim \Dir(c)}[\ell_F(P,i)]
\geq \rho K^\rho \E\sbr{\frac{1}{U^{\rho-1}}}\E\sbr{G_i^{\rho-1}\one\{G_i=\min_jG_j\}}
\geq \rho K^\rho \frac{\E\sbr{G_i^{\rho-1}\one\{G_i=\min_jG_j\}}}{\E\sbr{U^{\rho-1}}},
\]
where the last step uses the convexity of function $1/x$.
It remains to bound the two expectations in the last ratio.
For the first one, since $c_i=1$, $G_i$ simply follows the exponential distribution $\Exp(1)$;
on the other hand, for $j\neq i$, since $c_j \geq 1$, each $G_j$ follows $\Exp(1)+\Gam(c_j-1, 1)$ due to additivity of the Gamma distribution.
This means $\Pr(G_j \geq x) \geq \Pr(G_i \geq x) = e^{-x}$ and thus
\[
 \E\sbr{G_i^{\rho-1}\one\{G_i=\min_jG_j\}}
 = \int_0^\infty x^{\rho-1}e^{-x}\Pr(G_j \geq x, \;\forall j\neq i)\,dx
 \ge\int_0^\infty x^{\rho-1}e^{-Kx}\,dx
 =\Gamma(\rho)K^{-\rho},
\]
where $\Gamma$ is the standard Gamma function.
For the second expectation, since $U$ follows $\Gam(n,1)$,
standard moment formula for the Gamma distribution gives
\[
 \E\sbr{U^{\rho-1}}
 =\frac{\Gamma(n-1+\rho)}{\Gamma(n)}
 =\frac{\Gamma(n-1+\rho)}{\Gamma(n-1)(n-1)}
 =\frac{\E\sbr{Z^\rho}}{n-1}
 \le(n-1)^{\rho-1},
\]
where we introduce $Z \sim \Gam(n-1,1)$ and use the concavity of the function $x^\rho$ for the last step.
Together, this shows
\begin{equation}
 \E_{P\sim \Dir(c)}[\ell_F(P,i)]
 \ge \rho K^\rho \frac{\Gamma(\rho)K^{-\rho}}{(n-1)^{\rho-1}} =\Gamma(1+\rho)(n-1)^{1-\rho}.
 \label{eq:full-gap-unseen}
\end{equation}
Recall that the label sequence is $(T-K+1)$ 1's followed by $2,3,\ldots, K$.
In the last $K-1$ rounds, using \pref{eq:full-gap-unseen} with $n-1 \geq T$, we know that the per-round loss of the algorithm is at least $\Gamma(1+\rho)T^{1-\rho}$, which means that the total loss of the algorithm is at least $(K-1)\Gamma(1+\rho)T^{1-\rho}$ since losses are nonnegative.
On the other and, using \pref{eq:comparator}, the total loss of the benchmark (shifted by $+1$ per round as done earlier for the algorithm) is 
\[
T-TF\rbr{\frac{N_T}{T}} = T-TF\rbr{\rbr{\frac{T-K+1}{T}, \frac{1}{T}, \ldots, \frac{1}{T}}} = K^\rho T^{1-\rho}.
\]
Hence, the regret is at least
\begin{equation}
 \Reg_F(T)\ge
 \bigl[(K-1)\Gamma(1+\rho)-K^\rho\bigr]T^{1-\rho}
 = \Omega\rbr{K T^{1-\rho}},
 \label{eq:full-gap-dirichlet}
\end{equation}
where the last inequality holds as long as $K\geq 3$.

\textbf{Lower bound for minimax regret.}
According to \pref{thm:main}, it suffices to lower bound $L_F(T)=T\sup_{q\in\Delta_K}
 \left\{\E_{M\sim\Mult(T,q)}\sbr{F(M/T)}-F(q)\right\}$.
To do so, we choose the following $q$:
$q_1=1/T$ and $q_j=(1-1/T)/(K-1)$ for $j>1$;
then $\min_jq_j=1/T$ for $T\ge K$.  For
$M\sim\Mult(T,q)$, define $B=\min_jM_j$.
We have $\E\sbr{B}\le\E\sbr{M_1}=1$ and
\[
 \Pr(B=0)\ge\Pr(M_1=0)=(1-1/T)^T\ge\frac14.
\]
H\"older's inequality therefore gives
$\E\sbr{B^\rho}\le\E\sbr{B^\rho \one\cbr{B>0}^{1-\rho}}\leq
(\E\sbr{B})^\rho\Pr(B>0)^{1-\rho}
\le(3/4)^{1-\rho}\le\sqrt3/2$ (using $1-\rho \geq 1/2$).  Since
$F(M/T)-F(q)=K^\rho T^{-\rho}(1-B^\rho)$, we finally have
\begin{equation}
 L_F(T)\ge(1-\sqrt3/2)K^\rho T^{1-\rho} = \Omega(T^{1-\rho}).
 \label{eq:full-gap-iid-lower}
\end{equation}

\textbf{Upper bound for minimax regret.}
For the minimax upper bound, we consider the following algorithm.
Treat each label $i$ as an expert with loss $\one\cbr{i_t = i}$ in each round $t$.
Apply a standard expert algorithm with a small-loss regret bound (see e.g.,~\citet[Section~2.4]{cesabianchi2006prediction}) to produce a distribution over the experts $w_t \in \Delta_K$ in round $t$, which ensures
\begin{equation}
 H_T-m\le C_E\rbr{\sqrt{mb}+b}
 \label{eq:full-gap-hedge}
\end{equation}
where $H_t=\sum_{s=1}^t x_s$ with $x_t = w_{t,i_t}$ is the expert algorithm's total loss up to round $t$, $m=\min_iN_{T,i}$ is the loss of the best expert, $C_E$ is some universal constant, and $b=\log(K)$.
Then set $z_t^0=\min\{(H_{t-1}+1)/t,1/K\}$,
and $z_t=z_t^0$ when $z_t^0<1/K$, and otherwise
$z_t=1/K-\epsilon$ for $\epsilon = 1/(K^2T)$.  
Finally, draw $J_t\sim w_t$ and predict
\begin{equation}
 P_{t,J_t}=z_t,\qquad
 P_{t,i}=\frac{1-z_t}{K-1},\quad \forall i\ne J_t.
 \label{eq:full-gap-prediction}
\end{equation}
Note that by construction, $J_t$ is always the smallest coordinate of $P_t$.

We now analyze the regret of this algorithm for an arbitrary sequence of outcomes.
Set $a(z)=(1-\rho)K^\rho z^\rho$ and
$c(z)=\rho K^\rho z^{\rho-1}$.  Given the history and
$i_t$, the expected loss (shifted by $+1$) of the algorithm is $a(z_t)+c(z_t)x_t$ based on \pref{eq:full-gap-loss}.
Thus the forecaster's expected cumulative loss is
$S_T:=\sum_{t=1}^T a(z_t)+c(z_t)x_t$.
To compare it with the best fixed forecast, define 
\begin{equation}
 J_\rho(t,h)=\inf_{0<z\le1/K}\{t a(z)+h c(z)\}
 =\begin{cases}
 K^\rho t^{1-\rho}h^\rho,&h\le t/K,\\
 (1-\rho)t+\rho Kh,&h>t/K.
 \end{cases}
 \label{eq:full-gap-scalar}
\end{equation}
The shifted loss of the benchmark is then (based on \pref{eq:comparator})
\[
T\bigl(1-F(N_T/T)\bigr)
 =K^\rho T^{1-\rho}m^\rho
 =J_\rho(T,m)
\]
since $m = \min_i N_{T,i} \le T/K$.
The regret of the algorithm is thus
\begin{equation}
 \Reg_F(T)=S_T-J_\rho(T,m).
 \label{eq:full-gap-regret-identity}
\end{equation}
To relate $S_T$ and $J_\rho(T,m)$, we bound the loss of the algorithm $a(z_t)+c(z_t)x_t$ in round $t$ in terms of $J_\rho(t,h_{t+1})-J_\rho(t-1,h_t)$ plus an error term, where $h_t=H_{t-1}+1$ so that $h_1=1$ and $h_{t+1}=h_t+x_t$.  
To do so, we first study the closely related quantity  $a(z_t^0)+c(z_t^0)x_t$ where we recall $z_t^0=\min\{h_t/t,1/K\}$, which minimizes $t a(z)+h_t c(z)$ over $0<z\le 1/K$.

First, evaluating the optimization defining $J_\rho(t-1,h_t)$
at $z_t^0$ gives
\[
J_\rho(t-1,h_t)
\le (t-1)a(z_t^0)+h_t c(z_t^0)
=J_\rho(t,h_t)-a(z_t^0).
\]
Thus increasing the time argument accounts for $a(z_t^0)$.

Second, for fixed $t$, write $D_t(h)=\partial_h J_\rho(t,h)$.
The explicit formula for $J_\rho$ gives
\[
D_t(h)=
\begin{cases}
\rho K^\rho t^{1-\rho}h^{\rho-1},
    & 0<h<t/K,\\
\rho K, & h\ge t/K.
\end{cases}
\]
The two expressions agree at $h=t/K$.  On the first branch,
$D_t$ decreases because $\rho-1<0$; on the second branch,
it stays constant.  Also, $D_t(h_t)=c(z_t^0)$.

We now bound how far $D_t$ can fall after moving from $h_t$
to $h_t+s$.  On the first branch,
\[
D_t'(h)
=-\rho(1-\rho)K^\rho t^{1-\rho}h^{\rho-2}.
\]
Since $\rho-2<0$, every $h\ge h_t$ satisfies
$h^{\rho-2}\le h_t^{\rho-2}$.  Thus, wherever the derivative
exists along the interval $[h_t,h_t+s]$,
\[
D_t'(h)\ge
-\rho(1-\rho)K^\rho t^{1-\rho}h_t^{\rho-2}.
\]
This remains true on the capped branch, where $D_t'(h)=0$.
The joining point causes no difficulty because $D_t$ is
continuous there.  Integrating the last inequality gives,
for $0\le s\le x_t$,
\[
\begin{aligned}
D_t(h_t+s)-D_t(h_t)
&=\int_{h_t}^{h_t+s}D_t'(h)\,dh\\
&\ge
-\rho(1-\rho)K^\rho t^{1-\rho}h_t^{\rho-2}s.
\end{aligned}
\]
As $D_t(h_t)=c(z_t^0)$, this is precisely
\[
D_t(h_t+s)
\ge c(z_t^0)
-\rho(1-\rho)K^\rho t^{1-\rho}h_t^{\rho-2}s.
\]

Finally, integrate this bound once more, now over
$0\le s\le x_t$:
\begin{align*}
J_\rho(t,h_t+x_t)-J_\rho(t,h_t)
&=\int_0^{x_t}D_t(h_t+s)\,ds\\
&\ge c(z_t^0)x_t
-\frac{\rho(1-\rho)}{2}K^\rho t^{1-\rho}
 \frac{x_t^2}{h_t^{2-\rho}}.
\end{align*}

Combining the two steps yields
\begin{equation}
a(z_t^0)+c(z_t^0)x_t
\le J_\rho(t,h_{t+1})-J_\rho(t-1,h_t)
 +\frac{\rho(1-\rho)}{2}K^\rho t^{1-\rho}
       \frac{x_t^2}{h_t^{2-\rho}}.
\label{eq:full-gap-telescope}
\end{equation}

The first difference telescopes when summed over $t$.  To bound
the errors, note that $x_t\le1$, $h_t\ge1$, and every
$s\in[h_t,h_{t+1}]$ satisfies $s\le2h_t$.  Hence
\[
\frac{x_t^2}{h_t^{2-\rho}}
\le\frac{x_t}{h_t^{2-\rho}}
\le2^{2-\rho}
   \int_{h_t}^{h_{t+1}}s^{\rho-2}\,ds,
\]
and
\[
\sum_{t=1}^T\frac{x_t^2}{h_t^{2-\rho}}
\le2^{2-\rho}\int_1^\infty s^{\rho-2}\,ds
=\frac{2^{2-\rho}}{1-\rho}\le8.
\]
Writing $A=K^\rho T^{1-\rho}$, the total quadratic error
is thus at most $4\rho(1-\rho)A\le A$.  Since
$J_\rho(0,1)\ge0$, summing
\eqref{eq:full-gap-telescope} therefore gives (with $H = H_T$)
\[
\sum_{t=1}^T\bigl(a(z_t^0)+c(z_t^0)x_t\bigr)
\le J_\rho(T,H+1)+A \leq J_\rho(T,H) + 2A,
\]
where the last step uses the concavity of $h\mapsto J_\rho(T,h)$ and thus $J_\rho(T,H+1)-J_\rho(T,H) \leq  J_\rho(T,1)-J_\rho(T,0) = A$.

It remains to account for the difference between $z_t$ and $z_t^0$.  Recall that only when $z_t^0=1/K$ do we instead use
$z_t=1/K-\epsilon=(1-1/(KT))/K$.  This decreases $a$, while
\[
c(z_t)-c(z_t^0)
=\rho K\left[
  \left(1-\frac1{KT}\right)^{\rho-1}-1
 \right]
\le\frac{2\rho}{T}.
\]
Therefore, we have $S_T\le J_\rho(T,H)+2A+2\rho$.
Subtracting the comparator's shifted loss
$J_\rho(T,m)$ by \eqref{eq:full-gap-regret-identity} gives
\begin{equation}
\Reg_F(T)
\le J_\rho(T,H)-J_\rho(T,m)
   +2A+2\rho.
\label{eq:full-gap-regret-bridge}
\end{equation}
It remains to compare $J_\rho(T,H)$ and $J_\rho(T,m) = Am^\rho$.  
If $m\ge1$, the derivative of $h\mapsto J_\rho(T,h)$ at $m$ is 
$A\rho m^{\rho-1}$, so by concavity we have
\[
 J_\rho(T,H)-J_\rho(T,m)
 \le A\rho m^{\rho-1}(H-m)
 \le C_E A\rho\rbr{\sqrt b\,m^{\rho-1/2}
                         +b m^{\rho-1}}
 = O(A),
\]
where the second inequality uses \eqref{eq:full-gap-hedge}.  
If $m=0$, then $J_\rho(T,0)=0$ and $H\le C_Eb$ from \eqref{eq:full-gap-hedge}.
To bound $J_\rho(T,H)$, we compare it to $J_\rho(T,1)=A$, noting that the derivative at $h=1$ is $A\rho$:
\[
 J_\rho(T,H)\le A\bigl(1+\rho(H-1)\bigr)
 \le A\rbr{1+C_Eb/K}=O(A).
\]
Combining everything, we finally conclude that $\Reg_F(T) = O(A) = O(T^{1-\rho})$.
\end{proof}

\section{Technical lemmas} \label{app:helper}
\begin{lemma}[Lower bound on binary relative entropy] \label{lem:binary-kl-lower}
Let $q \in (0, 1)$ and $x \in [0, 1]$, and define
\[
  d(x \,\|\, q) := x \log\frac{x}{q} + (1 - x) \log\frac{1 - x}{1 - q}.
\]
Then
\[
  d(x \,\|\, q) \ge \frac{(x - q)^2}{2(x + q)}.
\]
\end{lemma}
\begin{proof}
For any $u \ge 0$, since $\frac{\mathrm{d}^2}{\mathrm{d}s^2}(s \log s - s + 1) = \frac{1}{s} \ge \frac{1}{u + 1}$ for all $s$ between $1$ and $u$, Taylor's theorem at $1$ gives $u \log u - u + 1 \ge \frac{(u - 1)^2}{2(u + 1)} \ge 0$. Writing
\[
  d(x \,\|\, q) = \Bigl(x \log\frac{x}{q} - x + q\Bigr) + \Bigl((1 - x)\log\frac{1 - x}{1 - q} - (1 - x) + (1 - q)\Bigr),
\]
 dropping the nonnegative second term, and applying the bound at $u = x/q$ to the first term yields the claim.
\end{proof}

\begin{lemma}[Span seminorm bound] \label{lem:span-seminorm}
Let $x, v \in \R^K$ and assume that $\langle \one, v \rangle = 1$. Then
\begin{align*}
|\langle x, v \rangle| \leq \|x\|_{\sp} \|v\|_1
\end{align*}
\end{lemma}
\begin{proof}
The span seminorm is dual to the $\ell_1$ norm when the latter is restricted to the subspace tangent to $\one$, i.e., the subspace 
$\left\{ v \in \R^K : \langle \one, v \rangle = 0 \right\}$. 
Indeed, it is easy to see that for any vector $x \in \R^K$,
\begin{align*}
\sup_{v \in \R^K : \|v\|_1 = 1, \langle \one, v \rangle = 0} 
    \langle v, x \rangle 
= \frac{1}{2} \max_j x_j - \frac{1}{2} \min_j x_j 
= \|v\|_{\sp} 
\end{align*}
Hence, for any $v \in \R^K$ with $\langle \one, v \rangle = 1$, it holds that $|\langle x, v \rangle| \leq \|x\|_{\sp} \|v\|_1$.
\end{proof}

\begin{lemma} \label{lem:convexity-helper-1}
Let $f : [0, 1] \rightarrow \R$ be convex. 
Then $h(x) = x f'(x) - f(x)$ is non-decreasing.
\end{lemma}
\begin{proof}
Suppose for a contradiction that $h$ decreases somewhere. If $h$ ever decreases on $[0, 1]$, then there exists $y > x$ such that 
\begin{align*}
y f'(y) - f(y) < x f'(x) - f(x) ,
\end{align*}
which is equivalent to
\begin{align*}
f(x) - f(y) 
&< x f'(x) - y f'(y) \\
&\leq x f'(y) - y f'(y) \\ 
&= f'(y) (x - y) ,
\end{align*}
a contradiction of the convexity of $f$; the last inequality used the fact that $f'$ is non-decreasing (from convexity of $f$) and $x \geq 0$.
\end{proof}

\begin{lemma} \label{lem:convexity-helper-2}
Let $f : [0, 1] \rightarrow \R$ be convex. 
Then $h(y) = f(x) + (1 - x) f'(x)$ is non-decreasing.
\end{lemma}
\begin{proof}
The proof is similar to the proof of Lemma~\ref{lem:convexity-helper-1}. 
Suppose for a contradiction that $h$ decreases somewhere. If $h$ ever decreases on $[0, 1]$, then there exists $y > x$ such that 
\begin{align*}
f(y) + (1 - y) f'(y) < f(x) + (1 - x) f'(x) ,
\end{align*}
which is equivalent to
\begin{align*}
f(y) - f(x) < (1 - x) f'(x) - (1 - y) f'(y) .
\end{align*}
Now, since $f$ is convex, $f'(x) \leq f'(y)$, which together with $1 - x \geq 0$ gives $(1 - x) f'(x) \leq (1 - x) f'(y)$ and hence
\begin{align*}
f(y) - f(x) 
< (1 - x) f'(y) - (1 - y) f'(y) 
= f'(y) (y - x) ,
\end{align*}
a contradiction of the convexity of $f$.
\end{proof}

\begin{lemma} \label{lem:ancestor-gap-lower-bound}
Let $a$ and $m$ satisfy $1 \leq a \leq m$. Then
\begin{align*}
a - m (1 - (1 - 1/m)^a)
\geq \frac{a (a - 1)}{4 m} .
\end{align*}
\end{lemma}
\begin{proof}
When $m = 1$, then $a = 1$ and the inequality is trivially true as both sides of the inequality are $0$. If $m = 2$ and $a \in [1, 2]$, the inequality becomes
\begin{align*}
a - 2 (1 - (1/2)^a) \geq a (a - 1) / 8 ;
\end{align*}
it suffices to show that
\begin{align*}
a - 2 (1 - (1/2)^2) \geq a (a - 1) / 8 ,
\end{align*}
which is easily verified for $a \in [1, 2]$ (the worst case is $a = 1$).

We now consider the case of $m \geq 3$. Define the function $h(a) = a - m (1 - (1 - 1/m)^a) - \frac{a (a - 1)}{4 m}$. We will show that this function is nonnegative for $a$ in the range $[1, m]$. Our strategy will be to first establish that $h'$ is nonnegative and to then show that $h(1) \geq 0$. To see that $h'$ is nonnegative, we will first show that the second derivative of $h'$ (which is $h'''$) is nonpositive, which implies that $h'$ is concave. Consequently, $h'$ is minimized at either $a = 1$ or $a = m$, and so it suffices to show nonnegativity of $h'$ at both of these endpoints.

Now, observe that
\begin{align*}
h'''(a) = -m \left( \frac{m}{m-1} \right)^a \log^3 \left( \frac{m}{m-1} \right) .
\end{align*}
Hence, $h'$ is indeed concave. Now, $h'$ is
\begin{align*}
h'(a) = \frac{-4 m^2 \left( \frac{m-1}{m} \right)^a \log \frac{m}{m-1} - 2 a + 4 m + 1}{4 m} .
\end{align*}

At $a = 1$, the sign of $h'(1)$ is the same as the sign of
\begin{align*}
-4 m (m - 1) \log \frac{m}{m-1} - 1 + 4 m .
\end{align*}
Dividing by $4 m$, it suffices to establish that
\begin{align*}
1 - (m - 1) \log \frac{m}{m-1} \geq \frac{1}{4 m} .
\end{align*}
Using the inequality $\log(1 + x) \leq \frac{x (6 + x)}{6 + 4 x}$ gives (after some algebra)
\begin{align*}
1 - (m - 1) \log \frac{m}{m-1} 
\geq 1 - \frac{6 + \frac{1}{m}}{6 + \frac{4}{m-1}} 
= \frac{3}{6 m - 2}
\end{align*}
which it is easy to verify is lower bounded by $\frac{1}{4 m}$. Hence, $h'(1)$ is nonnegative.

At $a = m$, the sign of $h'(m)$ is the same as the sign of
\begin{align*}
h'(m) 
&= -4 m^2 \left( \frac{m-1}{m} \right)^m \log \frac{m}{m-1} + 2 m + 1 \\
&\geq -\frac{4}{e} m^2 \log \frac{m}{m-1} + 2 m + 1 \\
&\geq -\frac{4}{e} \frac{m^2}{m-1} + 2 m + 1 \\
&= m \left(2 - \frac{4}{e} \left(1 + \frac{1}{m-1} \right) + \frac{1}{m} \right) ,
\end{align*}
where the first inequality is from $(1 - \frac{1}{m})^m \leq e^{-1}$ and the second inequality is from $\log(1 + x) \leq x$. 
To verify nonnegative, we check that $2 - \frac{4}{e} \left(1 + \frac{1}{m-1} \right) + \frac{1}{m}$ is nonnegative. This expression is increasing in $m$ and is nonnegative as soon as $m = 3$.

In conclusion, $h'$ is concave, it is nonnegative at its endpoints, and hence $h$ is increasing. It remains to evaluate $h(1)$. It is easy to see that $h(1) = 0$, and so the inequality holds.
\end{proof}

\begin{lemma}[Bernstein to Multivariate Bernstein]
\label{lem:bernstein-to-multi-bernstein}
Let $F : \Delta_K \rightarrow \R$ be convex and $T \geq 1$. For some $p, v \in \Delta_K$, let $f : [0, 1] \rightarrow \R$ be defined as $f(x) = F(x p + (1 - x) v)$. Then
\begin{align*}
\sup_{x \in [0, 1]} \left\{
    \mathbb{E}_{S \sim \mathrm{Bin}(T, x)}[ f(S/T) ]                 - f(x)
\right\}
\leq \sup_{q \in \Delta_K} \left\{
         \mathbb{E}_{M \sim \mathrm{Mult}(T, q)}[F(M/T)]
         - F(q)
     \right\} .
\end{align*}
\end{lemma}
\begin{proof}
Let $x \in [0, 1]$ be arbitrary. The idea of the proof is to construct an explicit coupling between draws from $\mathrm{Bern}(x)$ (with $x \in [0, 1]$) and draws from $\Mult(T, q)$ (with $q = x p + (1 - x) v$ lying along this ray). More explicitly, let $B_T f(x) := \mathbb{E}_{S \sim \mathrm{Bin}(T, x)}[f(S/T)]$. For any $x \in [0, 1]$, draw $\xi_1, \dots, \xi_T \stackrel{\mathrm{iid}}{\sim} \mathrm{Bern}(x)$, and conditional on $\xi_t$, draw $Y_t \in \{e_1, \dots, e_K\}$ from $p$ if $\xi_t = 1$ and from $v$ if $\xi_t = 0$. Marginally $M := \sum_{t=1}^T Y_t \sim \mathrm{Mult}\bigl(T, x p + (1 - x) v\bigr)$, while conditional on $S := \sum_{t=1}^T \xi_t \sim \mathrm{Bin}(T, x)$ we have $\mathbb{E}[M/T \mid S] = \frac{S}{T} p + \bigl(1 - \frac{S}{T}\bigr) v$. Conditional Jensen's inequality thus gives
\begin{align*}
B_T f(x) - f(x)
&= \mathbb{E}\Bigl[ F \bigl( \mathbb{E}[M / T \mid S] \bigr) \Bigr] 
  - F \bigl( x p + (1 - x) v \bigr) \\
&\leq \mathbb{E}[ F(M/T) ] - F \bigl( x p + (1 - x) v \bigr) \\
&\leq \sup_{q \in \Delta_K} \left\{
          \mathbb{E}_{M \sim \mathrm{Mult}(T, q)}[F(M/T)]
          - F(q)
      \right\} .
\end{align*}
\end{proof} 

\section{Tight regret bounds in binary prediction}
\label{app:tight_bounds_binary}

We separate into two regimes: when curvature is ``singular'' in the interior of the simplex (here $(0,1)$ in the binary setting) or on the boundary.
Interior singularities are handled by an accumulation bound and a regular-variation criterion.
While regular variation likely plays a similar role on the boundary, to simplify exposition we give a direct proof for unbounded Tsallis losses.
We then give a tighter lower bound and the logarithmic example.
We fix $K=2$ throughout.

\subsection{Preliminaries}
\label{app:tr-prelim}

\subsubsection{Notation and inputs from the main analysis}
\label{app:tr-notation}
Upper-bound statements concern finite continuous convex potentials $F:[0,1]\to\mathbb R$.
We identify a binary distribution with its probability of label $1$, and relabel the other class as $0$.
The canonical representation \eqref{eq:canonical} becomes $\ell_F(p,y)=-F(p)-F'(p)(y-p)$, and the Bregman divergence in eq.~\eqref{eq:W-definition2} becomes $D_F(x,p)=F(x)-F(p)-F'(p)(x-p)$, with $p\in(0,1)$.
Curvature inequalities for an absolutely continuous derivative are understood a.e.
We write $R_F^{\mathrm{LP}}(T)$ for the worst-case expected regret of Algorithm~\ref{alg:main} (the supremum of $\Reg_F(T)$ over label strings) and $R_F^*(T)$ for minimax regret, and recall the binary specialization of eq.~\eqref{eq:L-definition}:
\begin{equation}\label{eq:tr-bernstein}
 L_F(t)=t\sup_{p\in[0,1]}
 \left\{\mathbb E_{S\sim\operatorname{Bin}(t,p)}F(S/t)-F(p)\right\}.
\end{equation}
As in Algorithm~\ref{alg:main}, $N_t$ denotes the vector of observed label counts and $a_t=N_{t-1}+\one$ includes one pseudocount per label.
In binary notation, the scalar forecast is $P_t\sim\operatorname{Beta}(a_{t,1},a_{t,0})$, where $a_{t,i}=1+N_{t-1,i}$ and $a_{t,1}+a_{t,0}=t+1$.
For generic positive integer counts $a,b$, let $\tau=a+b$ and $P\sim\operatorname{Beta}(a,b)$; expectations under this law are denoted by $\mathbb E_{a,b}$, and we abbreviate $\delta_F^i((a,b))$ as $\delta_F^i(a,b)$.
For $F'$ locally absolutely continuous on $(0,1)$, the stability decrements defined in Lemma~\ref{lem:decomposition} satisfy
\begin{equation}\label{eq:tr-stability-integrals}
 \delta_F^1(a,b)=\frac1a\mathbb E[P(1-P)^2F''(P)],\qquad
 \delta_F^0(a,b)=\frac1b\mathbb E[P^2(1-P)F''(P)].
\end{equation}
To obtain these formulas, apply beta integration by parts to the covariance identity in the proof of Lemma~\ref{lem:stability}, using $\partial_p\ell_F(p,1)=-(1-p)F''(p)$ and $\partial_p\ell_F(p,0)=pF''(p)$.
The loss expectations are finite because $F'\in L^1(0,1)$ for a finite continuous convex potential and integer-parameter beta densities are bounded.
Lemmas~\ref{lem:decomposition} and~\ref{lem:BTPL}, with $\Lambda_F(\one)\le2\|F\|_\infty$ after the normalization \eqref{eq:normalization}, give
\begin{equation}\label{eq:tr-master}
 R_F^{\mathrm{LP}}(T)\le V_F(T)+4\|F\|_\infty
       +\sup_{i_{1:T}}\sum_{t=1}^T\delta_F^{i_t}(a_t),
 \quad
 V_F(T)=T\sup_{0\le p\le1}\left\{F(p)-F\left(\frac{Tp+1}{T+2}\right)\right\}.
\end{equation}
As noted before eq.~\eqref{eq:normalization}, affine changes to $F$ leave regret and $L_F$ unchanged.
The empirical frequency is $\hat p_T=N_{T,1}/T$, the scalar version of the paper's $N_T/T$; by eq.~\eqref{eq:comparator}, the infimal constant-prediction loss is $-TF(\hat p_T)$.
For random binary labels $Y_t$, this is equivalently $\hat p_T=T^{-1}\sum_{t=1}^TY_t$.
The i.i.d.\ lower bound of Theorem~\ref{thm:main} is $L_F(T)\le R_F^*(T)\le R_F^{\mathrm{LP}}(T)$.
Unless otherwise specified, the constants hidden in $O(\cdot)$, $\lesssim$, $\gtrsim$, and $\asymp$ may depend on the fixed potential and its parameters, but not on $T$.

\subsubsection{Regular variation}
\label{app:tr-rv-prelim}
A positive measurable function $A$, defined for all sufficiently large arguments, is \emph{regularly varying at infinity with index $\rho$} if
\[
 \frac{A(\lambda x)}{A(x)}\longrightarrow\lambda^\rho
 \quad(x\to\infty),\qquad \lambda>0.
\]
Regular variation at zero is defined by the same ratio limit as $x\downarrow0$.
A positive sequence $(A(n))_{n\ge1}$, such as $L_F$, is regularly varying if its step interpolation $x\mapsto A(\lfloor x\rfloor)$ is; this is the convention of the introduction.
The only fact we use is Potter's bound~\citep[Theorem~1.5.6]{bingham1987regular}: if $A$ is regularly varying at infinity with index $\rho$, then for every $\varepsilon>0$ there are $C$ and $x_0$ such that
\begin{equation}\label{eq:tr-potter}
 \frac{A(x)}{A(y)}\le C\max\Bigl\{\Bigl(\frac xy\Bigr)^{\rho-\varepsilon},\Bigl(\frac xy\Bigr)^{\rho+\varepsilon}\Bigr\}
 \qquad(x,y\ge x_0).
\end{equation}

\subsection{Interior singularities}
\label{app:tr-upper}

\begin{theorem}[Accumulation bound]\label{thm:tr-accumulation}

Let $F:[0,1]\to\mathbb R$ be convex, with $F'$ absolutely continuous on $[0,1]$, and suppose $F''$ is essentially bounded on neighborhoods of $0$ and $1$.
Then, for every integer $T\ge2$,
\begin{equation}\label{eq:tr-accumulation-bound}
 R_F^{\mathrm{LP}}(T)\lesssim 
 \log T+\sum_{t=1}^T\frac{L_F(t)}t.
\end{equation}
\end{theorem}

The key step needed is to replace the label count in the denominator of Lemma~\ref{lem:stability} by the total count $\tau=t+1$.
The next two lemmas justify this replacement.
Lemma~\ref{lem:tr-comparable-counts} shows that this replacement only adds a constant factor when both counts are at least a fixed fraction of $\tau$.
Lemma~\ref{lem:tr-small-counts} shows that all remaining rounds together cost only $O(\log T)$.
Thus, up to this additive cost, we may restrict attention to rounds with both counts proportional to $t$.

\begin{lemma}[Stability when both counts are large]\label{lem:tr-comparable-counts}
Let $F:[0,1]\to\mathbb R$ be continuous and convex.
For positive integers $a,b$, let $\tau=a+b$.
If $\min\{a,b\}\ge\gamma\tau$ for some $\gamma>0$, then
\begin{equation}\label{eq:tr-accumulation-bulk}
 \delta_F^i(a,b)\le\frac{C_0}{\gamma}\frac{L_F(\tau)}\tau,
 \qquad i\in\{0,1\},
\end{equation}
where $C_0$ is the universal constant of Lemma~\ref{lem:window}.
\end{lemma}
\begin{proof}
For $P\sim\operatorname{Beta}(a,b)$, Lemma~\ref{lem:stability}, followed by Lemma~\ref{lem:window} with $n=\tau$, gives
\[
 \delta_F^1(a,b)
 \le\frac{\tau}{a}\operatorname{Cov}(F'(P),P)
 \le\frac{C_0L_F(\tau)}a
 \le\frac{C_0}{\gamma}\frac{L_F(\tau)}\tau.
\]
For label $0$, apply the same argument to $x\mapsto F(1-x)$ and $1-P\sim\operatorname{Beta}(b,a)$.
This reflection preserves $L_F$, and the denominator is now $b\ge\gamma\tau$.
\end{proof}

\begin{lemma}[Stability when one count is small]\label{lem:tr-small-counts}
Under the hypotheses of Theorem~\ref{thm:tr-accumulation}, choose $0<\eta<1/2$ and $M<\infty$ such that $F''\le M$ a.e. outside $[\eta,1-\eta]$.
For positive integers $a,b$, let $\tau=a+b$.
If $\min\{a,b\}<\eta\tau/2$, then
\begin{equation}\label{eq:tr-accumulation-endpoint}
 \delta_F^i(a,b)\le\frac M\tau+C_\eta\|F''\|_1\tau e^{-c_\eta\tau},
 \qquad i\in\{0,1\},
\end{equation}
for positive constants $C_\eta,c_\eta$ depending only on $\eta$, where $\|F''\|_1=\int_0^1F''(p)\,dp$ is the total curvature of $F$.
In particular, $\delta_F^i(a,b)\lesssim 1/\tau$.
\end{lemma}
\begin{proof}
Write $c_1=a$, $c_0=b$, and $P\sim\operatorname{Beta}(a,b)$.
Lemma~\ref{lem:stability} and the beta Stein identity (Lemma~\ref{lem:stein}, with $\phi=F'$) give
\begin{equation}\label{eq:tr-accumulation-curvature}
 \delta_F^i(a,b)
 \le\frac{\tau}{c_i}\operatorname{Cov}(F'(P),P)
 =\frac1{c_i}\mathbb E[P(1-P)F''(P)].
\end{equation}
For label $0$, the covariance is the same by reflection.
Stein's identity applies because $F'$ is absolutely continuous and
$\|F''\|_1=F'(1)-F'(0)<\infty$; the integer-parameter beta density is bounded.

Split this curvature integral into the endpoint region and $[\eta,1-\eta]$.
On the endpoint region, $F''\le M$, and its contribution is at most $M/\tau$ for either label:
\[
 \frac M a\mathbb E[P(1-P)]\le\frac M a\mathbb EP=\frac M\tau,
 \qquad
 \frac M b\mathbb E[P(1-P)]\le\frac M b\mathbb E(1-P)=\frac M\tau.
\]
On the interior region, we use that the small-count condition $\min\{a,b\}<\eta\tau/2$ gives the density estimate
\begin{equation}\label{eq:tr-interior-beta-tail}
 \sup_{p\in[\eta,1-\eta]}\beta_{a,b}(p)
 \le C_\eta\tau e^{-c_\eta\tau}.
\end{equation}
To prove eq.~\eqref{eq:tr-interior-beta-tail}, write
\[
 \beta_{a,b}(p)=(\tau-1)
 \mathbb P\bigl(\operatorname{Bin}(\tau-2,p)=a-1\bigr).
\]
Suppose $a<\eta\tau/2$; the case $b<\eta\tau/2$ is symmetric.
For $\tau\ge2+4/\eta$, we have $(a-1)/(\tau-2)\le a/\tau+1/(\tau-2)<3\eta/4$, so $|(a-1)/(\tau-2)-p|\ge\eta/4$ for every $p\in[\eta,1-\eta]$.
Hoeffding's inequality therefore bounds the binomial probability by $2e^{-2(\tau-2)(\eta/4)^2}$.
For $\tau<2+4/\eta$, the trivial bound $\beta_{a,b}\le\tau-1$ gives the same estimate once $C_\eta\ge e^{c_\eta(2+4/\eta)}$.
This proves eq.~\eqref{eq:tr-interior-beta-tail}.

Returning to the interior contribution to eq.~\eqref{eq:tr-accumulation-curvature}: since $c_i\ge1$ and $p(1-p)\le1$, eq.~\eqref{eq:tr-interior-beta-tail} bounds it by
\[
 \frac1{c_i}\int_\eta^{1-\eta}p(1-p)F''(p)\beta_{a,b}(p)\,dp
 \le C_\eta\|F''\|_1\tau e^{-c_\eta\tau}.
\]

Together the two contributions prove eq.~\eqref{eq:tr-accumulation-endpoint}.
Since $\sup_{\tau\ge2}\tau^2e^{-c_\eta\tau}<\infty$, the right-hand side of eq.~\eqref{eq:tr-accumulation-endpoint} is also $O(1/\tau)$, which is the final claim of the lemma.
\end{proof}

\begin{proof}[Proof of Theorem~\ref{thm:tr-accumulation}]
Choose $\eta$ as in Lemma~\ref{lem:tr-small-counts}.
At round $t$, the total count is $\tau=t+1$.
If both counts are at least $\eta\tau/2$, Lemma~\ref{lem:tr-comparable-counts} replaces the label-count denominator by $\tau$.
Otherwise Lemma~\ref{lem:tr-small-counts} applies.
Consequently, uniformly over label strings,
\begin{align*}
 \sum_{t=1}^T\delta_F^{i_t}(a_t)
 &\lesssim \sum_{t=1}^T\frac{L_F(t+1)}{t+1}
   +\sum_{t=1}^T\frac1{t+1}\\
 &\lesssim \sum_{t=1}^T\frac{L_F(t)}t+\log T.
\end{align*}
The last step uses that $L_F(t)/t=\sup_p\{B_tF(p)-F(p)\}$ is nonincreasing in $t$, since the Bernstein polynomials of a convex function decrease with the degree~\citep{phillips2003bernstein}.
Finally, the regret decomposition \eqref{eq:tr-master}, recalled from Lemmas~\ref{lem:decomposition} and~\ref{lem:BTPL}, adds only $O(1)$:
$F'$ is bounded, and Laplace smoothing moves $p$ by at most $1/(T+2)$, so $V_F(T)\le\|F'\|_\infty$.
Eq.~\eqref{eq:tr-accumulation-bound} now follows.
\end{proof}

\begin{corollary}[Sharp regret under regular variation]\label{cor:tr-rv}
Under the hypotheses of Theorem~\ref{thm:tr-accumulation}, suppose $L_F(T)\asymp A(T)$ for all sufficiently large $T$, where $A$ is regularly varying with index $\rho>0$.
Then
\begin{equation}\label{eq:tr-sharp}
 R_F^*(T)\asymp R_F^{\mathrm{LP}}(T)\asymp L_F(T).
\end{equation}
\end{corollary}
For instance, one may take $A=L_F$ when $L_F$ is itself regularly varying, or $A(T)=T^\rho$ when $L_F(T)\asymp T^\rho$.
\begin{proof}
Potter's bound~\eqref{eq:tr-potter} for $A$ with $\varepsilon=\rho/2$, together with $L_F\asymp A$, gives $t_0$ and $C$ such that
\begin{equation}\label{eq:tr-poly-growth}
 L_F(t)\le C\,(t/T)^{\rho/2}L_F(T)\qquad(t_0\le t\le T).
\end{equation}
Hence
\[
 \sum_{t=t_0}^T\frac{L_F(t)}t
 \le\frac{C\,L_F(T)}{T^{\rho/2}}\sum_{t=1}^T t^{\rho/2-1}
 \le C\Bigl(1+\frac2\rho\Bigr)L_F(T),
\]
while the terms with $t<t_0$ contribute $O(1)$, since $L_F(t)\le t(\max F-\min F)$.
Taking $t=t_0$ in eq.~\eqref{eq:tr-poly-growth} shows $L_F(T)\gtrsim T^{\rho/2}$, so also $\log T \lesssim L_F(T)$.
Theorem~\ref{thm:tr-accumulation} therefore gives $R_F^{\mathrm{LP}}(T)\lesssim L_F(T)$, and the i.i.d.\ lower bound of Theorem~\ref{thm:main} gives $R_F^*(T)\ge L_F(T)$.
\end{proof}

\subsection{Symmetric applications}
\label{app:tr-symmetric}
The following elementary estimate handles both the power cusp and the logarithmic example below.
It requires no regular-variation analysis of the curvature.

\begin{lemma}[Symmetric profiles]\label{lem:tr-profiles}
Let $h\in C^1[0,1/2]\cap C^2(0,1/2]$, with $h(0)=h'(0)=0$, and suppose $h''$ is nonnegative and nonincreasing.
For $F(p)=h(|p-1/2|)$ and every integer $T\ge4$,
\begin{equation}\label{eq:tr-profile-bound}
 L_F(T)\asymp T h(T^{-1/2}),
\end{equation}
with universal comparison constants.
\end{lemma}
\begin{proof}
Since $h''\ge0$ and $h'$ is continuous at $0$ with $h'(0)=0$, we have $\int_0^{1/2}h''=\lim_{\epsilon\downarrow0}\int_\epsilon^{1/2}h''=h'(1/2)<\infty$.
Thus $h'$ is absolutely continuous on $[0,1/2]$.
Since $h'(0)=0$, it follows that $F'(p)=\operatorname{sgn}(p-1/2)\,h'(|p-1/2|)$ is absolutely continuous on $[0,1]$.
Also, for $|p-1/2|\ge1/4$, monotonicity of $h''$ gives $F''(p)=h''(|p-1/2|)\le h''(1/4)$, so $F''$ is bounded near the endpoints.
In particular, Theorem~\ref{thm:tr-accumulation} applies to $F$.

Let $r=T^{-1/2}\le1/2$.
Since $h''$ is nonincreasing, $h'$ is concave.
  Combining with $h'(0)=0$ we have
\begin{equation}\label{eq:tr-hprime-concave}
 h'(\gamma u)\ge\gamma h'(u)\qquad(0\le\gamma\le1,\ 0\le u\le1/2).
\end{equation}
Hence, substituting $v=\gamma u$,
$h(\gamma r)=\int_0^{\gamma r}h'(v)\,dv=\gamma\int_0^r h'(\gamma u)\,du\ge\gamma^2\int_0^r h'(u)\,du=\gamma^2h(r)$.
Applying eq.~\eqref{eq:tr-hprime-concave} with $\gamma=u/r$ gives $h'(u)\ge(u/r)h'(r)$ for $u\le r$, and integrating over $[0,r]$ gives $h(r)\ge rh'(r)/2$.
Finally, since $h''$ is nonincreasing, $rh''(r)\le\int_0^r h''=h'(r)$.
In summary, we have
\begin{align}
 h(\gamma r)&\ge\gamma^2h(r)\qquad(0\le\gamma\le1),\label{eq:tr-profile-scaling-h}\\
 r^2h''(r)&\le rh'(r)\le2h(r).\label{eq:tr-profile-scaling-deriv}
\end{align}

\emph{Upper bound.}
The central interval $|p-1/2|\le r$ has total curvature $2h'(r)$, while outside it $F''\le h''(r)$.
Consequently, since $F'(z)-F'(p)=\int_p^zF''$, for any $z,p\in[0,1]$,
\[
 |F'(z)-F'(p)|\le2h'(r)+h''(r)|z-p|.
\]
Since $F'$ is nondecreasing, $F'(z)-F'(p)$ has the sign of $z-p$, so for any $x\in[0,1]$,
\[
 D_F(x,p)=\int_p^x\bigl(F'(z)-F'(p)\bigr)\,dz
 \le\Bigl|\int_p^x\bigl(2h'(r)+h''(r)|z-p|\bigr)\,dz\Bigr|
 =2h'(r)|x-p|+\tfrac12h''(r)(x-p)^2.
\]

For $X=S/T$, $S\sim\operatorname{Bin}(T,p)$, we have $\mathbb EX=p$ and $\operatorname{Var}(X)\le r^2/4$, so $\mathbb E|X-p|\le\sqrt{\operatorname{Var}(X)}\le r/2$ by Cauchy--Schwarz.
Taking expectations in the bound on $D_F$ and then applying eq.~\eqref{eq:tr-profile-scaling-deriv} gives, uniformly over $p$,
\[
 \mathbb EF(X)-F(p)=\mathbb ED_F(X,p)
 \le rh'(r)+\tfrac18r^2h''(r)\le\tfrac94h(r).
\]
Taking the supremum over $p$, multiplying by $T$, and recalling $r=T^{-1/2}$ gives $L_F(T)\le\tfrac94\,T\,h(T^{-1/2})$.

\emph{Lower bound.}
Take $p=1/2$ and let $W=(X-1/2)^2$.
The binomial moments give $\mathbb EW=r^2/4$ and $\mathbb EW^2\le3r^4/16$.
Recall $F(1/2)=h(0)=0$.  We have $h'\ge0$ because $h'(0)=0$ and $h''\ge0$, so $h$ is nondecreasing.
By eq.~\eqref{eq:tr-profile-scaling-h} with $\gamma=u/r$ for $u\le r$, and by monotonicity of $h$ for $u\ge r$,
\[
 h(u)\ge h(r)\min\{u^2/r^2,1\}\qquad(0\le u\le1/2).
\]
Let $Z=W/r^2=T(X-1/2)^2$, so $\mathbb EZ=1/4$ and $\mathbb EZ^2\le3/16$.
Using $\min\{z,1\}=z-(z-1)_+$ and $(z-1)_+\le z^2/4$ for all $z\ge0$,
\[
 \mathbb EF(X)-F(1/2)=\mathbb E\,h(|X-1/2|)
 \ge h(r)\,\mathbb E\min\{Z,1\}
 \ge h(r)\Bigl(\frac14-\frac3{64}\Bigr)
 =\frac{13}{64}h(r).
\]
Since $L_F(T)\ge T\bigl(\mathbb EF(X)-F(1/2)\bigr)$ and $r=T^{-1/2}$, we conclude $L_F(T)\ge\tfrac{13}{64}\,T\,h(T^{-1/2})$.
\end{proof}

Now suppose $h$ satisfies the hypotheses of Lemma~\ref{lem:tr-profiles} and is regularly varying at zero with index $\beta\in(1,2)$.
Then $A(t)=t\,h(t^{-1/2})$ is regularly varying with index $1-\beta/2>0$, since
\[
 \frac{A(\lambda t)}{A(t)}
 =\lambda\,\frac{h(\lambda^{-1/2}t^{-1/2})}{h(t^{-1/2})}
 \longrightarrow\lambda^{1-\beta/2}.
\]
Lemma~\ref{lem:tr-profiles} gives $L_F\asymp A$, so Corollary~\ref{cor:tr-rv} gives
\[
 R_F^*(T)\asymp R_F^{\mathrm{LP}}(T)\asymp L_F(T)\asymp T\,h(T^{-1/2}).
\]
For example, $h(r)=r^\beta$ gives the rate $\Theta(T^{1-\beta/2})$.
More generally, let $h(r)=r^\beta\ell^\gamma$ with $\ell=\log(C/r)$ and $\gamma$ real.
Such an $h$ is still regularly varying at zero with index $\beta$, because $\log(C/(\lambda r))/\log(C/r)\to1$.
A direct computation gives
\[
 h''(r)=r^{\beta-2}\ell^\gamma\bigl[\beta(\beta-1)+O(1/\ell)\bigr],
 \qquad
 h'''(r)=r^{\beta-3}\ell^\gamma\bigl[\beta(\beta-1)(\beta-2)+O(1/\ell)\bigr],
\]
and $\ell\ge\log(2C)$ on $(0,1/2]$.
Hence, for $C$ large enough depending on $\beta$ and $\gamma$, we have $h''>0$ and $h'''<0$ on $(0,1/2]$; also $h(0)=h'(0)=0$ because $\beta>1$.
So $h$ satisfies the hypotheses of Lemma~\ref{lem:tr-profiles}, and the resulting rate is $\Theta(T^{1-\beta/2}(\log T)^\gamma)$.

\subsection{Boundary powers: a direct Tsallis argument}
\label{app:tr-boundary}

Boundary powers admit a direct moment argument, independent of the interior analysis and of regular variation.

\begin{proposition}[Unbounded binary Tsallis losses]\label{prop:tr-tsallis}
For every fixed $0<a<1$, both $f_a(p)=-p^a$ and the symmetric potential $F_a(p)=-p^a-(1-p)^a$ satisfy
\[
 L_F(T)\asymp R_F^*(T)\asymp R_F^{\mathrm{LP}}(T)
 \asymp T^{1-a}.
\]
These potentials induce unbounded proper losses.
\end{proposition}
\begin{proof}
We first reduce to $f(p)=-p^a$.
On each label string, regret is additive in the potential, so the symmetry $p\mapsto1-p$ gives $R_{F_a}^{\mathrm{LP}}(T)\le2R_f^{\mathrm{LP}}(T)$.
Bernstein gaps are nonnegative and also additive, so $L_{F_a}(T)\ge L_f(T)$.
Since $L_F\le R_F^*\le R_F^{\mathrm{LP}}$ for every potential, it suffices to prove $L_f(T)\gtrsim T^{1-a}$ and $R_f^{\mathrm{LP}}(T)\lesssim T^{1-a}$.

\emph{Lower bound on $L_f$.}
Take $p=1/(2T)$ and $S\sim\operatorname{Bin}(T,p)$, so that $\mathbb ES=1/2$.
Since $S^a\le S$ for integers $S\ge0$, we have $\mathbb ES^a\le1/2$, and therefore
\[
 L_f(T)\ge T\bigl[p^a-\mathbb E(S/T)^a\bigr]
 =T^{1-a}\bigl(2^{-a}-\mathbb ES^a\bigr)
 \ge T^{1-a}\bigl(2^{-a}-\tfrac12\bigr),
\]
which is positive because $a<1$.

\emph{Upper bound on $R_f^{\mathrm{LP}}$.}
We bound the terms of eq.~\eqref{eq:tr-master} in turn; the constant term is $4\|f\|_\infty=4$.
For the smoothing term, subadditivity of $u\mapsto u^a$ gives $|x^a-y^a|\le|x-y|^a$, and smoothing moves $p$ by at most $1/(T+2)$, so $V_f(T)\le T(T+2)^{-a}\le T^{1-a}$.
For the stability terms, write $k,l\ge1$ for the counts and $\tau=k+l\le T+1$.
The beta moment formula gives
\[
 \mathbb E_{k,l}P^{a-1}
 =\frac{\Gamma(k+a-1)\Gamma(\tau)}
        {\Gamma(k)\Gamma(\tau+a-1)}
 \le C_a(k/\tau)^{a-1}.
\]
The inequality follows from Wendel's inequality $(x/(x+s))^{1-s}x^s\Gamma(x)\le\Gamma(x+s)\le x^s\Gamma(x)$, valid for $x>0$ and $0<s<1$~\citep{wendel1948note}.
With $x=k-1$ and $s=a$, its upper half gives $\Gamma(k+a-1)/\Gamma(k)\le(k-1)^{a-1}\le2^{1-a}k^{a-1}$ for $k\ge2$; for $k=1$ this ratio is $\Gamma(a)$.
With $x=\tau-1$ and $s=a$, its lower half gives $\Gamma(\tau)/\Gamma(\tau+a-1)\le(\tau-1+a)^{1-a}\le\tau^{1-a}$.
Thus $C_a=\max\{2^{1-a},\Gamma(a)\}$ suffices.
Since $f''(p)=a(1-a)p^{a-2}$, the stability integrals yield
\[
 \delta_f^1(k,l)\le\frac{a(1-a)}k\mathbb E P^{a-1}
       \le C_a T^{1-a}k^{a-2},
 \qquad
 \delta_f^0(k,l)\le\frac{a(1-a)}l\mathbb E(1-P)
       =\frac{a(1-a)}\tau.
\]
The first bound sums to $O(T^{1-a})$ because $k$ takes distinct integer values on label-$1$ rounds and $\sum_{k\ge1}k^{a-2}<\infty$.
The second sums to $O(\log(eT))=O(T^{1-a})$, because $\tau=t+1$ takes distinct values.
Together with the smoothing and constant terms, eq.~\eqref{eq:tr-master} gives $R_f^{\mathrm{LP}}(T)\lesssim T^{1-a}$.

\emph{Unboundedness.}
The loss $\ell_f(p,1)=(1-a)p^a+ap^{a-1}$ tends to $\infty$ as $p\downarrow0$.
The symmetric loss is
\[
 \ell_{F_a}(p,1)=(1-a)\bigl(p^a+(1-p)^a\bigr)+ap^{a-1},
 \qquad \ell_{F_a}(p,0)=\ell_{F_a}(1-p,1),
\]
which likewise tends to $\infty$ as $p\downarrow0$.
\end{proof}

\subsection{Dependent adversaries and the variance--curvature tradeoff}
\label{app:tr-lower}

We now give a tighter lower bound, which can be strictly tighter in sub-polynomial regret regimes.
The central idea is well-known in the online learning literature: weak duality for zero sum games \citet[Theorem~1 and Eq.~(6)]{abernethy2009stochastic} implies that the minimax regret is at least the optimal expected regret with respect to any fixed distribution over label sequences.
For quadratic loss, i.i.d.\ laws like our lower bound of $L_F(T)$ give only constant regret, while \citet[Section~7.3]{abernethy2009stochastic}, following \citet{takimoto2000minimax}, obtain order $\log T$ with a dependent law.
We follow the same approach, using mixtures of i.i.d.\ laws.

\begin{proposition}[Posterior Jensen-gap lower bound]\label{prop:tr-mixture}
Let $F\in C[0,1]$ be convex, with a proper loss of Bayes risk $-F$.
For any prior $\nu$ supported in $(0,1)$, draw $\Theta\sim\nu$ and, conditionally on $\Theta$, let $Y_1,\ldots,Y_T$ be i.i.d.\ Bernoulli$(\Theta)$.
Set $q_t=\mathbb E[\Theta\mid Y_{1:t-1}]$.
Then
\begin{align}
 R_F^*(T)&\ge T\mathbb E[F(\hat p_T)-F(\Theta)]
       +\sum_{t=1}^T\mathbb E[F(\Theta)-F(q_t)]
       \label{eq:tr-mixture-full}\\
 &\ge\sum_{t=1}^T\mathbb E[F(\Theta)-F(q_t)].
       \label{eq:tr-mixture-jensen}
\end{align}
The prior may depend on $T$.
\end{proposition}
\begin{proof}
For every joint law of the labels, $R_F^*(T)$ is at least the $p$-regret of \citet[Eq.~(4)]{abernethy2009stochastic}, by the inequality $\inf\sup\ge\sup\inf$ applied to their Eq.~(2); the forecaster's internal randomness is independent of the labels and does not affect this bound.
For binary labels and a proper loss with Bayes risk $-F$, their minimum-expected-loss functional is $\Phi(\mathrm{Bernoulli}(q))=-F(q)$, so their Eq.~(6), multiplied by $T$, gives
\[
 R_F^*(T)\ge\mathbb E\Bigl[TF(\hat p_T)-\sum_{t=1}^TF(q_t)\Bigr],
 \qquad q_t=\mathbb P(Y_t=1\mid Y_{1:t-1}).
\]
For the mixture law, the tower property gives $q_t=\mathbb E[\Theta\mid Y_{1:t-1}]$.
Adding and subtracting $T\mathbb E F(\Theta)$ gives eq.~\eqref{eq:tr-mixture-full}.
Since $\mathbb E[\hat p_T\mid\Theta]=\Theta$, conditional Jensen makes its first term nonnegative.
\end{proof}

\begin{theorem}[Variance--curvature tradeoff]\label{thm:tr-width-height}
Fix $0<\eta<1/2$.
Let $I=[p_0-\delta,p_0+\delta]\subset[\eta,1-\eta]$, $\delta>0$, and suppose $F(p)-\kappa p^2/2$ is convex on $I$ (i.e., $F$ is $\kappa$-strongly convex on $I$), for some $\kappa\ge0$.
Then
\begin{equation}\label{eq:tr-width-height-bound}
 R_F^*(T)\gtrsim\kappa\log(1+T\delta^2).
\end{equation}
The implicit constant depends only on $\eta$, uniformly over $p_0,\delta,\kappa,T$ and $F$.
If $F'$ is locally absolutely continuous, the convexity assumption is equivalently $F''\ge\kappa$ a.e. on $I$.
\end{theorem}

The proof combines Proposition~\ref{prop:tr-mixture} with a variant of the scalar van Trees inequality~\citep[Section~2]{gill1995applications}.
Strong convexity converts posterior variance into regret: conditional Jensen applied to $F(p)-\kappa p^2/2$ gives
\begin{equation}\label{eq:tr-variance-curvature}
 \mathbb E[F(\Theta)\mid Y_{1:t-1}]-F(q_t)
 \ge\frac\kappa2\operatorname{Var}(\Theta\mid Y_{1:t-1}).
\end{equation}
The van Trees inequality gives the variance bound: for a prior on $I$ with Fisher information $J$, the expected posterior variance after $t-1$ observations is at least of order $1/(J+t-1)$.
A larger variance bound needs a smaller $J$.
Any absolutely continuous prior on $I$ vanishing at its endpoints would suffice, up to constants; the $\cos^2$ density of Lemma~\ref{lem:tr-posterior-variance} is the one minimizing $J$, with $J=\pi^2/\delta^2$.
This choice yields a per-round contribution of order $\kappa\delta^2/(1+(t-1)\delta^2)$: a narrower interval can have larger curvature, but delays the $\kappa/t$ regime until $\Theta(\delta^{-2})$ observations.

\begin{lemma}[Averaged posterior variance]\label{lem:tr-posterior-variance}
Give $\Theta$ the density
\[
 \pi_\delta(\theta)=\delta^{-1}
 \cos^2\left(\frac{\pi(\theta-p_0)}{2\delta}\right)
 \mathbf 1_{[p_0-\delta,p_0+\delta]}(\theta)
\]
on the interval of Theorem~\ref{thm:tr-width-height}.
Under conditionally i.i.d.\ Bernoulli$(\Theta)$ observations,
\begin{equation}\label{eq:tr-variance-bound}
 \mathbb E\operatorname{Var}(\Theta\mid Y_{1:t-1})
 \gtrsim\frac{\delta^2}{1+(t-1)\delta^2}.
\end{equation}
The implicit constant depends only on $\eta$, uniformly over $p_0,\delta,t$.
\end{lemma}
\begin{proof}
The prior density $\pi_\delta$ is continuously differentiable and vanishes at both endpoints of $I$, and the Bernoulli likelihood is smooth in $\theta$ with mean-zero score on $I\subset[\eta,1-\eta]$.
Thus the scalar van Trees inequality~\citep[Section~2, Eq.~(3)]{gill1995applications} applies: for  any estimator $\widehat\theta$ based on $n$ i.i.d.\ observations,
\[
 \mathbb E(\widehat\theta-\Theta)^2
 \ge\frac1{J(\pi_\delta)+n\mathbb E\mathcal I(\Theta)},
\]
where $J(\pi_\delta)=\int_I(\pi_\delta')^2/\pi_\delta$ is the prior Fisher information and $\mathcal I(\theta)$ is the Fisher information of one observation.
Direct differentiation and rescaling give
\[
 J(\pi_\delta)\asymp\delta^{-2},
 \qquad
 \mathcal I(\theta)=\frac1{\theta(1-\theta)}\le\frac1{\eta(1-\eta)}.
\]
We apply the inequality with $n=t-1$ and $\widehat\theta=q_t=\mathbb E[\Theta\mid Y_{1:t-1}]$; the mean squared error of $\widehat\theta$ is exactly $\mathbb E\operatorname{Var}(\Theta\mid Y_{1:t-1})$.
We now have eq.~\eqref{eq:tr-variance-bound}.
\end{proof}

\begin{proof}[Proof of Theorem~\ref{thm:tr-width-height}]
Use the prior of Lemma~\ref{lem:tr-posterior-variance}.
Combining the strong-convexity bound \eqref{eq:tr-variance-curvature}, Proposition~\ref{prop:tr-mixture}, and Lemma~\ref{lem:tr-posterior-variance} gives
\[
 R_F^*(T)\gtrsim\kappa\sum_{t=1}^T
 \frac{\delta^2}{1+(t-1)\delta^2}
 \ge\kappa\int_0^T\frac{\delta^2}{1+s\delta^2}\,ds
 =\kappa\log(1+T\delta^2),
\]
where the implicit constant depends only on $\eta$.
\end{proof}

\subsection{A logarithmic gap with a minimax-optimal forecaster}
\label{app:tr-log-example}

\begin{theorem}[A logarithmic gap in the i.i.d.\ lower bound]
\label{thm:tr-log-gap}
Let
\[
 F(p)=(p-1/2)^2\log\frac{e}{|p-1/2|},\qquad F(1/2)=0.
\]
Then $F$ induces a bounded continuous proper loss, and
\[
 L_F(T)=\Theta(\log T),\qquad
 R_F^*(T)\asymp R_F^{\mathrm{LP}}(T)\asymp(\log T)^2.
\]
\end{theorem}

\begin{proof}
Write $u=p-1/2$.
For $u\ne0$,
\[
 F'(p)=u\bigl(2\log(e/|u|)-1\bigr),\qquad
 F''(p)=2\log(1/|u|)-1>0.
\]
The derivative extends continuously as zero at $u=0$ and is bounded on $[0,1]$.
Since $\int_0^{1/2}|\log r|\,dr<\infty$, it is also absolutely continuous.
Thus the canonical losses are bounded and continuous.

For $h(r)=r^2\log(e/r)$, we have $h(0)=h'(0)=0$ and $h''(r)=2\log(1/r)-1>0$, decreasing on $(0,1/2]$.
Lemma~\ref{lem:tr-profiles} therefore gives $L_F(T)\asymp T h(T^{-1/2})=1+\tfrac12\log T$ for $T\ge4$.
The paper's main upper bound then gives $R_F^{\mathrm{LP}}(T)=O(L_F(T)\log T)=O((\log T)^2)$.

\emph{Lower bound.}
Take $p_0=1/2$ and $\delta=T^{-1/4}$.
For $T\ge256$, the interval lies in $[1/4,3/4]$ and has curvature floor
\[
 \kappa=2\log(1/\delta)-1=\tfrac12\log T-1.
\]
In particular $\kappa\ge\tfrac14\log T$ on this range.
Theorem~\ref{thm:tr-width-height}, with $\eta=1/4$, therefore gives
\[
 R_F^*(T)\gtrsim\kappa\log(1+T\delta^2)
 =\kappa\log(1+\sqrt T)\gtrsim(\log T)^2.
\]
\end{proof}


\begin{thebibliography}{23}
\providecommand{\natexlab}[1]{#1}
\providecommand{\url}[1]{\texttt{#1}}
\expandafter\ifx\csname urlstyle\endcsname\relax
  \providecommand{\doi}[1]{doi: #1}\else
  \providecommand{\doi}{doi: \begingroup \urlstyle{rm}\Url}\fi

\bibitem[Abernethy et~al.(2009)Abernethy, Agarwal, Bartlett, and
  Rakhlin]{abernethy2009stochastic}
J.~Abernethy, A.~Agarwal, P.~L. Bartlett, and A.~Rakhlin.
\newblock A stochastic view of optimal regret through minimax duality.
\newblock In \emph{Proceedings of the 22nd Annual Conference on Learning Theory
  (COLT)}, 2009.
\newblock arXiv:0903.5328.

\bibitem[Bingham et~al.(1987)Bingham, Goldie, and Teugels]{bingham1987regular}
N.~H. Bingham, C.~M. Goldie, and J.~L. Teugels.
\newblock \emph{Regular Variation}, volume~27 of \emph{Encyclopedia of
  Mathematics and its Applications}.
\newblock Cambridge University Press, Cambridge, 1987.
\newblock \doi{10.1017/CBO9780511721434}.

\bibitem[Cesa-Bianchi and Lugosi(2006)]{cesabianchi2006prediction}
N.~Cesa-Bianchi and G.~Lugosi.
\newblock \emph{Prediction, learning, and games}.
\newblock Cambridge University Press, 2006.

\bibitem[Dewasurendra(2026)]{dewasurendra2026dirichlet}
P.~Dewasurendra.
\newblock Dirichlet follow-the-leader closes the gap in simultaneous multiclass
  u-calibration.
\newblock \emph{arXiv preprint arXiv:2608.06656}, 2026.

\bibitem[D{\"o}bler(2015)]{dobler2015stein}
C.~D{\"o}bler.
\newblock Stein's method of exchangeable pairs for the beta distribution and
  generalizations.
\newblock 2015.

\bibitem[Feng and Kozak(1992)]{feng1992asymptotic}
Y.~Y. Feng and J.~Kozak.
\newblock Asymptotic expansion formula for bernstein polynomials defined on a
  simplex.
\newblock \emph{Constructive Approximation}, 8\penalty0 (1):\penalty0 49--58,
  1992.

\bibitem[Fichtl et~al.(2026)Fichtl, Guzm{\'a}n, and
  Mehta]{fichtl2026calibeating}
M.~Fichtl, C.~Guzm{\'a}n, and N.~A. Mehta.
\newblock Calibeating for general proper losses: A {B}regman divergence
  approach.
\newblock \emph{arXiv preprint arXiv:2605.17269}, 2026.

\bibitem[Frongillo et~al.(2026)Frongillo, Luo, Mehta, and
  Schneider]{frongillo2026toward}
R.~Frongillo, H.~Luo, N.~A. Mehta, and J.~Schneider.
\newblock Toward simultaneously optimal regret in u-calibration.
\newblock \emph{Conference on Learning Theory}, 2026.

\bibitem[Garg et~al.(2024)Garg, Jung, Reingold, and Roth]{garg2024oracle}
S.~Garg, C.~Jung, O.~Reingold, and A.~Roth.
\newblock Oracle efficient online multicalibration and omniprediction.
\newblock In \emph{Proceedings of the 2024 Annual ACM-SIAM Symposium on
  Discrete Algorithms (SODA)}, pages 2725--2792. SIAM, 2024.

\bibitem[Gill and Levit(1995)]{gill1995applications}
R.~D. Gill and B.~Y. Levit.
\newblock Applications of the van {T}rees inequality: A {B}ayesian
  {C}ram{\'e}r--{R}ao bound.
\newblock \emph{Bernoulli}, 1\penalty0 (1--2):\penalty0 59--79, 1995.

\bibitem[Gneiting and Raftery(2007)]{gneiting2007strictly}
T.~Gneiting and A.~E. Raftery.
\newblock Strictly proper scoring rules, prediction, and estimation.
\newblock \emph{Journal of the American statistical Association}, 102\penalty0
  (477):\penalty0 359--378, 2007.

\bibitem[Gopalan et~al.(2022)Gopalan, Kalai, Reingold, Sharan, and
  Wieder]{gopalan2022omnipredictors}
P.~Gopalan, A.~T. Kalai, O.~Reingold, V.~Sharan, and U.~Wieder.
\newblock Omnipredictors.
\newblock In \emph{13th Innovations in Theoretical Computer Science Conference
  (ITCS 2022)}. Schloss Dagstuhl-Leibniz-Zentrum f{\"u}r Informatik, 2022.

\bibitem[Kleinberg et~al.(2023)Kleinberg, Leme, Schneider, and
  Teng]{kleinberg2023u-calibration}
B.~Kleinberg, R.~P. Leme, J.~Schneider, and Y.~Teng.
\newblock {U}-calibration: Forecasting for an unknown agent.
\newblock In \emph{The Thirty Sixth Annual Conference on Learning Theory},
  pages 5143--5145. PMLR, 2023.

\bibitem[Luo et~al.(2024)Luo, Senapati, and Sharan]{luo2024optimal}
H.~Luo, S.~Senapati, and V.~Sharan.
\newblock Optimal multiclass {U}-calibration error and beyond.
\newblock \emph{Advances in Neural Information Processing Systems},
  37:\penalty0 7521--7551, 2024.

\bibitem[Ng et~al.(2011)Ng, Tian, and Tang]{ng2011dirichlet}
K.~W. Ng, G.-L. Tian, and M.-L. Tang.
\newblock Dirichlet and related distributions: Theory, methods and
  applications.
\newblock 2011.

\bibitem[Phillips(2003)]{phillips2003bernstein}
G.~M. Phillips.
\newblock Bernstein polynomials.
\newblock In \emph{Interpolation and Approximation by Polynomials}, pages
  247--290. Springer, 2003.

\bibitem[Sang{\"u}esa(2001)]{sanguesa2001lower}
C.~Sang{\"u}esa.
\newblock Lower estimates for centered bernstein-type operators.
\newblock \emph{Constructive approximation}, 18\penalty0 (1):\penalty0
  145--159, 2001.

\bibitem[Sauer(1991)]{sauer1991multivariate}
T.~Sauer.
\newblock Multivariate bernstein polynomials and convexity.
\newblock \emph{Computer Aided Geometric Design}, 8\penalty0 (6):\penalty0
  465--478, 1991.

\bibitem[Takimoto and Warmuth(2000)]{takimoto2000minimax}
E.~Takimoto and M.~K. Warmuth.
\newblock The minimax strategy for {G}aussian density estimation.
\newblock In \emph{Proceedings of the 13th Annual Conference on Computational
  Learning Theory (COLT)}, pages 100--106. Morgan Kaufmann, 2000.

\bibitem[Van~Erven et~al.(2012)Van~Erven, Reid, and
  Williamson]{van2012mixability}
T.~Van~Erven, M.~D. Reid, and R.~C. Williamson.
\newblock Mixability is bayes risk curvature relative to log loss.
\newblock \emph{Journal of Machine Learning Research}, \penalty0 (13):\penalty0
  1639--1663, 2012.

\bibitem[Vovk(1990)]{vovk1990aggregating}
V.~Vovk.
\newblock Aggregating strategies.
\newblock In \emph{Proceedings of the Third Annual Workshop on Computational
  Learning Theory}, 1990.

\bibitem[Wendel(1948)]{wendel1948note}
J.~G. Wendel.
\newblock Note on the gamma function.
\newblock \emph{The American Mathematical Monthly}, 55\penalty0 (9):\penalty0
  563--564, 1948.

\bibitem[Xie and Barron(2000)]{xie2000asymptotic}
Q.~Xie and A.~R. Barron.
\newblock Asymptotic minimax regret for data compression, gambling, and
  prediction.
\newblock \emph{IEEE Transactions on Information Theory}, 46\penalty0
  (2):\penalty0 431--445, 2000.

\end{thebibliography}
\end{document}